%% file: paper.tex
\documentclass{fairmeta}
\usepackage{amsmath}

\usepackage{enumerate} 
\usepackage{bm}
\usepackage{algorithm}
\usepackage{floatflt}
\usepackage{algpseudocode}
\usepackage{amsfonts}
\usepackage{amsthm}
\usepackage{newtxtt}
\usepackage{algorithm}
\usepackage{colortbl} 
\usepackage{cleveref}
\usepackage{diagbox} 
\usepackage[utf8]{inputenc}
\usepackage{textgreek}
\usepackage{colortbl}
\usepackage{nicematrix}
\usepackage{makecell}
\usepackage{float}
\usepackage{caption}
\usepackage{subcaption}
\usepackage[table]{xcolor}
\usepackage{tcolorbox}
\usepackage{amssymb}
\usepackage{xspace}
\usepackage{wrapfig}
\usepackage{adjustbox}
\usepackage{tabularx}
\usepackage{booktabs}
\usepackage{mathtools}
\usepackage{wrapfig}
\usepackage{amssymb}
\usepackage{graphicx}
\usepackage{pifont}
\usepackage{hyperref}
\usepackage{url}
\usepackage{multirow}
\usepackage{array}
\usepackage{booktabs}
\usepackage{tabularx}
\usepackage{array}
\newcolumntype{C}{>{\centering\arraybackslash}X}

\definecolor{upColor}{RGB}{17,138,21}
\definecolor{downColor}{RGB}{174,36,67}

\newtheorem{theorem}{Theorem}[]

\newtheorem{remark1}[theorem]{Remark}

\title{ReferAnything: Free-form Visual Grounding with Latent Reasoning and Parallel Decoding}
\author[1,2,*]{Yi Pan}
\author[1,3,*]{Tianyi Gao}
\author[1]{Chuyi Wang}
\author[1]{Zhengda Zhou}
\author[1]{Changwei Lin}
\author[1]{Zihan He}
\author[1]{Daliang Xu}
\author[1,2]{Weijie Zhu}
\author[1]{Xin Wei}
\author[1]{Zhiyu Lin}
\author[1]{Kaicheng Yang}
\author[1,\dagger]{Hongbo Sun}
\author[1]{Xuyang Zhou}
\author[1]{Ye Yuan}
\author[1,\dagger,\ddagger]{Han Fang}
\author[1,\ddagger]{Hao Sun}

\affiliation[1]{Xingchen AGI Lab, China Telecom Artificial Intelligence Technology (Beijing) Co., Ltd.}
\affiliation[2]{University of the Chinese Academy of Sciences}
\affiliation[3]{Xi'an Jiaotong University}

\metadata[Links]{%
    \href{https://v-insight-ai.github.io/ReferAnything/}{Project Page}
    $|$
    \href{https://github.com/V-Insight-AI/ReferAnything}{GitHub}
}
\date{Dec 26, 2026}

\begin{document}

\abstract{
    \begingroup
    \centering
    \includegraphics[
        width=\linewidth,
        height=0.85\textheight,
        keepaspectratio
    ]{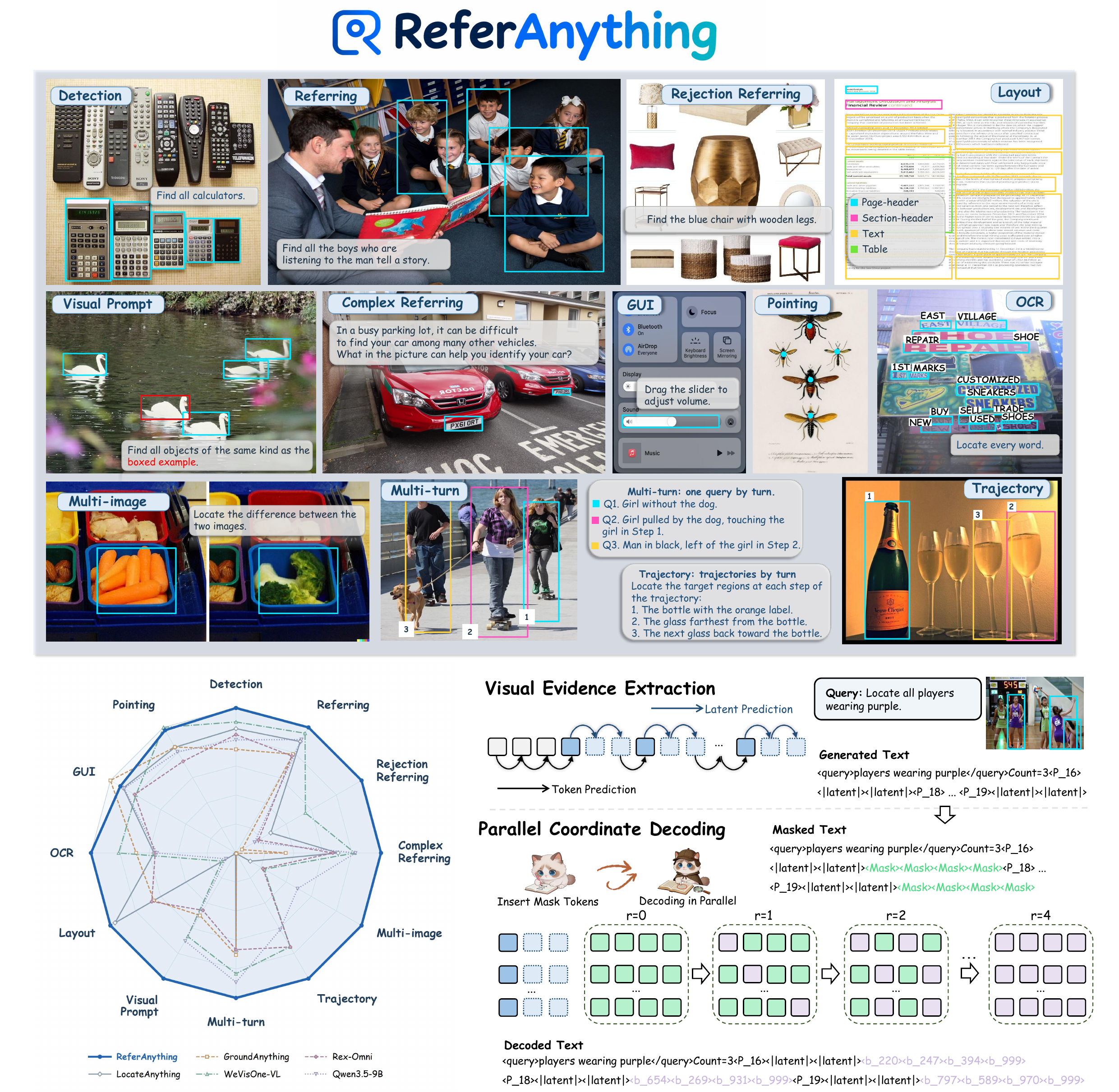}
\captionof{figure}{%
Overview of ReferAnything for diverse free-form grounding tasks. ReferAnything formulates grounding as visual evidence extraction followed by parallel coordinate decoding, using Anchor-Grounded Latent Reasoning to preserve region-specific evidence and State-Guided Parallel Decoding to recover target boxes in parallel.
}
    \label{fig:teaser}
    \par
    \endgroup

\section*{\textcolor{metablue}{Abstract}}
% 背景
Multimodal large language models have made significant progress in visual grounding. However, unifying precise object perception and complex relational reasoning across diverse free-form grounding tasks remains challenging.
First, existing methods often represent regions using textual coordinates, which specify locations without explicitly preserving the visual evidence needed to distinguish similar instances and reason over reference objects.
Second, as the number of targets grows, sequential coordinate generation increases decoding latency and accumulates coordinate tokens in the answer history, progressively biasing subsequent grounding toward previously generated coordinates rather than visual evidence.
% 方法
To address these challenges, we introduce ReferAnything, a unified grounding foundation model that views visual grounding as visual evidence extraction and recovers target coordinates through parallel decoding.
Specifically, Anchor-Grounded Latent Reasoning (AGLR) uses a coarse patch-level anchor to trigger the generation of continuous visual latents that define a region state. Explicit visual and spatial supervision is utilized to preserve region information, allowing each state to guide coordinate decoding or serve as visual evidence for subsequent grounding.
State-Guided Parallel Decoding (SGPD) then recovers all target boxes in parallel through four geometry-constrained decision rounds, with each box conditioned on its corresponding region state and reasoning context. This eliminates cross-box autoregression and makes coordinate-decoding depth independent of the number of boxes.
Gaussian distributions centered on ground-truth coordinates provide distance-aware supervision, aligning discrete coordinate decisions with continuous geometry.
In addition, we introduce dual-teacher on-policy self-distillation to provide step-level supervision beyond GRPO's response-level rewards. 
Referring and geometry teachers are proposed to guide target selection and coordinate refinement, respectively.
%成效
Extensive experiments across more than 30 benchmark settings spanning object detection, referring expression comprehension, visual-prompt grounding, object pointing, multi-image grounding, multi-turn grounding, trajectory-level grounding, OCR, layout grounding, and GUI grounding show that ReferAnything achieves the best results among the evaluated models on multiple benchmarks.
 
}

\maketitle

\input{section/01_introduction}

\input{section/02_relatedwork}

\input{section/04_method}

\input{section/03_data_engine}

\input{section/05_experiment}
\input{section/06_visualization}
\input{section/07_conclusion}

\newpage
\bibliographystyle{plainnat}
\bibliography{paper}

% \clearpage
% \appendix
% \input{sup/background_and_preliminaries}
% \input{sup/details_of_bench}
% \input{sup/details_of_model}
% \input{sup/indepth_bench}
% \input{sup/indepth_model}
% \input{sup/additional_exp}
% \input{sup/visualizations}

\end{document}

%% file: section/01_introduction.tex
\section{Introduction}

Visual grounding~\citep{ma2024groma,yu2016modeling} is a fundamental task in computer vision that requires identifying and precisely localizing objects in images. Early detectors such as YOLO~\citep{redmon2016you} and DETR~\citep{carion2020end} focused on predefined object categories, while open-vocabulary detectors such as Grounding DINO~\citep{liu2024grounding} and YOLO-World~\citep{cheng2024yolo} extended detection to a broader range of categories specified through text. Methods such as T-Rex2~\citep{jiang2024trex2} and SAM 3~\citep{carion2026sam} further expanded how targets can be specified through visual prompts. 
More recently, visual grounding has become an important component of downstream applications, including interactive and embodied systems~\citep{xu2025aguvisunifiedpurevision,tang2025roboafford}, where models must interpret diverse and complex instructions and reason about object attributes and relationships. These developments have motivated efforts to build unified grounding models capable of handling diverse concepts, prompts, and task requirements.

Multimodal large language models (MLLMs) have advanced unified grounding through their broad pretrained knowledge and instruction-following capabilities~\citep{bai2025qwen3}, supporting tasks ranging from locating all matching objects to resolving complex referring expressions and rejecting queries with no valid target~\citep{wang2026locateanything,jiang2026rex}. Despite this progress, existing methods still struggle to unify fine-grained object perception and complex relational reasoning~\citep{gao2026mixture,li2026groundingme}. 
These tasks use visual evidence in different ways: object perception requires discovering and precisely localizing all relevant instances, whereas complex referring requires retaining the visual details of reference objects and using their attributes and relationships to identify the target specified by the query~\citep{dong2026ref}.

Existing methods face two interrelated limitations in region representation and coordinate prediction. First, regions are often represented with textual digits~\citep{bai2025qwen3,wang2025internvl3} or quantized coordinate tokens~\citep{jiang2026detect,liang2026wevisone}. These representations encode spatial locations without explicitly preserving region-specific visual content. This limits object perception, which relies on instance-level details to distinguish similar targets, and complex referring, which depends on visual evidence from reference regions for subsequent reasoning.
Second, coordinate prediction is constrained by sequential decoding and hard-label supervision. 
Autoregressive generation interleaves object discovery and relational reasoning with coordinate output, accumulating coordinate tokens in the context. Multi-token prediction enables joint coordinate prediction within each box but retains autoregressive dependencies across boxes~\citep{wang2026locateanything}. Consequently, coordinate-decoding depth grows with the number of targets. The accumulating coordinate history can also bias subsequent grounding toward previously generated coordinates rather than newly extracted visual evidence.
Moreover, hard-label coordinate supervision treats continuous coordinate values as discrete classes, assigning zero target probability to both nearby and distant incorrect coordinate bins despite their different geometric distances from the ground truth.

To address these limitations for both precise object perception and complex relational reasoning, as illustrated in Figure~\ref{fig:teaser}, we introduce \textbf{ReferAnything}, a unified grounding foundation model that views visual grounding as visual evidence extraction and recovers target coordinates through parallel decoding.

Specifically, we propose \textbf{Anchor-Grounded Latent Reasoning (AGLR)} to construct the interleaved sequence of target phrases and region states. For each region, the model predicts a coarse patch-level spatial anchor that triggers the generation of continuous visual latents to preserve region-specific visual evidence. An auxiliary region decoder reconstructs target-region visual features and predicts bounding boxes from these latents during training, providing explicit visual and spatial supervision. The resulting region states preserve instance-level details for object perception and retain evidence from reference objects for subsequent grounding.

To recover coordinates from the extracted evidence, \textbf{State-Guided Parallel Decoding (SGPD)} is proposed to decode all target boxes in parallel through four geometry-constrained decision rounds. A state-aware mask isolates the coordinate blocks while allowing each block to attend to its corresponding region state and reasoning context.
Within each block, SGPD makes one coordinate decision per round by scoring candidate values in a dedicated coordinate vocabulary and selecting the highest-confidence geometrically valid value.
This reduces within-box sequential dependencies and eliminates cross-box autoregression, making coordinate-decoding depth independent of the number of boxes. During training, Gaussian distributions centered on ground-truth coordinates provide distance-aware supervision, aligning discrete coordinate decisions with continuous geometry.

We further introduce dual-teacher on-policy self-distillation to provide step-level supervision beyond GRPO's response-level rewards. Two teachers with shared parameters guide target selection and coordinate prediction along student-generated trajectories. At each grounding step, both teachers operate on the same student-generated prefix: the referring teacher guides the selection of remaining targets based on the current query and previously localized regions, while the geometry teacher uses ground-truth boxes to refine the corresponding region latents and produce corrected coordinate distributions. Our main contributions are:

\begin{itemize}
\item We introduce ReferAnything, a unified grounding foundation model that formulates free-form visual grounding as visual evidence extraction followed by parallel coordinate decoding, supporting both precise object perception and complex relational reasoning.

\item We develop Anchor-Grounded Latent Reasoning (AGLR) to preserve region-specific visual and spatial information, and State-Guided Parallel Decoding (SGPD) to recover all target boxes through parallel geometry-constrained coordinate decisions. We further introduce dual-teacher on-policy self-distillation to provide step-level supervision for target selection and coordinate prediction.

\item We conduct extensive experiments across more than 30 benchmark settings spanning object detection, referring expression comprehension, visual-prompt grounding, object pointing, multi-image grounding, multi-turn grounding, trajectory-level grounding, OCR, layout grounding, and GUI grounding. ReferAnything achieves the best results among the evaluated models on multiple benchmarks.
\end{itemize}

%% file: section/02_relatedwork.tex
\section{Related Work}
\subsection{Visual Grounding}
Visual grounding~\citep{mao2016generation,xiao2025towards,xu2025mars2} associates textual descriptions with target regions in images. Early object detectors predict categories and bounding boxes through specialized detection heads~\citep{ren2015faster,redmon2016you,carion2020end}. Language-conditioned methods extend detection by aligning textual descriptions with image regions. MDETR~\citep{kamath2021mdetr} jointly encodes images and text for phrase grounding, while Grounding DINO~\citep{liu2024grounding} and YOLO-World~\citep{cheng2024yolo} support open-vocabulary detection through text prompts. T-Rex2~\citep{jiang2024trex2} further combines textual and visual prompts to specify target categories. Falcon Perception~\citep{bevli2026falcon} adopts an early-fusion architecture that processes image and text tokens jointly and predicts spatial outputs through lightweight heads. These methods extend the categories and prompts supported by visual grounding, but primarily focus on localization rather than explicit reasoning over complex instructions.

Multimodal large language models (MLLMs) offer a unified language interface by formulating grounding as sequence generation~\citep{bai2025qwen3,wang2025internvl3}.
Rex-Omni~\citep{jiang2026detect} uses quantized coordinate tokens to support diverse localization tasks, while WeVisOne-VL~\citep{liang2026wevisone} extends structured token prediction to object-level and pixel-level perception. Beyond coordinate generation, WeDetect-Ref~\citep{fu2026wedetect} formulates referring expression comprehension as target retrieval from proposals generated by WeDetect-Uni, making localization dependent on the available candidates.
While these MLLM-based methods support diverse tasks and prompts, coordinate-token representations do not explicitly preserve region-specific visual evidence, and autoregressive coordinate generation limits multi-target decoding efficiency.

\subsection{Visual Reasoning in MLLMs}
To support complex relational reasoning in visual grounding, existing methods use textual reasoning or image operations to identify relevant visual evidence. GRIT~\citep{DBLP:conf/nips/FanHYZKZGW25} interleaves natural language reasoning with bounding-box coordinates, while Rex-Thinker~\citep{jiang2026rex} uses Chain-of-Thought (CoT) reasoning to identify targets from candidate objects. DeepEyes~\citep{zheng2026deepeyes} uses an image zoom-in tool to crop and re-encode selected regions, providing local visual evidence for reasoning. However, coordinate references encode spatial locations without preserving appearance details, while repeated cropping and re-encoding introduce additional computation.

To preserve visual evidence without repeated image encoding, recent work has explored latent reasoning, which carries intermediate information through continuous states. Coconut~\citep{hao2024training} feeds the last hidden state back as the next input embedding. Extending this paradigm to visual reasoning, ILVR~\citep{dong2026interleaved} supervises visual latents with selectively distilled intermediate-image features, while Future-L1~\citep{jiang2026imagine} aligns latent states with future-frame embeddings. ProLaViT~\citep{li2026prolavit} supervises progressive visual thoughts with features extracted from synthesized intermediate images.
GeoAnchor~\citep{li2026geoanchor} decomposes spatial information into position, direction, and geometry latents for local and global reasoning in 3D spatial understanding.
We apply latent reasoning to visual grounding through Anchor-Grounded Latent Reasoning (AGLR), which generates instance-specific continuous region states conditioned on patch-level spatial anchors. Joint visual and spatial supervision preserves region information for precise localization and subsequent reasoning.

\subsection{Coordinate Decoding in MLLMs}

MLLM-based grounding commonly generates coordinate-token sequences through autoregressive next-token prediction (NTP)~\citep{brown2020language,bai2025qwen3,jiang2026detect}. To accelerate localization, LocateAnything~\citep{wang2026locateanything} uses multi-token prediction (MTP) to predict coordinates within each box in parallel, while retaining autoregressive dependencies across boxes. Masked diffusion models recover tokens in parallel through iterative denoising. LLaDA~\citep{nie2026large} uses confidence-based token recovery, while Block Diffusion~\citep{arriola2025block} combines parallel denoising within blocks with autoregressive generation across blocks. GroundAnything~\citep{yu2026groundanything} extends blockwise masked denoising to visual grounding. However, blockwise denoising retains sequential dependencies across blocks. Besides, it remains difficult to convert pretrained AR models to diffusion without degrading their grounding performance.
These limitations motivate separating sequential evidence extraction from parallel coordinate decoding. ReferAnything retains autoregressive generation for interleaved textual reasoning and continuous visual evidence extraction, while using State-Guided Parallel Decoding to recover all target boxes from their corresponding region states and reasoning contexts. Four geometry-constrained decision rounds reduce within-box sequential dependencies and eliminate cross-box autoregression, making decoding depth  independent of the number of boxes.

\subsection{Post-Training for Visual Grounding}

Reinforcement learning with Group Relative Policy Optimization (GRPO)~\citep{shao2024deepseekmath} is widely used to improve visual grounding through rule-based rewards. Visual-RFT~\citep{liu2025visual} uses IoU-based rewards to improve localization, while Rex-Omni~\citep{jiang2026detect} also penalizes missed instances and duplicate predictions. Beyond final predictions, Thinking with Visual Grounding~\citep{zhang2026thinking} rewards intermediate point and box references to supervise the visual evidence used during reasoning. These methods provide feedback on grounding quality, but reward scores do not directly indicate how individual coordinates should be corrected.
To provide token-level guidance beyond reward scores, on-policy distillation (OPD) supervises student-generated sequences using teacher distributions~\citep{song2026survey,agarwal2024policy}. On-policy self-distillation (OPSD)~\citep{zhao2026self,zhu2026mesd,zhu2026videoted,zhu2026recast} constructs the teacher from the student model conditioned on privileged information, without requiring an external teacher. Vision-OPD~\citep{yuan2026vision} applies this principle to visual understanding, using regional crops as privileged information to supervise full-image predictions. For coordinate refinement, IoU-PD~\citep{zhu2026ioupd} weights coordinate-token supervision by geometric importance and teacher reliability, using ground-truth boxes marked on the teacher’s input to specify the target instance. Instead, ReferAnything combines response-level GRPO with dual-teacher on-policy self-distillation. The referring and geometry teachers use different privileged information to provide token-level supervision for target selection and coordinate refinement, respectively.

%% file: section/04_method.tex
\section{Method}
\label{sec:method}

\subsection{Task Formulation}
\begin{figure}
\includegraphics[width=0.9\linewidth]{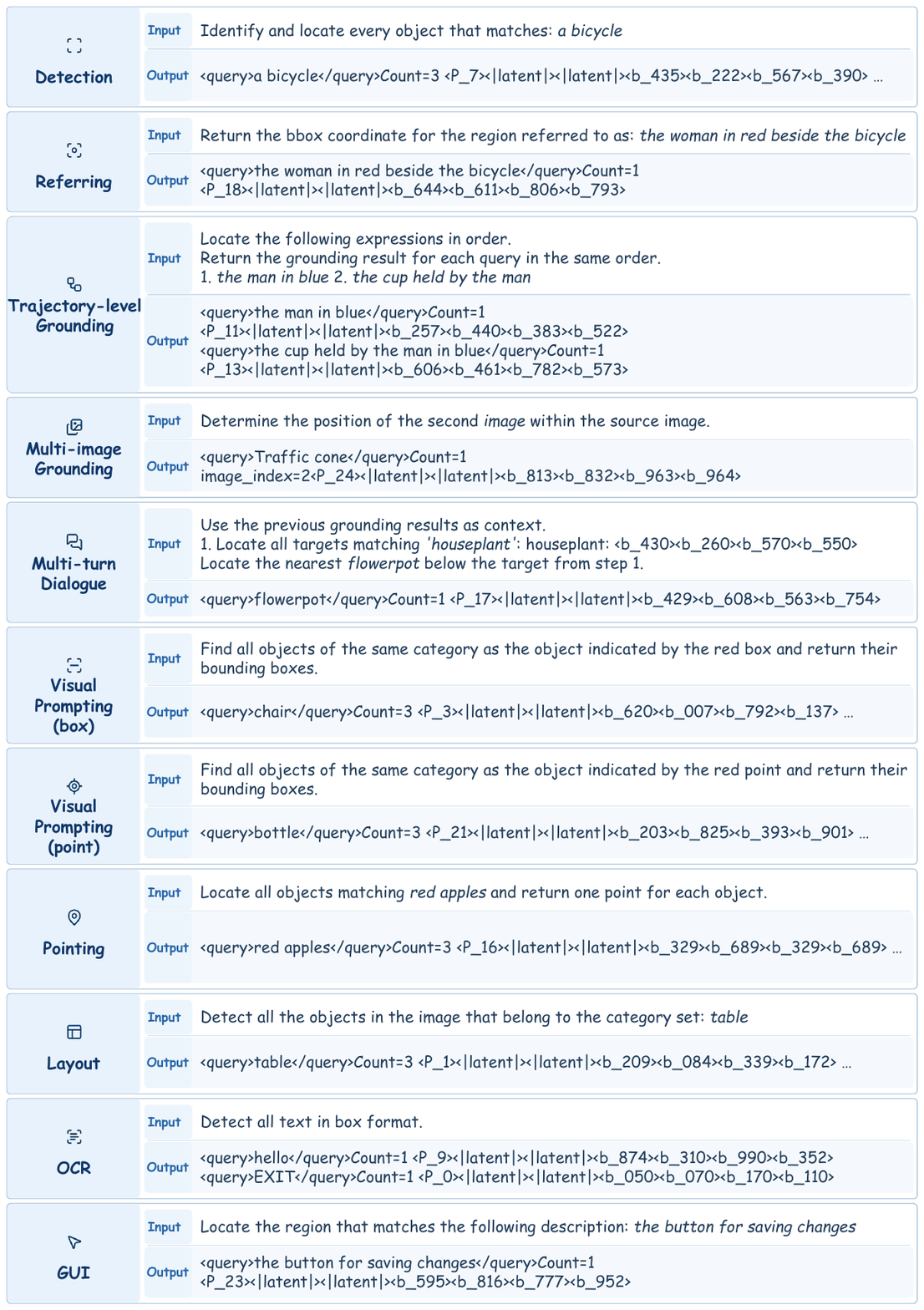}
\caption{Task prompts and structured grounding outputs in ReferAnything.
Each output combines visual evidence generated by AGLR with bounding boxes decoded by SGPD. \texttt{<P\_c>} denotes a coarse patch-level spatial anchor, and \texttt{<|latent|>} denotes a region latent slot.}
\label{fig:task}
\end{figure}

ReferAnything formulates free-form visual grounding as visual evidence extraction followed by parallel coordinate decoding. Figure~\ref{fig:task} illustrates the supported tasks and output formats. Given an image or a set of images $I$ and a query $\mathcal{Q}$, the model first constructs a text-latent trajectory $\mathcal{H}$ through Anchor-Grounded Latent Reasoning (AGLR).
State-Guided Parallel Decoding (SGPD) then recovers the target boxes from the region states in $\mathcal{H}$. 
Let $T$ denote the number of target phrases in $\mathcal H$, and let $N_t$ denote the number of boxes associated with the $t$-th phrase. The overall process is as follows:
\begin{equation}
(I,\mathcal Q)
\xrightarrow{\mathcal R}
\mathcal H
\xrightarrow{\mathcal D}
\mathcal B
=
\left(
\{\mathbf b_{t,n}\}_{n=1}^{N_t}
\right)_{t=1}^{T},
\end{equation}
where $\mathcal R$ and $\mathcal D$ denote AGLR and SGPD, respectively. In $\mathcal H$, each target phrase is enclosed by \texttt{<query>} and \texttt{</query>} and followed by its corresponding region states. Each region state consists of a coarse patch-level spatial anchor (\texttt{<P\_c>}) followed by continuous region latents (\texttt{<|latent|>}). SGPD encodes the normalized coordinates of the recovered boxes using dedicated tokens from \texttt{<b\_000>} to \texttt{<b\_999>}.

\subsection{Model Architecture}

\subsubsection{Anchor-Grounded Latent Reasoning}
\begin{figure}
\includegraphics[width=\linewidth]{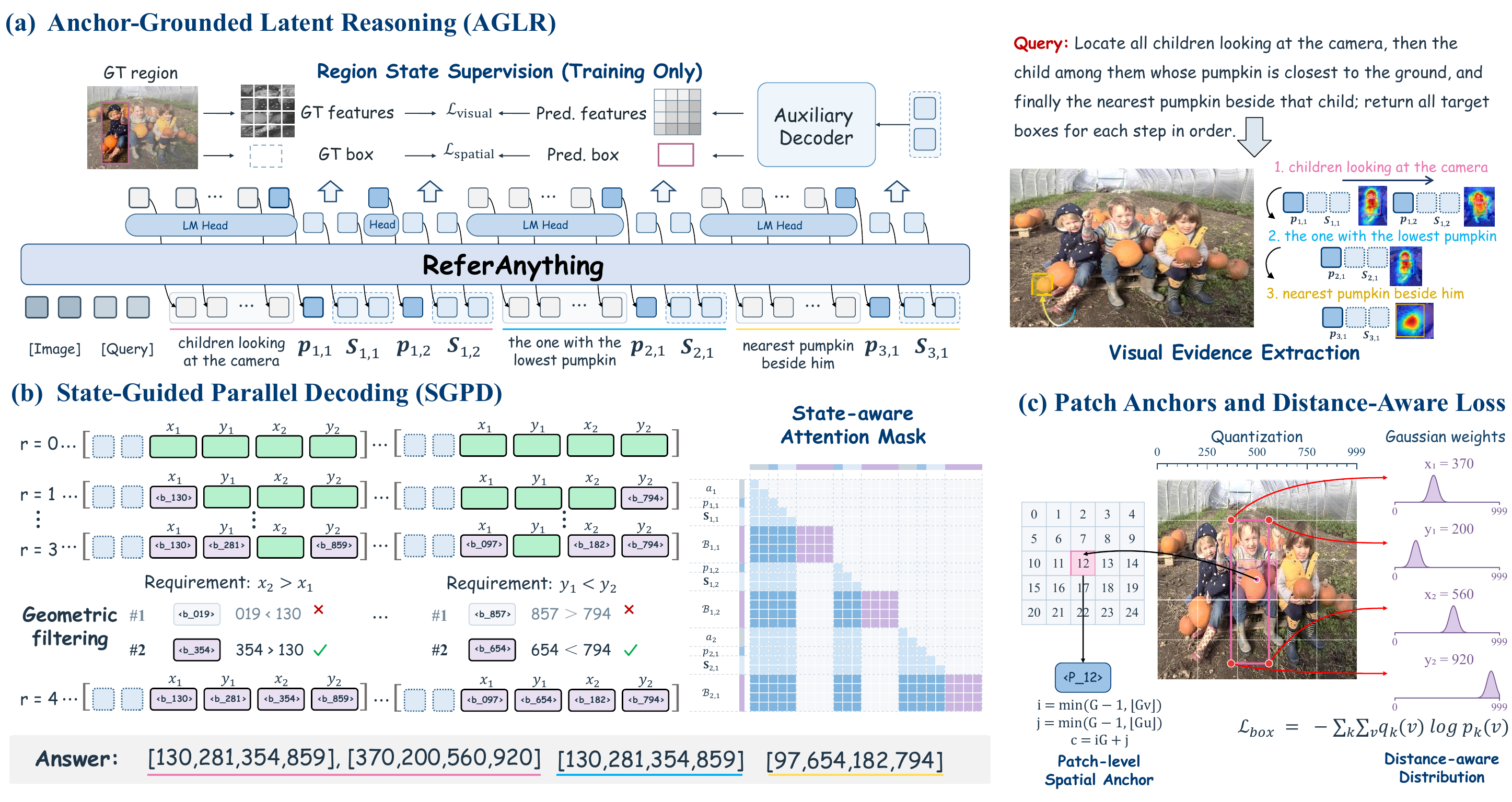}
\caption{ReferAnything builds an interleaved text-latent grounding trajectory with Anchor-Grounded Latent Reasoning (AGLR), then uses State-Guided Parallel Decoding (SGPD) to decode all target boxes in parallel conditioned on their corresponding region states and reasoning context through geometry-constrained refinement.}
\label{fig:method}
\end{figure}

As shown in Figure~\ref{fig:method}, AGLR autoregressively generates textual responses interleaved with region states, conditioned on the input images and query. We denote the resulting text-latent trajectory by $\mathcal H=[a_1,\mathcal S_1,\ldots,a_T,\mathcal S_T]$, where $a_t$ is the textual response at step $t$ and $\mathcal S_t$ contains the corresponding $N_t$ region states:
\begin{equation}
    \mathcal S_t=(p_{t,n},\mathbf S_{t,n})_{n=1}^{N_t},\qquad
    \mathbf S_{t,n}
    =[\mathbf z_{t,n,1},\ldots,\mathbf z_{t,n,M}]
    \in\mathbb R^{M\times d}.
\label{eq:region_state}
\end{equation}
Here, $p_{t,n}$ is a discrete spatial anchor token that provides a coarse location cue, while $\mathbf S_{t,n}$ contains $M$ continuous region latents of hidden dimension $d$ that preserve region-specific visual evidence.

\noindent{\textbf{Patch-Level Spatial Anchor}.}
We use a patch-level spatial anchor to trigger the generation of continuous region latents. Unlike a generic latent-start token such as \texttt{<|latent\_start|>}, each anchor corresponds to a specific image location and establishes an initial spatial focus for the subsequent latents to capture region-specific visual evidence. To obtain the anchor, we divide each image into a $G\times G$ grid and index its cells from left to right and top to bottom. Given the normalized center $(u,v)$ of a ground-truth box $\mathbf b^*_{t,n}$, we compute its row $i$, column $j$, and flattened cell index $c$ as follows:
\begin{equation}
    \left\{
    \begin{aligned}
    i &= \min(G-1,\lfloor Gv\rfloor), \\
    j &= \min(G-1,\lfloor Gu\rfloor), \\
    c &= iG+j.
    \end{aligned}
    \right.
\label{eq:anchor}
\end{equation}
The grid defines $G^2$ spatial anchor tokens, with each token corresponding to a unique cell. The anchor $p_{t,n}$ for the $n$-th region associated with target phrase $a_t$ is represented by the special token \texttt{<P\_c>}, where $c$ indexes the cell containing the target box center. During training, we derive this token from the ground-truth box. At inference, the model predicts it autoregressively before generating the corresponding continuous region latents.

\noindent{\textbf{Region Latents}.}
After predicting the spatial anchor \texttt{<P\_c>}, AGLR generates $M$ continuous region latents in hidden space to extract visual evidence from the corresponding region. Rather than externalizing intermediate region representations as discrete coordinate tokens, AGLR feeds the generated latents directly back as continuous input embeddings. Conditioned on the anchor and preceding context, the latent is generated as:
\begin{equation}
    \mathbf z_{t,n,m}
    =f_\theta^{\mathrm{hidden}}\!\left(
    I,\mathcal Q,\mathcal H_{<t},a_t,
    \mathcal S_{t,<n},p_{t,n},\mathbf S_{t,n,<m}
    \right),
\label{eq:latent_gen}
\end{equation}
where $f_\theta^{\mathrm{hidden}}$ outputs the normalized final-layer hidden state for the current latent step. $\mathcal H_{<t}$ contains the target phrases and region states preceding $a_t$, $\mathcal S_{t,<n}$ contains the preceding region states associated with $a_t$, and $\mathbf S_{t,n,<m}$ denotes the previously generated latents of the current region state. After generating $M$ latents, the model resumes  token generation for subsequent target phrases and spatial anchors.

To associate each region state with the visual content and location of its target, we apply joint visual and spatial supervision to $\mathbf S_{t,n}$ through an auxiliary region decoder. The decoder reconstructs target-region visual features through cross-attention and predicts the corresponding bounding box from the concatenated latents:
\begin{equation}
\begin{aligned}
\hat{\mathbf F}_{t,n}
&=\operatorname{LN}\!\left[
\mathbf P+\operatorname{Attn}
(\mathbf P,\mathbf S_{t,n},\mathbf S_{t,n})
\right],\\[0.5em]
\hat{\mathbf b}_{t,n}
&=\operatorname{sigmoid}\!\left(
\operatorname{MLP}_{b}
([\mathbf z_{t,n,1};\ldots;\mathbf z_{t,n,M}])
\right),
\end{aligned}
\label{eq:aux_decoder}
\end{equation}
where $\mathbf P\in\mathbb R^{N_v\times d_v}$ denotes fixed positional query embeddings constructed using two-dimensional sine-cosine encoding.
For visual supervision, we map the normalized ground-truth box $\mathbf b^*_{t,n}=(x_{\min},y_{\min},x_{\max},y_{\max})$ to the original image and crop the target region. We resize the crop and encode it with the shared visual encoder to obtain a spatial feature map $\mathbf V^*_{t,n}\in\mathbb R^{H_v\times W_v\times d_v}$. We then apply $4\times4$ adaptive average pooling and row-major flattening to obtain visual reference features:
\begin{equation}
\mathbf F^*_{t,n} = \operatorname{Flatten}_{\mathrm{row}}\!\left(\operatorname{AdaptiveAvgPool}_{4\times 4}(\mathbf V^*_{t,n})\right) \in \mathbb R^{N_v\times d_v},
\label{eq:pool_fea}
\end{equation}
where $N_v = 16$ denotes the number of pooled spatial positions, and $d_v$ is the visual feature dimension. The visual supervision combines position-wise cosine distance and mean squared error:
\begin{equation}
\mathcal L_{\mathrm{visual}}^{t,n}
=
\frac{\lambda_{\mathrm{cos}}}{N_v}
\sum_{j=1}^{N_v}
\left[
1-\cos\left(
\hat{\mathbf F}_{t,n,j},
\mathbf F^*_{t,n,j}
\right)
\right]
+
\frac{\lambda_{\mathrm{mse}}}{N_vd_v}
\left\|
\hat{\mathbf F}_{t,n}-\mathbf F^*_{t,n}
\right\|_F^2.
\label{eq:loss_visual}
\end{equation}
where $\lambda_{\mathrm{cos}}$ and $\lambda_{\mathrm{mse}}$ are the weights of the cosine-distance and mean-squared-error terms, respectively.
For spatial supervision, we compare the auxiliary decoder's predicted box $\hat{\mathbf b}_{t,n}$ with the normalized ground-truth box $\mathbf b^*_{t,n}$. The spatial loss combines the mean absolute error over four coordinates with the GIoU loss:
\begin{equation}
\mathcal L_{\mathrm{spatial}}^{t,n}
=
\frac{1}{4}\sum_{k=1}^{4}
\left|\hat b_{t,n,k}-b^*_{t,n,k}\right|
+
1-\operatorname{GIoU}
\left(\hat{\mathbf b}_{t,n},\mathbf b^*_{t,n}\right).
\label{eq:loss_spatial}
\end{equation}
We combine the visual and spatial losses over all supervised regions:
\begin{equation}
\mathcal L_{\mathrm{region}}
=
\frac{1}{N_{\mathrm{region}}}
\sum_{t=1}^{T}\sum_{n=1}^{N_t}
\left(
\lambda_{\mathrm{visual}}\mathcal L_{\mathrm{visual}}^{t,n}
+
\lambda_{\mathrm{spatial}}\mathcal L_{\mathrm{spatial}}^{t,n}
\right),
\label{eq:loss_region}
\end{equation}
where $N_{\mathrm{region}}=\sum_{t=1}^{T}N_t$ is the number of supervised regions, and $\lambda_{\mathrm{visual}}$ and $\lambda_{\mathrm{spatial}}$ are the coefficients for visual and spatial supervision, respectively. The auxiliary region decoder is used only during training.

\subsubsection{State-Guided Parallel Decoding}

Given the text-latent trajectory $\mathcal H$ generated by AGLR, SGPD inserts a coordinate block after each region state and decodes all blocks in parallel. Each block uses its corresponding region state and reasoning context without depending on the decoded coordinates of other boxes. To improve token efficiency, we quantize each normalized box coordinate and encode it as a single dedicated token from \texttt{<b\_000>} to \texttt{<b\_999>}. With visual evidence captured by the region states and coordinate slots reserved in each block, SGPD formulates coordinate decoding as a 1,000-way decision over these tokens rather than full-vocabulary prediction.
We denote the resulting block by $\mathcal B_{t,n}=(b_{t,n,1},\ldots,b_{t,n,4})$, with coordinates ordered as $(x_1,y_1,x_2,y_2)$. Each block is inserted after its corresponding region state $(p_{t,n},\mathbf S_{t,n})$ to obtain the expanded trajectory:
\begin{equation}
\widetilde{\mathcal H}
=
\left[
a_1,(p_{1,n},\mathbf S_{1,n},\mathcal B_{1,n})_{n=1}^{N_1},
\ldots,
a_T,(p_{T,n},\mathbf S_{T,n},\mathcal B_{T,n})_{n=1}^{N_T}
\right].
\label{eq:expanded_trajectory}
\end{equation}

We introduce a state-aware attention mask that preserves causal attention within $\mathcal H$ and excludes coordinate blocks from its context. Each block $\mathcal B_{t,n}$ attends to the text-latent prefix ending at its corresponding region state $(p_{t,n},\mathbf S_{t,n})$, while remaining isolated from all other coordinate blocks. Within each block, bidirectional attention allows all masked coordinate tokens to be predicted in parallel. Let $\widetilde{\mathcal H}_{\mathrm{in}}$ denote the expanded trajectory containing the current coordinate blocks $\widetilde{\mathcal B}_{t,n}$, and let $\mathcal M_{t,n}$ denote the masked positions in each block. The masked-coordinate distribution factorizes as follows:
\begin{equation}
p_\theta\!\left(
\mathcal B_{\mathrm{mask}}
\mid\widetilde{\mathcal H}_{\mathrm{in}}
\right)
=
\prod_{t=1}^{T}
\prod_{n=1}^{N_t}
\prod_{k\in\mathcal M_{t,n}}
p_\theta\!\left(
b_{t,n,k}
\mid
\mathcal H_{\leq(t,n)},\widetilde{\mathcal B}_{t,n}
\right),
\label{eq:parallel_factorization}
\end{equation}
where $\mathcal H_{\leq(t,n)}$ is the prefix ending at $(p_{t,n},\mathbf S_{t,n})$, and $\mathcal B_{\mathrm{mask}}$ denotes the masked coordinates.

\noindent{\textbf{Training}.}
During training, we randomly mask one to four coordinates in each block. SGPD predicts all masked coordinate tokens in parallel under the state-aware attention mask. To provide distance-aware supervision, we use a Gaussian target distribution centered on each ground-truth coordinate instead of a one-hot label. This supervision distinguishes small coordinate deviations from large ones by assigning target probabilities according to their distance from the ground truth. For coordinate $k$ with quantized ground-truth value $v^*_{t,n,k}$, the distribution over $v\in\{0,\ldots,999\}$ is:
\begin{equation}
q_\sigma(v\mid v^*_{t,n,k})
=
\frac{
\exp\!\left[-(v-v^*_{t,n,k})^2/(2\sigma^2)\right]
}{
\sum_{u=0}^{999}
\exp\!\left[-(u-v^*_{t,n,k})^2/(2\sigma^2)\right]
}.
\label{eq:gaussian_coordinate_target}
\end{equation}
Here, $\sigma$ is the standard deviation of the Gaussian target, measured in coordinate-bin units. We minimize the cross-entropy with these soft targets over all masked coordinates:
\begin{equation}
\mathcal L_{\mathrm{box}}
=
-\frac{1}{N_{\mathrm{mask}}}
\sum_{t=1}^{T}\sum_{n=1}^{N_t}
\sum_{k\in\mathcal M_{t,n}}
\sum_{v=0}^{999}
q_\sigma(v\mid v^*_{t,n,k})
\log p_\theta\!\left(
v\mid\mathcal H_{\leq(t,n)},\widetilde{\mathcal B}_{t,n}
\right),
\label{eq:loss_box}
\end{equation}
where $N_{\mathrm{mask}}=\sum_{t,n}|\mathcal M_{t,n}|$. Algorithm~\ref{alg:sgpd_train} summarizes SGPD training.

\begingroup
\newcommand{\sgpdalgrow}[3]{#1: & \hspace*{#2em}\parbox[t]{\dimexpr\linewidth-#2em\relax}{\raggedright\strut #3\strut}\\}
\setlength{\parindent}{0pt}
\setlength{\intextsep}{1\baselineskip}

\begin{algorithm}[H]
\caption{Training of SGPD}
\label{alg:sgpd_train}
\textbf{Input:} $p_\theta$; images $I$; query $\mathcal Q$; trajectory $\mathcal H$; ground-truth boxes $\{\mathbf b^*_{t,n}\}$.
\par\smallskip

\begingroup
\renewcommand{\arraystretch}{1.06}
\setlength{\tabcolsep}{0pt}
\begin{tabularx}{\linewidth}{@{}r@{\hspace{0.7em}}X@{}}
\sgpdalgrow{1}{0}{\textbf{for each} $(t,n)$ \textbf{do}}
\sgpdalgrow{2}{1.3}{$\mathcal B_{t,n}\gets\operatorname{Encode}(\mathbf b^*_{t,n})$ \quad\textit{// one token per coordinate}}
\sgpdalgrow{3}{1.3}{Sample $1$--$4$ coordinate positions as $\mathcal M_{t,n}$.}
\sgpdalgrow{4}{1.3}{$\widetilde{\mathcal B}_{t,n}\gets\mathcal B_{t,n};\quad \widetilde{\mathcal B}_{t,n}[\mathcal M_{t,n}]\gets[\mathrm{MASK}]$}
\sgpdalgrow{5}{0}{\textbf{end for}}
\sgpdalgrow{6}{0}{Construct $\widetilde{\mathcal H}_{\mathrm{in}}$ from $\mathcal H$ and $\{\widetilde{\mathcal B}_{t,n}\}$ (Eq.~(\ref{eq:expanded_trajectory})).}
\sgpdalgrow{7}{0}{Predict all masked coordinates under the state-aware attention mask (Eq.~(\ref{eq:parallel_factorization})).}
\sgpdalgrow{8}{0}{Compute Gaussian targets and $\mathcal L_{\mathrm{box}}$ (Eqs.~(\ref{eq:gaussian_coordinate_target}) and~(\ref{eq:loss_box})).}
\sgpdalgrow{9}{0}{Optimize the joint SFT objective $\mathcal L_{\mathrm{SFT}}$.}
\end{tabularx}
\endgroup
\end{algorithm}

\begin{algorithm}[H]
\caption{Inference of SGPD}
\label{alg:sgpd_infer}
\textbf{Input:} $p_\theta$; images $I$; query $\mathcal Q$; trajectory $\mathcal H$.
\par\smallskip

\begingroup
\renewcommand{\arraystretch}{1.06}
\setlength{\tabcolsep}{0pt}
\begin{tabularx}{\linewidth}{@{}r@{\hspace{0.7em}}X@{}}
\sgpdalgrow{1}{0}{$\mathcal B_{t,n}\gets[\mathrm{MASK}]^4,\quad\forall(t,n)$}
\sgpdalgrow{2}{0}{\textbf{for} $r=1,\ldots,4$ \textbf{do}}
\sgpdalgrow{3}{1.3}{Construct $\widetilde{\mathcal H}^{(r)}$ from $\mathcal H$ and the current $\{\mathcal B_{t,n}\}$ (Eq.~(\ref{eq:expanded_trajectory})).}
\sgpdalgrow{4}{1.3}{Compute $\{p_{r,k}(v)\}$ for all blocks using the state-aware attention mask (Eq.~(\ref{eq:parallel_factorization})).}
\sgpdalgrow{5}{1.3}{\textbf{for each} $\mathcal B_{t,n}$ \textbf{in parallel do}}
\sgpdalgrow{6}{2.6}{$\mathcal C_r\gets\{k:\mathcal B_{t,n}[k]=[\mathrm{MASK}]\}$}
\sgpdalgrow{7}{2.6}{Determine $\mathcal I_r(k)$ from recovered coordinates and box constraints, $k\in\mathcal C_r$.}
\sgpdalgrow{8}{2.6}{$\mathcal V_r(k)\gets\mathcal I_r(k)\cap\{0,\ldots,999\},\quad k\in\mathcal C_r$}
\sgpdalgrow{9}{2.6}{$S_r(k,v)\gets\log p_{r,k}(v),\quad k\in\mathcal C_r,\ v\in\mathcal V_r(k)$}
\sgpdalgrow{10}{2.6}{$\hat v_r(k)\gets\operatorname*{arg\,max}_{v\in\mathcal V_r(k)}S_r(k,v),\quad k\in\mathcal C_r$}
\sgpdalgrow{11}{2.6}{$k_r^*\gets\operatorname*{arg\,max}_{k\in\mathcal C_r}S_r(k,\hat v_r(k))$}
\sgpdalgrow{12}{2.6}{Replace the mask at $k_r^*$ with the token for $\hat v_r(k_r^*)$.}
\sgpdalgrow{13}{1.3}{\textbf{end for}}
\sgpdalgrow{14}{0}{\textbf{end for}}
\end{tabularx}
\endgroup

\par\smallskip
\textbf{Output:} Boxes decoded from $\{\mathcal B_{t,n}\}$, grouped by target phrase $t$.
\end{algorithm}

\endgroup

\noindent{\textbf{Inference}.}
At inference, coordinate blocks are initialized with four mask tokens and decoded over $R$ rounds. Within each block, we omit the indices $(t,n)$ and denote the unrecovered coordinates by $\mathcal C_r$. For each $k\in\mathcal C_r$, previously decoded coordinates determine a feasible interval $\mathcal I_r(k)$ consistent with the box constraints $x_1<x_2$ and $y_1<y_2$. The feasible candidate set is $\mathcal V_r(k)=\mathcal I_r(k)\cap\{0,\ldots,999\}$. At round $r$, let $p_{r,k}(v)$ denote the predicted probability of value $v$ at coordinate position $k$. We score all feasible candidates and select one coordinate as follows:
\begin{equation}
S_r(k,v)=\log p_{r,k}(v),\qquad
\hat v_r(k)=\arg\max_{v\in\mathcal V_r(k)}S_r(k,v),\qquad
k_r^*=\arg\max_{k\in\mathcal C_r}S_r(k,\hat v_r(k)).
\label{eq:coordinate_selection}
\end{equation}
The selected value $\hat v_r(k_r^*)$ replaces the mask token at position $k_r^*$. The remaining coordinates stay masked, and their feasible intervals are updated for the next round. Since each block recovers one coordinate per round, all boxes are decoded simultaneously in $R=4$ geometry-constrained rounds. SGPD thus eliminates cross-box autoregression and makes coordinate-decoding depth independent of the number of boxes. Algorithm~\ref{alg:sgpd_infer} summarizes SGPD inference.

\section{Training Pipeline}
We train ReferAnything using three-stage supervised fine-tuning (SFT), followed by reinforcement learning (RL).
During SFT, we initialize  latent slots with ground-truth region features and progressively replace these inputs with model-generated continuous region latents to reduce the gap between teacher-forced training and autoregressive latent generation at inference.
During RL, we combine GRPO's outcome-level rewards with dual-teacher on-policy self-distillation for step-level supervision of target selection and coordinate refinement.

\subsection{Supervised Fine-Tuning}\label{sec:curriculum_sft}
To improve training efficiency, we compute AGLR's region latent generation and SGPD's masked coordinate decoding in a single final forward computation.
The SFT objective combines next-token prediction for text and spatial anchor tokens with region-state supervision and masked coordinate prediction:
\begin{equation}
\mathcal L_{\mathrm{SFT}}
=\lambda_{\mathrm{txt}}\mathcal L_{\mathrm{txt}}
+\lambda_{\mathrm{region}}\mathcal L_{\mathrm{region}}
+\lambda_{\mathrm{box}}\mathcal L_{\mathrm{box}},
\label{eq:loss_sft}
\end{equation}
where $\mathcal L_{\mathrm{region}}$ and $\mathcal L_{\mathrm{box}}$ are defined in Equations \eqref{eq:loss_region} and \eqref{eq:loss_box}, respectively.
For samples without annotated regions, such as reject queries, we apply only $\mathcal L_{\mathrm{txt}}$.
Unlike token generation, which uses the embedding of a predicted discrete token as the next input, latent generation directly feeds back the predicted hidden state as a continuous input embedding.
To help the model learn to use its own predictions as continuous inputs, we progressively replace ground-truth region features with model-generated region latents.
Specifically, we flatten the spatial dimensions of the target-region feature map $\mathbf V^*_{t,n}$ defined in Equation~\ref{eq:pool_fea} in row-major order and apply one-dimensional adaptive average pooling to initialize the latent inputs:
\begin{equation}
\mathbf T_{t,n}
=
\operatorname{Pool}_{1\mathrm D,M}\!\left(
\operatorname{sg}\!\left[
\operatorname{Flatten}_{\mathrm{row}}(\mathbf V^*_{t,n})
\right]\right)
\in\mathbb R^{M\times d_v},
\label{eq:teacher_init}
\end{equation}
where $\operatorname{sg}$ denotes stop-gradient and $M$ is the number of latent slots per region.
For each micro-batch, we sample a shared rollout depth $K\in\{0,\ldots,M\}$ and perform $K$ rollouts without gradient computation, starting from $\mathbf T_{t,n}$.
At rollout $r$, we replace the $r$-th latent input of each region with the corresponding region latent generated by AGLR.
The ground-truth text and spatial anchors remain fixed throughout the rollouts.
After $K$ rollouts, we fill the latent slots in the expanded trajectory $\widetilde{\mathcal H}$ with the updated inputs.
We then perform a single forward computation with gradients enabled to jointly train AGLR and SGPD on this trajectory.
The region loss $\mathcal L_{\mathrm{region}}$ supervises the continuous region latents generated by AGLR, while $\mathcal L_{\mathrm{box}}$ supervises SGPD's masked coordinate predictions.

To stabilize early training, we initially sample small rollout depths so that latent inputs remain primarily ground-truth region features.
We gradually increase $K$ as training progresses to introduce more model-generated region latents.
Let $\rho\in[0,1]$ denote the fraction of training samples processed.
We increase the rollout depth between $\rho_{\mathrm{start}}$ and the rollout completion ratio $\rho_{\mathrm{full}}$.
We sample $K$ as:
\begin{equation}
\begin{aligned}
\eta &= \operatorname{clip}\!\left(
\frac{\rho-\rho_{\mathrm{start}}}
{\rho_{\mathrm{full}}-\rho_{\mathrm{start}}},0,1
\right),\\
k_0 &= \min(\lfloor M\eta\rfloor,M-1),\\
\pi &= \operatorname{clip}(M\eta-k_0,\epsilon,1-\epsilon),\\
K &= k_0+\operatorname{Bernoulli}(\pi).
\end{aligned}
\label{eq:curriculum_depth}
\end{equation}

Here, $\eta$ denotes the curriculum progress. We sample $K=k_0+1$ with probability $\pi$ and $K=k_0$ otherwise.
The small constant $\epsilon$ keeps $\pi$ within $[\epsilon,1-\epsilon]$, allowing both adjacent depths to be sampled. Before $\rho_{\mathrm{start}}$, we sample $K=0$ with probability $1-\epsilon$ and $K=1$ with probability $\epsilon$. After $\rho_{\mathrm{full}}$, we sample $K=M$ with probability $1-\epsilon$ and $K=M-1$ with probability $\epsilon$. This curriculum jointly trains AGLR and SGPD with an increasing proportion of model-generated region latents as inputs.

\DeclareRobustCommand{\rlrev}[1]{\textcolor{blue}{#1}}
\subsection{Dual-teacher On-policy Self-Distillation}

\begin{figure}[htbp]
    \centering
    \graphicspath{{referanything_ppt/}{figure/}}
    \includegraphics[width=\linewidth]{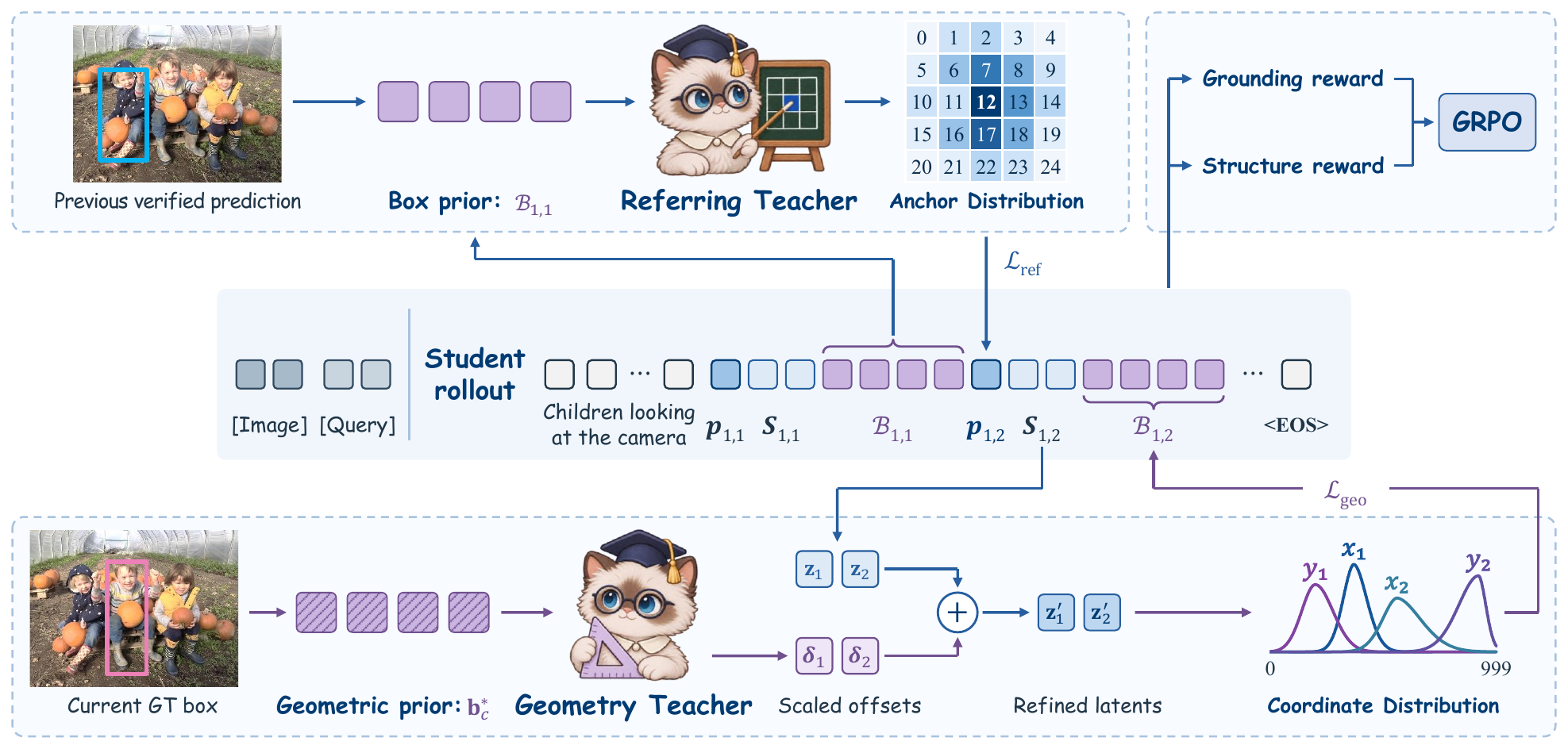}
\caption{Overview of Dual-teacher on-policy self-distillation. The referring teacher uses the student's verified box predictions from earlier regions to guide AGLR's selection of the next spatial anchor. The geometry teacher uses ground-truth boxes to optimize offsets to the region latents and distills the resulting coordinate distributions into SGPD. GRPO complements this step-level supervision with response-level rewards.}
    \label{fig:rl}
\end{figure}

We combine GRPO with dual-teacher on-policy self-distillation to provide response-level rewards and step-level supervision along student-generated trajectories.
As shown in Figure~\ref{fig:rl}, the student first generates a complete text-latent trajectory $\mathcal H$ through AGLR and decodes all boxes in parallel through SGPD.
We then replay the student-generated prefixes and use the decoded boxes to construct supervision from the two teachers.
Both teachers share the student parameters $\bar\theta$, which are frozen before each policy update.

\noindent{\textbf{Referring Teacher}.}
The referring teacher supervises AGLR's selection of the next spatial anchor.
For the $n$-th region of target phrase $a_t$, we use the student-generated prefix
$s=(\mathcal H_{<t},a_t,\mathcal S_{t,<n})$ and add a natural-language hint to the original query $\mathcal Q$:
\begin{equation}
\mathcal Q_{t,n}^{+} = \mathcal Q \oplus \operatorname{Hint}(\mathcal R_t,a_t,\mathcal B_{t,<n}),
\label{eq:rl_hint}
\end{equation}
where $\oplus$ denotes concatenation.
The hint specifies the current phrase $a_t$ and provides reference boxes $\mathcal R_t$ decoded for earlier phrases.
For $a_t$, we match the boxes decoded from its preceding region states to ground-truth boxes using an IoU threshold $\delta_{\mathrm{IoU}}$.
We include only the coordinate blocks in $\mathcal B_{t,<n}$ that correspond to matched predictions as box priors in the hint, with at most one prediction per ground-truth box.

We map the centers of unmatched ground-truth boxes to candidate anchor cells $\mathcal C_s$ using Equation~\ref{eq:anchor}.
The teacher predicts probabilities over all anchor cells from the image $I$, the augmented query $\mathcal Q_{t,n}^{+}$, and the prefix $s$.
When $\mathcal C_s$ is nonempty, we use the teacher's anchor probabilities to compute the candidate weights $w_c$ as:
\begin{equation}
    \ell_c=\log p_{\bar\theta}^{\mathrm{anc}}(c\mid I,\mathcal Q_{t,n}^{+},s),\qquad
    w_c =
    \frac{\exp(\ell_c)}
         {\sum_{i\in\mathcal C_s}\exp(\ell_i) + \max_{i\notin\mathcal C_s}\exp(\ell_i)},
    \qquad
    \alpha_s = \sum_{c\in\mathcal C_s} w_c .
\label{eq:rl_anchor_weights}
\end{equation}
The denominator combines the total probability within $\mathcal C_s$ and the highest probability outside it. We set $w_c=0$ for $c\notin\mathcal C_s$.
We normalize the candidate weights $w_c$ by their sum $\alpha_s$ to obtain the teacher distribution $q_s$ over candidate spatial anchors for the next region.
Given the same image $I$ and prefix $s$, the student uses the original query $\mathcal Q$ to predict its own anchor distribution.
We train the student to match $q_s$ and use $\alpha_s$ to weight the distillation loss at this prefix:
\begin{equation}
q_s(c)=\frac{w_c}{\alpha_s},
\qquad
\mathcal L_{\mathrm{ref}}(s)
=
\alpha_s D_{\mathrm{KL}}\!\left(
q_s\,\|\,p_\theta^{\mathrm{anc}}(\cdot\mid I,\mathcal Q,s)
\right).
\label{eq:rl_ref}
\end{equation}

\noindent{\textbf{Geometry Teacher}.}
The geometry teacher supervises SGPD's coordinate predictions.
We consider only cells in $\mathcal C_s$ that contain the center of exactly one unmatched target.
We select up to $K_{\mathrm{geo}}$ of these cells with the highest weights $w_c$ assigned by the referring teacher.
For each selected cell $c$, we quantize the four coordinates of its ground-truth box $\mathbf b_c^*$ to obtain the coordinate targets $\mathbf v_c^*=(v_{c,k}^*)_{k=1}^{4}$. We derive the spatial anchor token for cell $c$ from the center of the ground-truth box $\mathbf b_c^*$. Given the image $I$, the original query $\mathcal Q$, and the same student-generated prefix $s$, the geometry teacher generates $M$ initial continuous region latents conditioned on this anchor token.
To improve box localization, we keep the teacher parameters frozen and optimize only the latent offsets $\boldsymbol\delta\in\mathbb R^{M\times d}$.
For each region latent $\mathbf z_m$, we scale the offset $\boldsymbol\delta_m$ by the root mean square (RMS) of $\mathbf z_m$ to obtain the adjusted latent $\mathbf z'_m=\mathbf z_m+\operatorname{RMS}(\mathbf z_m)\boldsymbol\delta_m$.
With all four coordinate positions masked, let $Q_{c,k}(\cdot\mid\boldsymbol\delta)$ denote the teacher's first-round distribution for coordinate $k$ given the adjusted latents.
We minimize the coordinate cross-entropy with an offset penalty:
\begin{equation}
\mathcal L_{\mathrm{corr}}(\boldsymbol\delta;\mathbf v_c^*)=-\frac{1}{4}\sum_{k=1}^{4}\log Q_{c,k}(v^*_{c,k}\mid\boldsymbol\delta)+\frac{\lambda_\delta}{Md}\|\boldsymbol\delta\|_F^2,
\label{eq:rl_correction}
\end{equation}
where $\lambda_\delta=0.1$ controls the offset penalty.
After $N_{\mathrm{opt}}$ Adam steps with learning rate $\eta_{\mathrm{geo}}$, the optimized offsets $\boldsymbol\delta^*$ yield the refined teacher distributions $Q^*_{c,k}=Q_{c,k}(\cdot\mid\boldsymbol\delta^*)$.

We decode each box before and after refinement and compare its IoU with the ground-truth box.
We retain a cell in $\mathcal G_s$ if the refined box reaches an IoU of at least $\delta_{\mathrm{IoU}}$ and its IoU exceeds that of the unrefined box by at least $\delta_{\mathrm{gain}}$ in IoU.
For each retained cell, we set $m_{c,k}=1$ if refinement raises the teacher's first-round probability of the ground-truth value $v^*_{c,k}$, and $m_{c,k}=0$ otherwise.

For each retained cell $c$, the student uses the same image $I$, original query $\mathcal Q$, prefix $s$, and spatial anchor token for cell $c$ as the teacher.
The student generates its own continuous region latents, and SGPD predicts the first-round coordinate distribution $p_{\theta,k}^{(1)}(\cdot\mid I,\mathcal Q,s,c)$ from these latents.
We train the student to match the refined teacher distributions on the selected coordinates and weight each candidate's loss by $w_c$:
\begin{equation}
\mathcal L_{\mathrm{geo}}(s)=\sum_{c\in\mathcal G_s}\frac{w_c}{4}\sum_{k=1}^{4}m_{c,k}\,D_{\mathrm{KL}}\!\left(Q^*_{c,k}\,\|\,p_{\theta,k}^{(1)}(\cdot\mid I,\mathcal Q,s,c)\right).
\label{eq:rl_distill}
\end{equation}

\noindent{\textbf{Grounding Rewards and Policy Optimization}.}
We use GRPO~\citep{shao2024deepseekmath} to complement step-level distillation with response-level rewards.
For each input, we sample $G$ responses at temperature $\tau$.
AGLR first generates a text-latent trajectory by sampling text and spatial anchor tokens and generating the corresponding continuous region latents.
SGPD then decodes the boxes in parallel, sampling one masked coordinate position and a geometrically valid value for that position in each box per round.

We average the grounding and structure rewards over the target phrases in each response. For the grounding reward $R_j^{\mathrm{gnd}}$, we match predictions to ground-truth targets using Hungarian matching. We score matched boxes by IoU.
For matched points, the score is $1-d_{\mathrm{pt}}/\sqrt{2}$, where $d_{\mathrm{pt}}$ is the Euclidean distance between the predicted and ground-truth points in normalized image coordinates.
The structure reward $R_j^{\mathrm{str}}$ measures how closely the predicted phrases, image assignments, and object counts match the ground-truth annotations. We compute the total reward $R_j$ and normalize it within the group to obtain the advantage $A_j$:
\begin{equation}
\begin{aligned}
R_j
= \lambda_{\mathrm{gnd}}R_j^{\mathrm{gnd}}
+\lambda_{\mathrm{str}}R_j^{\mathrm{str}}, \qquad
A_j
= \frac{R_j-\overline R}
{\operatorname{std}(R_1,\ldots,R_G)+\epsilon_{\mathrm{adv}}},
\end{aligned}
\label{eq:rl_reward}
\end{equation}
where $\overline R$ is the mean reward across the $G$ responses and $\epsilon_{\mathrm{adv}}=10^{-6}$ prevents division by zero.
We apply the advantage $A_j$ only to the text tokens, spatial anchor tokens, and EOS token generated by AGLR.
Let $L_j$ be the number of these tokens in response $j$.
For token $i$, $\omega_{j,i}$ is the ratio of its probability under the current policy to that under the rollout policy.
We use a clipping parameter $\epsilon_{\mathrm{clip}}$ and a KL regularization weight $\beta$.
The GRPO loss is:
\begin{equation}
\begin{aligned}
g_{j,i}
&=
\min\!\left(
\omega_{j,i}A_j,\,
\operatorname{clip}\!\left(
\omega_{j,i},
1-\epsilon_{\mathrm{clip}},
1+\epsilon_{\mathrm{clip}}
\right)A_j
\right),\\
\mathcal L_{\mathrm{GRPO}}
&=
\beta\mathcal L_{\mathrm{KL}}
-\frac{1}{G}\sum_{j=1}^{G}\frac{1}{L_j}
\sum_{i=1}^{L_j}
\begin{cases}
g_{j,i}, & A_j\geq0,\\
\max\{g_{j,i},\kappa A_j\}, & A_j<0.
\end{cases}
\end{aligned}
\label{eq:rl_clip}
\end{equation}
For negative advantages, we use dual clipping with $\kappa=3$.
We estimate the mean KL penalty between the current policy and the frozen SFT model  for AGLR and SGPD, and sum the two terms to obtain $\mathcal L_{\mathrm{KL}}$.

\noindent{\textbf{Overall Objective}.}
During RL, we also use ground-truth annotations to supervise AGLR's token predictions and SGPD's coordinate predictions.
For AGLR, $\mathcal L_{\mathrm{txt}}^{\mathrm{GT}}$ is the next-token cross-entropy loss with model-generated region latents as inputs.
For SGPD, $\mathcal L_{\mathrm{box}}^{\mathrm{GT}}$ is the cross-entropy loss against the ground-truth coordinate tokens, with all four coordinate positions masked.
Overall, these losses are combined as follows:
\begin{equation}
\mathcal L_{\mathrm{RL}}
=
\mathcal L_{\mathrm{GRPO}}
+\lambda_{\mathrm{ref}}\mathcal L_{\mathrm{ref}}
+\lambda_{\mathrm{geo}}\mathcal L_{\mathrm{geo}}
+\lambda_{\mathrm{txt}}^{\mathrm{GT}}\mathcal L_{\mathrm{txt}}^{\mathrm{GT}}
+\lambda_{\mathrm{box}}^{\mathrm{GT}}\mathcal L_{\mathrm{box}}^{\mathrm{GT}}.
\label{eq:rl_loss}
\end{equation}

%% file: section/03_data_engine.tex
\section{Data Construction}

\subsection{Data Engine}
\begin{figure*}[t]
    \centering
    \includegraphics[width=\textwidth]{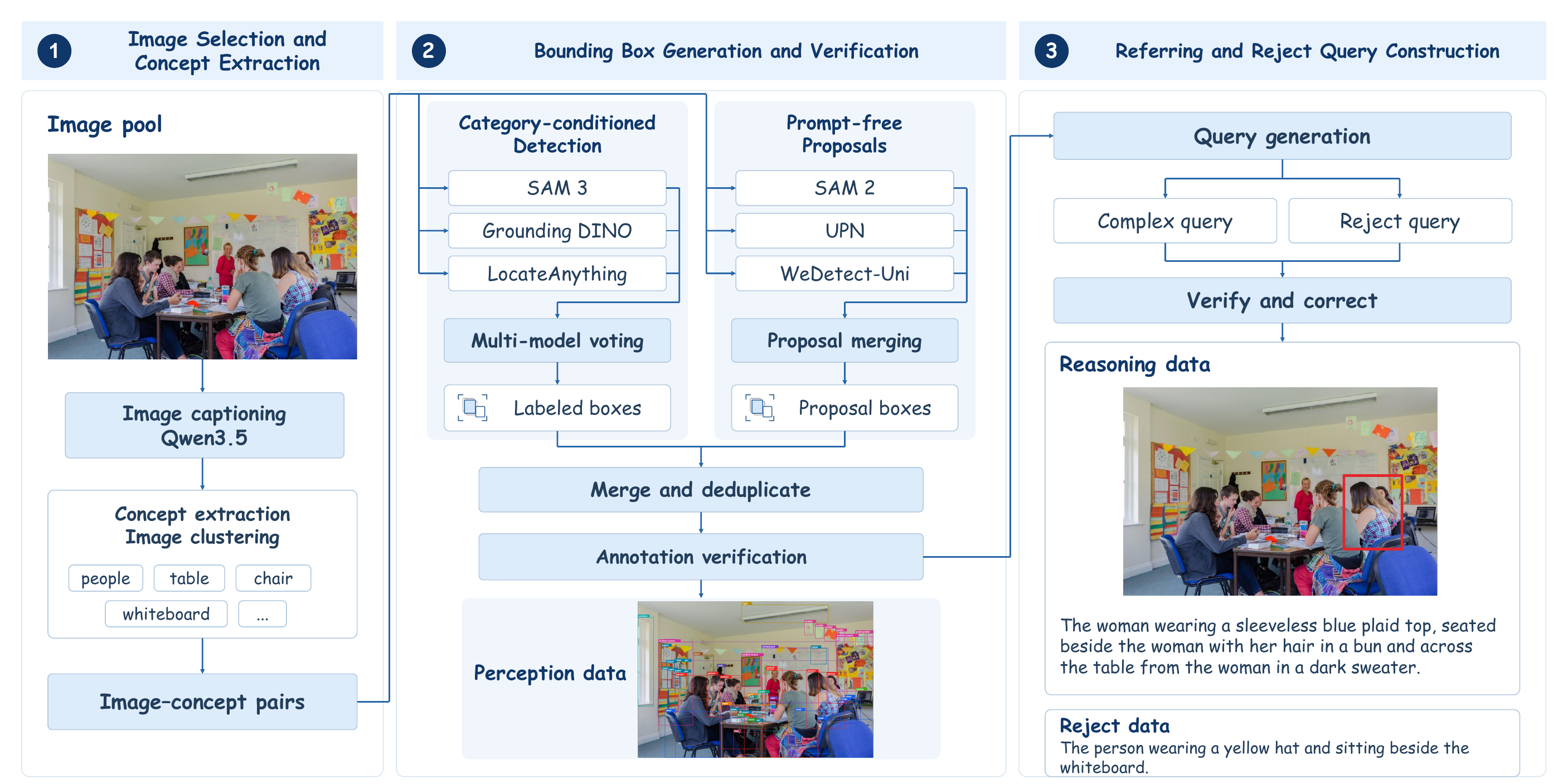}
    \caption{Overview of the ReferAnything data engine for constructing perception, reasoning, and reject grounding data.}
    \label{fig:data_engine}
\end{figure*}

We construct large-scale grounding data using images collected from LAION~\citep{schuhmann2022laion}, COYO~\citep{kakaobrain2022coyo-700m}, and SA-1B~\citep{kirillov2023segment}. As illustrated in Fig.~\ref{fig:data_engine}, our data engine consists of three stages: (1) Image Selection and Concept Extraction, (2) Bounding Box Generation and Verification, and (3) Referring and Reject Query Construction. The pipeline produces perception data with verified object annotations, reasoning data with complex referring expressions, and negative samples with no valid target.

\textbf{Image Selection and Concept Extraction.} For each image, we prompt Qwen3.5-27B to generate a detailed description of visible objects, their attributes, and relationships. We extract category concepts from these descriptions and use them to group images and select image–concept pairs for annotation. The selected concepts serve as category queries for subsequent object detection.

\textbf{ Bounding Box Generation and Verification. }  For each selected image, we generate candidate bounding boxes through two branches. The category-conditioned branch uses SAM3~\citep{carion2026sam}, Grounding DINO~\citep{liu2024grounding}, and LocateAnything~\citep{wang2026locateanything} to detect objects matching the category queries and combines their predictions through multi-model voting. The prompt-free branch uses SAM2~\citep{ravi2025sam}, UPN~\citep{jiang2024chatrextamingmultimodalllm}, and WeDetect-Uni~\citep{fu2026wedetect} to generate additional region proposals.
We merge the predictions from both branches and remove duplicate boxes, then use Qwen3.5-35B-A3B to verify bounding boxes and assign category labels. For each candidate box, the model receives the full image, the corresponding region crop, and the category label when available. It checks whether the box accurately localizes the object, verifies existing category labels, and generates labels for unlabeled regions.
We use the verified annotations to construct perception data and generate complex queries in the next stage.

\textbf{Referring and Reject Query Construction.} For each annotated image, we generate complex referring expressions that identify one or multiple targets through visual attributes, spatial relations, and references to other objects. We also construct reject queries with no matching target in the image. Each query is checked against the image and annotations to correct inaccurate descriptions and target assignments. We pair verified referring expressions with their corresponding target boxes to construct reasoning data, and assign empty target annotations to reject queries to construct negative samples.

\subsection{Data Sampling}

We combine public grounding datasets with the data generated by our data engine to prepare the training data for each stage. Before sampling, we remove samples with incomplete or inconsistent annotations, invalid coordinates, or duplicate image–query pairs. We then select samples based on task coverage, category distribution, and sample complexity, with sampling proportions adjusted across the three training stages.

\textbf{Sample Complexity.}
We characterize sample complexity along five dimensions: target size, target count, query length, entity count, and semantic complexity. Target size is measured by the ratio of bounding-box area to image area, with smaller targets receiving higher complexity scores. For multi-target samples, we average the area complexity scores over all target boxes. Target count measures the number of output targets, with larger sets receiving higher scores. Query length is measured in words after removing fixed instruction templates. The entity count is estimated from the number of noun phrases referring to targets and reference objects. Semantic complexity captures the attributes and relationships used to identify targets, with higher scores assigned to queries that combine attributes, spatial relations, or comparisons. We map each dimension to a score in $[0,1]$.

We denote the normalized complexity scores for target size, target count, query length, entity count, and semantic complexity by $S_{\mathrm{area}}$, $S_{\mathrm{count}}$, $S_{\mathrm{length}}$, $S_{\mathrm{entity}}$, and $S_{\mathrm{semantic}}$, respectively.
For perception tasks, we combine target size and count into a single complexity score as follows:
\begin{equation}
S_{\mathrm{perception}} = 0.55S_{\mathrm{area}} + 0.45S_{\mathrm{count}}.
\end{equation}
For reasoning tasks, we additionally incorporate query length, entity count, and semantic complexity:
\begin{equation}
\begin{aligned}
S_{\mathrm{reasoning}} ={}&
0.15S_{\mathrm{area}} + 0.1S_{\mathrm{count}}
+ 0.2S_{\mathrm{length}} 
+ 0.25S_{\mathrm{entity}} + 0.3S_{\mathrm{semantic}}.
\end{aligned}
\end{equation}
These scores guide sample selection within each task, while the diversity of categories and expressions is also considered. We adjust the sampling proportions according to the objectives of each stage. Negative samples are selected separately and are not included in complexity scoring.

\begin{figure}[t]
\includegraphics[width=\linewidth]{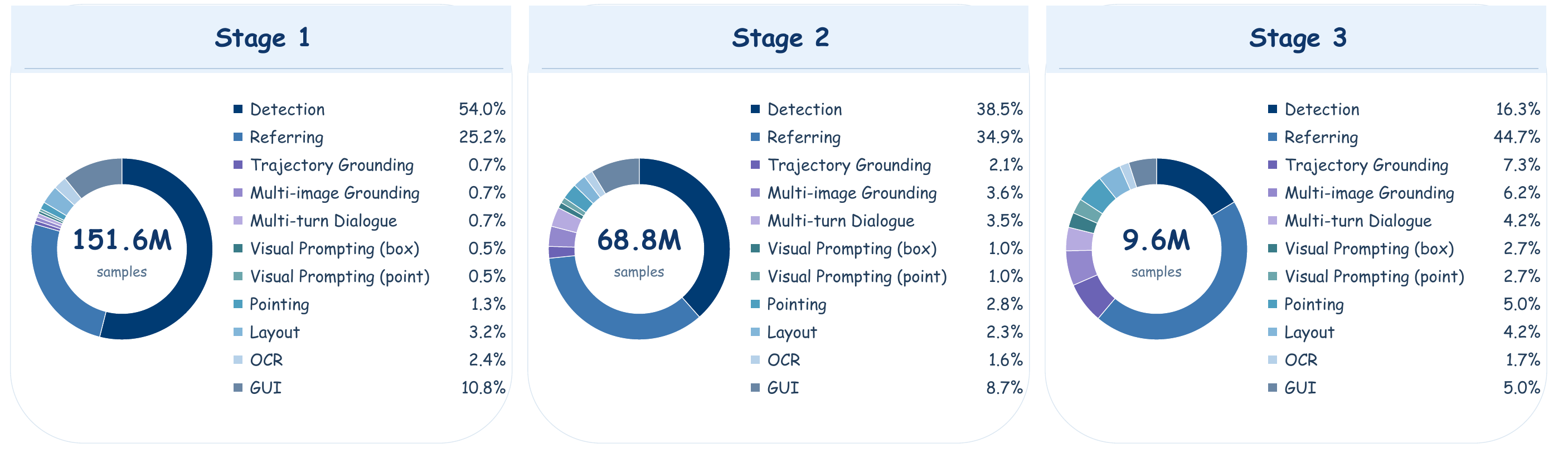}
\caption{Task distribution across the three SFT stages. Ring segments show task proportions, and center labels show the number of training samples in millions.}
\label{fig:data_composition}
\end{figure}

\textbf{Data Composition.}
As shown in Figure~\ref{fig:data_composition}, the SFT task mixture shifts from broad perception coverage toward diverse queries and challenging grounding cases. In Stage 1, we sample across grounding tasks, object categories, and visual domains to establish the correspondence between visual targets and instructions. 
Stage 2 increases query diversity through descriptions involving attributes, spatial relations, ordering, and comparisons,  as well as multi-target, multi-image, trajectory-level, and multi-turn grounding.
Stage 3 emphasizes challenging samples involving small targets, visually similar objects, and complex references. For GUI, OCR, and layout grounding, sample selection also considers interface element size, text characteristics, and document structure. Samples from earlier stages are replayed to preserve coverage of basic tasks.

For RL, we select approximately 16K samples from the Stage 3 SFT data and retain their original queries and annotations. The selected data consists of 35\% referring, 25\% detection, 10\% trajectory grounding, and 10\% multi-turn dialogue samples. The remaining 20\% includes multi-image grounding, visual prompting, pointing, layout, OCR, and GUI. Within each task, we prioritize samples that pose challenges for target selection and coordinate refinement, as well as those with frequent missed instances.

\subsection{Data Statistics and Distribution}

Table~\ref{tab:sft_data_distribution} summarizes the public data sources for eight grounding task groups: detection, referring, multi-image/trajectory/multi-turn grounding, visual-prompt grounding, pointing, layout grounding, OCR, and GUI grounding. We combine public data with data generated by our data engine and sample 151.6M, 68.8M, and 9.6M training samples for the three SFT stages, respectively.

\begin{table*}[t]
\centering
\caption{Public data sources for the eight grounding task groups. Multi-image/Step/Turn denotes multi-image, trajectory-level, and multi-turn grounding.}
\label{tab:sft_data_distribution}
\small
\setlength{\tabcolsep}{5pt}
\renewcommand{\arraystretch}{1.12}
\begin{tabularx}{\textwidth}{
    >{\raggedright\arraybackslash}p{0.17\textwidth}
    >{\raggedright\arraybackslash}X
}
\toprule
Task & Datasets \\
\midrule
Detection &
Objects365~\citep{Shao_2019_ICCV},
Open Images~\citep{DBLP:journals/ijcv/KuznetsovaRAUKP20},
Visual Genome~\citep{Krishna2017},
COCO~\citep{lin2014microsoft},
LVIS~\citep{gupta2019lvis},
V3Det~\citep{wang2023v3det},
VisDrone~\citep{zhu2021detection},
BDD100K~\citep{bdd100k},
CrowdHuman~\citep{shao2018crowdhuman},
EgoObjects~\citep{zhu2023egoobjects},
MOT17Det~\citep{dendorfer2020motchallengebenchmarksinglecameramultiple},
MOT20Det~\citep{dendorfer2020mot20benchmarkmultiobject},
nuImages~\citep{nuscenes2019},
OWDOD~\citep{open_world_dense_object_detection},
PACO~\citep{ramanathan2023paco},
PartImageNet~\citep{he2021partimagenet},
ODinW~\citep{li2022elevater}
\\
\midrule
Referring &
Visual Genome~\citep{Krishna2017},
RefCOCO~\citep{yu2016modeling},
RefCOCO+~\citep{yu2016modeling},
RefCOCOg~\citep{mao2016generation},
G-RefCOCO~\citep{liu2023gres},
Rexverse-2M~\citep{jiang2024chatrextamingmultimodalllm},
REIRCOCO~\citep{hao2025referring},
HumanRef-CoT-45k~\citep{jiang2026rex},
ReasonSeg~\citep{lai2023lisa},
Flickr30K~\citep{flickr30k,flickrentitiesijcv},
HumanParts~\citep{li2019detector},
RoboAfford~\citep{tang2025roboafford}
\\
\midrule
Multi-image/Step/Turn &
MGrounding-630k~\citep{li2025migician},
RefCOCO~\citep{yu2016modeling},
RefCOCO+~\citep{yu2016modeling},
RefCOCOg~\citep{mao2016generation}
\\
\midrule
Visual Prompt &
COCO~\citep{lin2014microsoft},
LVIS~\citep{gupta2019lvis},
OmniRef~\citep{zheng2025omni}
\\
\midrule
Pointing &
CoSyn-Point~\citep{yang2025scaling},
PixMo-Points~\citep{molmo2024},
RoboAfford~\citep{tang2025roboafford}
\\
\midrule
Layout &
CDLA~\citep{cdla},
DocLayNet~\citep{pfitzmann2022doclaynet},
M6Doc~\citep{Cheng_2023_CVPR},
PubLayNet~\citep{zhong2019publaynet},
TableBank~\citep{li2019tablebank},
TabRecSet~\citep{yang2023large}
\\
\midrule
OCR &
ArT~\citep{chng2019icdar2019robustreadingchallenge},
BLIP3-OCR-200M~\citep{xue2025xgenmmblip3familyopen},
COCO-Text~\citep{veit2016cocotextdatasetbenchmarktext},
HierText~\citep{long2022towards},
ICDAR 2013~\citep{Karatzas_2013},
ICDAR 2015~\citep{Karatzas2015},
OCR-IDL~\citep{biten2022ocr},
LSVT~\citep{sun2019icdar2019competitionlargescale},
RCTW-17~\citep{shi2018icdar2017competitionreadingchinese},
ReCTS~\citep{Zhang_2019},
SROIE~\citep{huang2021icdar2019competitionscannedreceipt},
TextOCR~\citep{Singh_2021_CVPR},
WildReceipt~\citep{sun2021spatial}
\\
\midrule
GUI &
Aguvis~\citep{xu2025aguvisunifiedpurevision},
GroundCUA~\citep{feizi2025groundingcomputeruseagents},
OS-Atlas~\citep{wu2025osatlas},
ScaleCUA~\citep{liu2025scalecua},
GTA1~\citep{yang2025gta1},
MultiUI~\citep{liu2024harnessingwebpageuistextrich},
DeskForge-1M~\citep{gurbuz2026deskforge}
\\
\bottomrule
\end{tabularx}
\end{table*}

%% file: section/05_experiment.tex
\section{Experiments}

\subsection{Implementation Details}

ReferAnything is built on Qwen3-VL-2B-Instruct and Qwen3-VL-4B-Instruct. We train both models through three SFT stages using 151.6M, 68.8M, and 9.6M examples, respectively, initializing each subsequent stage from the preceding checkpoint. The vision encoder and visual merger remain frozen, while the LLM and region decoder are optimized jointly. The LLM and region decoder share learning rates of $2\times10^{-5}$, $1\times10^{-5}$, and $5\times10^{-6}$ across three stages. We use AdamW, BF16 precision, and dynamic sequence packing with a token budget of 16,384 per GPU per micro-batch. Detailed configurations are provided in Table~\ref{tab:training_config}.

For AGLR, we use a $5\times5$ spatial anchor grid and $M=2$ continuous visual latents per region state. The auxiliary region decoder uses a $4\times4$ grid of positional queries and eight attention heads. The loss weights are $\lambda_{\mathrm{txt}}=1.0$, $\lambda_{\mathrm{region}}=\lambda_{\mathrm{box}}=0.8$, $\lambda_{\mathrm{visual}}=0.2$, and $\lambda_{\mathrm{spatial}}=0.75$. For SGPD, we introduce 1,000 dedicated coordinate tokens, \texttt{<b\_000>}--\texttt{<b\_999>}. We initialize each coordinate token's input embedding and output weights by averaging the corresponding pretrained weights of the digits in its coordinate value.  We use Gaussian soft targets with $\sigma=1.0$ in coordinate-bin units. At inference, SGPD decodes all coordinate blocks in parallel in four geometry-constrained rounds.

For RL with dual-teacher on-policy self-distillation, we initialize the policy from the Stage 3 SFT checkpoint and train for one epoch on 32 NVIDIA A800 GPUs across four nodes. We use AdamW with a learning rate of $1\times10^{-6}$, a weight decay of $0.01$, and a global batch size of 32 prompts. For each prompt, we sample $G=8$ responses at a temperature of $\tau=0.9$, with a maximum response length of 1,024 tokens. The policy clipping ratio and KL regularization coefficient are set to $\epsilon_{\mathrm{clip}}=0.2$ and $\beta=0.001$, respectively. The weights for the grounding reward and structure reward are set to $\lambda_{\mathrm{gnd}}=0.8$ and $\lambda_{\mathrm{str}}=0.2$, respectively. We select up to $K_{\mathrm{geo}}=2$ candidate instances per grounding decision for geometric refinement. The geometry teacher optimizes the region latents through $N_{\mathrm{opt}}=4$ Adam steps with a learning rate of $\eta_{\mathrm{geo}}=0.05$. The minimum IoU threshold and the required IoU improvement are set to $\delta_{\mathrm{IoU}}=0.5$ and $\delta_{\mathrm{gain}}=0.05$, respectively. The loss weights for referring distillation and geometric distillation are set to $\lambda_{\mathrm{ref}}=\lambda_{\mathrm{geo}}=0.1$. We further set the loss weights for ground-truth supervision to $\lambda_{\mathrm{txt}}^{\mathrm{GT}}=\lambda_{\mathrm{box}}^{\mathrm{GT}}=0.1$.

\begin{table*}[t]
\centering
\setlength{\tabcolsep}{5pt}
\renewcommand{\arraystretch}{1.08}
\caption{Training configurations for the three SFT stages of ReferAnything.}
\label{tab:training_config}
\begin{tabularx}{\textwidth}{
    @{}>{\raggedright\arraybackslash}X
    *{3}{>{\centering\arraybackslash}p{0.17\textwidth}}@{}
}
\toprule
Hyperparameter & Stage 1 & Stage 2 & Stage 3 \\
\midrule
Training samples & 151.6M & 68.8M & 9.6M \\
LLM learning rate
    & $2\times10^{-5}$ & $1\times10^{-5}$ & $5\times10^{-6}$ \\
Region decoder learning rate
    & $2\times10^{-5}$ & $1\times10^{-5}$ & $5\times10^{-6}$ \\
Optimizer & AdamW & AdamW & AdamW \\
Warmup ratio & 0.1 & 0.05 & 0 \\
Packing token budget per GPU
    & 16,384 & 16,384 & 16,384 \\
Maximum image tokens & 1,024 & 1,280 & 2,048 \\
Rollout completion ratio $\rho_{\mathrm{full}}$ & 0.7 & 0.6 & 0.5 \\
Number of GPUs & 160 & 160 & 32 \\
\bottomrule
\end{tabularx}
\end{table*}

\subsection{Main Results}

We evaluate ReferAnything on visual grounding benchmarks spanning detection, referring, visual-prompt grounding, pointing, multi-image grounding, multi-turn grounding, trajectory-level grounding, GUI grounding, layout grounding, and OCR. For each task, we describe the evaluation datasets, settings, and metrics, and compare our 2B and 4B models with general-purpose MLLMs and specialized grounding models.

\subsubsection{General Object Detection}

\input{table/tab_det}

\textbf{Benchmarks.}
We evaluate object detection on COCO~\citep{lin2014microsoft}, LVIS~\citep{gupta2019lvis}, and OdinW-13~\citep{li2022elevater}. For COCO, we use the 2017 validation split, which contains 5,000 images covering 80 object categories. LVIS evaluates detection over a large, long-tailed vocabulary of more than 1,200 categories. OdinW-13 comprises 13 detection datasets spanning diverse domains.

\textbf{Metrics.}
Average Precision (AP) is the standard metric for object detection, but its reliance on detection confidence scores limits its direct application to MLLM-based grounding.
Following Rex-Omni~\citep{jiang2026detect} and LocateAnything~\citep{wang2026locateanything}, we report F1 scores, the harmonic mean of precision and recall. For COCO and LVIS, we report F1 at IoU thresholds of 0.50 and 0.95, as well as the mean F1 over thresholds from 0.50 to 0.95 in increments of 0.05. For OdinW-13, we report mean F1 over the same thresholds.

\textbf{Results.}
As shown in Table 3, ReferAnything-4B achieves the highest mean F1 on all three detection benchmarks, reaching 65.2 on COCO, 58.7 on LVIS, and 70.3 on OdinW-13. Both the 2B and 4B models outperform the compared baselines at IoU=0.50 on COCO and LVIS, indicating broad object coverage across common and long-tailed categories. The results under the strict IoU=0.95 criterion further demonstrate precise localization. On OdinW-13, ReferAnything-4B improves over WeVisOne-VL-4B by 7.2 points, showing its ability to handle diverse visual domains, including aerial maritime scenes, aquariums, and thermal imagery.

\subsubsection{Referring Expression Comprehension}

\input{table/tab_rec}
\input{table/tab_complex_rec}
\input{table/tab_pbench}

\textbf{Benchmarks.}
We evaluate referring expression comprehension (REC) across single-target, multi-target, and no-target settings, covering detailed descriptions, visual distractors, and compositional reasoning. RefCOCO, RefCOCO+~\citep{yu2016modeling}, RefCOCOg~\citep{mao2016generation}, and Ref-L4~\citep{chen2025revisiting} evaluate single-target grounding with expressions ranging from short phrases to detailed descriptions.

We further evaluate on gRefCOCO~\citep{he2023grec}, which includes single-target, multi-target, and no-target expressions, and HumanRef~\citep{jiang2025referring}, which focuses on person-centric referring. GroundingME~\citep{li2026groundingme} tests similar-object discrimination, spatial relations, limited visibility, and rejection, while Ref-Adv-s~\citep{dong2026ref} introduces hard visual distractors. PR-Bench~\citep{gao2026mixture} evaluates fine-grained visual perception and compositional reasoning. ReasonSeg~\citep{lai2023lisa} requires identifying targets from indirect descriptions.
We additionally evaluate on Levels 0--4 of PBench~\citep{bevli2026falcon}, covering category recognition, fine-grained attributes, visible text, spatial relations, and object relationships. For ReasonSeg and PBench, we convert the ground-truth  masks into bounding boxes for evaluation.

\textbf{Metrics.} 
For RefCOCO, RefCOCO+, RefCOCOg, Ref-L4, GroundingME and Ref-Adv-s, we report F1@0.5. 
PR-Bench is evaluated using mean accuracy (mAcc) over its five target-present categories and no-target accuracy (N-Acc). 
For ReasonSeg, we report Pr@($F_1=1$, IoU$\geq$0.5), denoted as Pr. We report the same Pr metric and N-Acc on gRefCOCO.  For HumanRef, we report Density-F1 (DF1) and rejection score (Rej). 
For PBench, we report box-level macro-F1 for Levels 0--4 and their average (Avg).

\textbf{Results.}
As shown in Table~\ref{tab:rec_base}, ReferAnything achieves competitive results on RefCOCO, RefCOCO+, and RefCOCOg, demonstrating reliable grounding of single-target expressions. On Ref-L4, the 2B and 4B models reach 93.3 and 94.8, respectively, exceeding the best baseline by 3.3 and 4.8 points. These results show that the model maintains accurate localization when queries contain longer and more detailed descriptions.

The improvements are more pronounced on complex  referring benchmarks in Table~\ref{tab:complex_ref}. ReferAnything-4B exceeds the strongest baselines on GroundingME and Ref-Adv-s by 19.0 and 5.2 points, respectively, indicating effective target discrimination under limited visibility and hard visual distractors.
Results on PR-Bench and ReasonSeg further show that the model can combine fine-grained perception with compositional reasoning and identify targets from indirect descriptions. ReferAnything-4B also achieves the highest Pr on gRefCOCO and DF1 on HumanRef, demonstrating accurate grounding in multi-target and person-centric settings.

Beyond target localization, ReferAnything also shows substantial gains in rejecting queries without valid targets. ReferAnything-4B achieves 95.3 N-Acc on PR-Bench and 89.3 on gRefCOCO, exceeding the strongest baselines by 42.7 and 16.1 points, respectively. The model also obtains the highest rejection score of 86.2 on HumanRef, demonstrating consistent rejection performance across different referring settings.

We further evaluate on PBench to examine the improvements across different referring requirements. As shown in Table~\ref{tab:pbench}, ReferAnything-4B improves over its Qwen3-VL-4B backbone across all five levels and achieves the highest average score of 65.3. The model also achieves the best results on Levels 1--4, demonstrating accurate interpretation of expressions involving fine-grained attributes, visible text, spatial relations, and object relationships.

\subsubsection{Visual-Prompt Grounding}
\input{table/tab_visual_prompt}

\textbf{Benchmarks.} Visual prompts provide an intuitive alternative to textual descriptions when the target category is unknown or difficult to describe in words. 
We evaluate visual-prompt grounding on COCO and LVIS, where the model is required to detect all objects belonging to the same category as the reference object in the image. Following Rex-Omni~\citep{jiang2026detect} and T-Rex2~\citep{jiang2024trex2}, we randomly select one reference instance per ground-truth category in each image. 
We use the ground-truth bounding box of the reference instance as the box prompt and a point within the instance as the point prompt.

\textbf{Metrics.} We follow the same F1 evaluation protocol as in general object detection. For each dataset and prompt type, we report F1@0.5, F1@0.95, and F1@mIoU, where F1@mIoU denotes the mean F1 over IoU thresholds from 0.5 to 0.95 in increments of 0.05.

\textbf{Results.}
As shown in Table~\ref{tab:visual_prompt}, ReferAnything achieves the highest mean F1 on COCO and LVIS under both box and point prompts. With box prompts, ReferAnything-4B surpasses the best baseline by 9.4 points on COCO and 10.7 points on LVIS. The gains increase to 18.5 and 26.5 points, respectively, under point prompts, where the model must identify the reference category from a sparse spatial cue. ReferAnything-2B also outperforms all compared baselines in mean F1 across both datasets and prompt types. These results suggest that ReferAnything captures and preserves visual evidence from the reference object to identify and localize other instances of the same category.

\subsubsection{Object Pointing} 
\input{table/tab_pointing}

\textbf{Benchmarks.} Object pointing requires predicting a point within each target region specified by the query.  We evaluate category-guided object pointing on COCO and LVIS, covering common and long-tailed object categories, respectively. We also evaluate on Point-Bench~\citep{cheng2025pointarena}, which tests language-guided pointing beyond category-level object localization.

\textbf{Metrics.} On COCO and LVIS, a predicted point is correct if it falls within the ground-truth mask of the target instance. Each instance can be matched at most once. Following the pointing evaluation protocol, we report category-averaged precision (P@Point), recall (R@Point), and F1 score (F1@Point). On Point-Bench, we report overall accuracy under its official point-in-mask evaluation. Counting queries additionally require the predicted number of points to match the number of targets and every target to be covered.

\textbf{Results.}
As shown in Table~\ref{tab:pointing}, ReferAnything achieves the highest F1@Point on COCO and LVIS, reaching 86.1 with the 2B model and 79.7 with the 4B model, respectively. On Point-Bench, ReferAnything-4B achieves competitive accuracy of 65.9. We represent each point as $(x,y,x,y)$ to use the same four-coordinate output format as object detection. These results suggest that the localization capabilities learned from object detection transfer effectively to both category-guided and language-guided pointing.

\subsubsection{Multi-image Grounding}
\input{table/tab_multi_image}

\textbf{Benchmark.}
Multi-image grounding requires identifying and localizing targets using visual evidence from multiple images. We evaluate on MIG-Bench, which contains approximately 4.3K queries across ten tasks grouped into two categories. Spontaneous grounding identifies targets through differences or similarities across images, while referential grounding uses visual references, textual descriptions, or both.

\textbf{Metrics.}
Following Migician~\citep{li2025migician}, we report Acc@0.5, where a prediction is considered correct if the IoU between the predicted and ground-truth boxes exceeds 0.5. We report per-task accuracy and overall accuracy across all evaluation samples.%, denoted as AVE.

\textbf{Results.}
As shown in Table~\ref{tab:multi_image}, ReferAnything-4B achieves the highest overall accuracy of 77.4 on MIG-Bench, exceeding the best compared baseline by 20.8 points. The 2B model also outperforms all compared baselines, including larger general-purpose MLLMs. Both models surpass all baselines on Common and Region. These gains suggest that AGLR's region states preserve visual evidence for identifying shared objects across images and matching reference crops to their locations in the source image. ReferAnything-4B also achieves the best results on Static and GG, demonstrating accurate localization of image differences and identification of the correct image and target from textual queries. However, multi-view grounding, reasoning grounding, and correspondence remain challenging.

\input{table/tab_multi_turn}

\subsubsection{Multi-turn Grounding}

\textbf{Benchmark.}
Multi-turn grounding requires localizing targets using the query and dialogue history. We evaluate on RegionDial-Bench~\citep{sun2026regionreasoner}, which constructs dialogues from RefCOCO+ and RefCOCOg. Queries in later turns refer to previously localized objects, requiring the model to retain region references across turns.

\textbf{Metrics.}
Following RegionReasoner~\citep{sun2026regionreasoner}, we report Average Precision at an IoU threshold of 0.5 (AP50). We present results for each round (R1--R7), with Avg denoting AP50 computed over all evaluation samples across dialogue rounds.

\textbf{Results.}
As shown in Table~\ref{tab:multi_turn}, ReferAnything-4B achieves the highest average AP50 on both RegionDial subsets, reaching 88.0 on RefCOCO+ and 87.7 on RefCOCOg. These scores exceed WeDetect-Ref-4B by 2.6 and 2.4 points, respectively. ReferAnything-2B also surpasses all compared baselines in average AP50. The 4B model achieves the best results from R2 through R7 on both subsets, with improvements over WeDetect-Ref-4B of 21.2 and 5.0 points at R7, respectively. 
More importantly, ReferAnything maintains consistently high accuracy in later rounds, while most baselines decline substantially as the dialogue progresses. These results demonstrate the effectiveness of retaining target-specific visual content for consistent multi-turn grounding.

\subsubsection{Trajectory-level Grounding}
\input{table/tab_trajectory}

\textbf{Benchmark.}
We evaluate on ReferFlow-Bench~\citep{gao2026referflow}, which examines whether models consistently localize intermediate reference regions and final targets when resolving complex referring expressions. Given an image and an ordered sequence of grounding steps derived from a single complex query, the model predicts the target boxes for each step. Annotations at every step allow the benchmark to identify intermediate grounding errors that final-target evaluation may overlook. The benchmark organizes trajectories into four types according to their dependencies on earlier regions. Refinement progressively narrows a target set, Shift locates related targets using previously grounded regions, Reset introduces independently specified targets, and Mixture combines different region transitions within a trajectory.

\textbf{Metrics.}
Following ReferFlow-Bench, we use Precision@($F_1=1$, IoU$\geq$0.5) as the step-level grounding criterion. A step is correct only if the predicted and ground-truth box sets can be matched one-to-one, with every matched pair reaching IoU$\geq$0.5. Query-level Accuracy (Q-Acc) averages the proportion of correct steps across trajectories. Trajectory-level Accuracy (T-Acc) measures the proportion of trajectories with all steps correct and no extra predicted steps. Final-step Accuracy (F-Acc) measures accuracy at the final step.

\textbf{Results.}
As shown in Table~\ref{tab:trajectory}, ReferAnything-4B achieves 57.5 Q-Acc, 23.6 T-Acc, and 60.0 F-Acc on ReferFlow-Bench, exceeding the strongest baseline for each metric by 6.3, 10.2, and 12.3 points, respectively. ReferAnything-2B also surpasses all compared baselines across the three overall metrics. Improvements in Refinement and Shift suggest that AGLR's region states retain target-specific visual content for progressively narrowing target sets and locating related objects. Performance on Reset indicates more reliable localization of independently specified targets, while the results on Mixture reflect the ability to adapt to changing cross-step dependencies. The higher T-Acc further shows that ReferAnything maintains consistent grounding throughout the trajectory while SGPD decodes the target boxes in parallel.

\subsubsection{Layout Grounding}
\input{table/tab_layout}

\textbf{Benchmarks.} Layout grounding requires identifying and localizing structural elements in document pages, supporting applications such as document parsing and information extraction. We evaluate on DocLayNet~\citep{pfitzmann2022doclaynet} and M6Doc~\citep{Cheng_2023_CVPR}. DocLayNet provides document-page bounding-box annotations across 11 layout categories. M6Doc covers diverse document formats and types with 74 fine-grained layout categories. We formulate layout grounding as category-conditioned region detection.

\textbf{Metrics.}
We use the same F1 evaluation protocol as general object detection, treating each layout element as an object with a category label and bounding box. For both datasets, we report F1 at IoU=0.5, IoU=0.95, and the mean F1 over IoU thresholds from 0.5 to 0.95 in increments of 0.05 (F1@mIoU).

\textbf{Results.}
As shown in Table~\ref{tab:layout}, ReferAnything-4B achieves the highest mean F1 on both DocLayNet and M6Doc, reaching 77.1 and 72.1, respectively. At the strict IoU=0.95 threshold, the model exceeds LocateAnything-3B-Hybrid by 1.3 points on DocLayNet and 6.2 points on M6Doc, demonstrating precise localization of document elements. The larger gains on M6Doc indicate effective grounding across its fine-grained layout categories. ReferAnything-2B also achieves competitive results, surpassing Rex-Omni-3B in mean F1 on both datasets.

\subsubsection{OCR}
\input{table/tab_ocr}

\textbf{Benchmarks.} We evaluate text detection and recognition on ICDAR2015~\citep{Karatzas2015} and TotalText~\citep{chng2017total,chng2020total}. ICDAR2015 contains incidental scene text captured under challenging conditions, while TotalText emphasizes multi-oriented and curved text. The model is required to return the bounding boxes and corresponding text for all text instances in each image.

\textbf{Metrics.} Following WeVisOne-VL~\citep{liang2026wevisone}, we use a unified box-level OCR evaluation. A prediction is correct only when its box meets the specified IoU threshold and its transcription matches the ground-truth text. For both datasets, we report F1@0.5, F1@0.95, and F1@mIoU, which averages F1 over IoU thresholds from 0.5 to 0.95 in increments of 0.05.

\textbf{Results.}
As shown in Table~\ref{tab:ocr}, ReferAnything-4B achieves the highest mean F1 on ICDAR2015 and TotalText, reaching 59.9 and 63.4, respectively. These scores exceed WeVisOne-VL-4B by 12.1 and 11.4 points. ReferAnything-2B also surpasses all compared baselines in mean F1 on both datasets. The gains suggest that AGLR preserves the visual details needed to distinguish and recognize small text instances.  SGPD then recovers the corresponding boxes in parallel from these region states, keeping localization focused on visual evidence without interference from previously generated box coordinates.

\subsubsection{GUI Grounding}
\input{table/tab_gui}
\input{table/tab_scpro}
\textbf{Benchmarks.} We evaluate on ScreenSpot-v2~\citep{wu2025osatlas}, OSWorld-G~\citep{xie2025scaling}, and ScreenSpot-Pro~\citep{li2025screenspot}. ScreenSpot-v2 evaluates interface element localization across mobile, desktop, and web environments. OSWorld-G emphasizes grounding instructions that require software knowledge and precise interaction. ScreenSpot-Pro focuses on small target elements in high-resolution professional interfaces.

\textbf{Metrics.} We report accuracy as the percentage of correctly grounded queries. For queries with a valid target, a prediction is correct when its predicted coordinates fall within the annotated target bounding box. For ScreenSpot-v2, we report action accuracy by platform and element type, together with overall accuracy. For OSWorld-G, we report exact accuracy (Exact Acc) under its official evaluation protocol. For ScreenSpot-Pro, we report action accuracy by application domain and element type, together with overall accuracy.

\textbf{Results.}
As shown in Tables~\ref{tab:gui2} and~\ref{tab:screenspot_pro}, ReferAnything achieves competitive results across the three GUI grounding benchmarks. ReferAnything-4B reaches 92.1 overall accuracy on ScreenSpot-v2, demonstrating effective interface element localization across mobile, desktop, and web environments. On OSWorld-G, the model achieves 69.7 exact accuracy, improving over Qwen3-VL-4B by 12.8 points and indicating better grounding of instructions involving software knowledge. Both the 2B and 4B models achieve competitive results on ScreenSpot-Pro, which requires locating small elements in high-resolution professional interfaces.

%% file: table/tab_det.tex
\begin{table*}[!t]
\centering
\caption{Performance of models on the object detection benchmarks COCO, LVIS, and OdinW-13. Best results are shown in \textbf{bold}, and second-best results are \underline{underlined}.}
\label{tab:det}
\resizebox{\textwidth}{!}{%
\begin{tabular}{lccccccc}
\toprule
\multirow{2}{*}{\textbf{Model}}
& \multicolumn{3}{c}{\textbf{COCO}}
& \multicolumn{3}{c}{\textbf{LVIS}}
& \textbf{OdinW-13} \\
\cmidrule(lr){2-4}\cmidrule(lr){5-7}\cmidrule(lr){8-8}
& \textbf{F1@0.50} & \textbf{F1@0.95} & \textbf{F1@mIoU}
& \textbf{F1@0.50} & \textbf{F1@0.95} & \textbf{F1@mIoU}
& \textbf{F1@mIoU} \\
\midrule
\multicolumn{8}{c}{\textit{\textbf{Open-set Specialized Detectors}}} \\
Grounding DINO-Swin-T~\citep{liu2024grounding}
& 69.8 & 23.0 & 56.6 & 47.7 & 22.7 & 38.8 & 42.9 \\
\midrule
\multicolumn{8}{c}{\textit{\textbf{General MLLMs}}} \\
Qwen3-VL-2B~\citep{bai2025qwen3}
& 65.3 & 22.2 & 42.5 & 61.3 & 17.7 & 44.7 & 49.7 \\
Qwen3.5-2B~\citep{qwen3.5}
& 75.5 & 22.1 & 57.8 & 59.4 & 17.1 & 42.9 & 36.4 \\
Youtu-VL-4B~\citep{wei2026youtu}
& 60.8 & 9.1 & 43.4 & 45.2 & 7.0 & 30.6 & 39.3 \\
Qwen3-VL-4B~\citep{bai2025qwen3}
& 63.0 & 14.2 & 46.1 & 59.8 & 20.0 & 43.5 & 57.2 \\
Qwen3.5-4B~\citep{qwen3.5}
& 66.8 & 23.3 & 47.6 & 63.7 & 19.1 & 46.4 & 46.1 \\
Qwen3-VL-8B~\citep{bai2025qwen3}
& 62.8 & 14.0 & 45.7 & 61.5 & 20.2 & 44.8 & 60.8 \\
InternVL3.5-8B~\citep{wang2025internvl3}
& 62.8 & 21.7 & 50.5 & 44.4 & 17.5 & 34.8 & 40.3 \\
Ovis2.5-9B~\citep{lu2025ovis25technicalreport}
& 62.7 & 9.6 & 43.0 & 48.9 & 6.8 & 30.9 & 36.5 \\
Qwen3.5-9B~\citep{qwen3.5}
& 70.6 & 24.2 & 52.0 & 66.0 & 20.6 & 48.9 & 50.5 \\
GLM-4.6V-Flash-9B~\citep{vteam2025glm45vglm41vthinkingversatilemultimodal}
& 71.9 & 24.3 & 57.5 & 59.8 & 19.4 & 45.3 & 48.5 \\
\midrule
\multicolumn{8}{c}{\textit{\textbf{Grounding-Specialized MLLMs}}} \\
WeDetect-Ref-2B~\citep{fu2026wedetect}
& 67.4 & 18.8 & 50.3 & 65.2 & 21.2 & 49.7 & 45.4 \\
WeVisOne-VL-2B~\citep{liang2026wevisone}
& 72.6 & 18.7 & 55.2 & 69.5 & 27.5 & 53.3 & 60.9\\
Rex-Omni-3B~\citep{jiang2026detect}
& 72.0 & 15.9 & 52.9 & 64.3 & 20.7 & 46.9 & 58.8 \\
LocateAnything-3B-Hybrid~\citep{wang2026locateanything}
& 70.1 & 19.3 & 54.7 & 62.3 & \textbf{31.1} & 50.7 & 61.1 \\
WeDetect-Ref-4B~\citep{fu2026wedetect}
& 70.3 & 11.5 & 54.5 & 66.4 & 23.6 & 54.1 & 42.9 \\
GroundAnything-4B~\citep{yu2026groundanything}
& 75.3 & 22.4 & 60.7 & 68.8 & 22.8 & 52.6 & 25.5 \\
WeVisOne-VL-4B~\citep{liang2026wevisone}
& 74.0 & 19.5 & 57.1 & 71.1 & \underline{28.8} & 55.3 & \underline{63.1} \\

\midrule
\textbf{ReferAnything-2B}
& \textbf{80.6} & \underline{27.1} & \underline{64.9}
& \underline{73.3} & 26.3 & \underline{57.2} & 62.0 \\
\textbf{ReferAnything-4B}
& \underline{80.3} & \textbf{28.0} & \textbf{65.2}
& \textbf{74.2} & 28.2 & \textbf{58.7} & \textbf{70.3} \\
\bottomrule
\end{tabular}%
}
\end{table*}

%% file: table/tab_rec.tex
\begin{table*}[!t]
\centering
\caption{Performance of models on the single-object referring expression comprehension benchmarks RefCOCO, RefCOCO+, RefCOCOg, and Ref-L4. Best results are shown in \textbf{bold}, and second-best results are \underline{underlined}. ``--'' indicates results excluded due to data overlap.}
\label{tab:rec_base}
\resizebox{0.9\textwidth}{!}{%
\begin{tabular}{lccccccccc}
\toprule
\multirow[c]{2}{*}{\textbf{Model}}
& \multicolumn{3}{c}{\textbf{RefCOCO}}
& \multicolumn{3}{c}{\textbf{RefCOCO+}}
& \multicolumn{2}{c}{\textbf{RefCOCOg}}
& \multirow[c]{2}{*}{\textbf{Ref-L4}} \\
\cmidrule(lr){2-4}\cmidrule(lr){5-7}\cmidrule(lr){8-9}
& \textbf{val} & \textbf{testa} & \textbf{testb}
& \textbf{val} & \textbf{testa} & \textbf{testb}
& \textbf{val} & \textbf{test} & \\
\midrule
\multicolumn{10}{c}{\textit{\textbf{Open-set Specialized Detectors}}} \\
Grounding DINO-Swin-T~\citep{liu2024grounding}
& 47.1 & 52.1 & 42.3 & 47.4 & 51.5 & 42.5 & 52.9 & 53.8 & 35.3 \\
Falcon Perception-0.6B~\citep{bevli2026falcon} & 79.8 & 81.1 & 78.0 & 61.4 & 67.2 & 56.7 & 78.1 & 79.5 & 79.6 \\
\midrule
\multicolumn{10}{c}{\textit{\textbf{General MLLMs}}} \\
Qwen3-VL-2B~\citep{bai2025qwen3}
& 88.9 & 91.3 & 85.1 & 81.6 & 86.9 & 74.9 & 84.7 & 85.0 & 85.4 \\
Qwen3.5-2B~\citep{qwen3.5}
& 87.7 & 90.0 & 83.6 & 79.3 & 84.2 & 72.1 & 85.3 & 85.3 & 85.1 \\
Youtu-VL-4B~\citep{wei2026youtu}
& 93.2 & 95.2 & 91.0 & 89.6 & 93.6 & 85.2 & 91.5 & 92.0 & 78.0 \\
Qwen3-VL-4B~\citep{bai2025qwen3}
& 91.3 & 92.6 & 88.0 & 85.7 & 90.2 & 79.0 & 87.3 & 87.7 & 87.7 \\
Qwen3.5-4B~\citep{qwen3.5}
& 90.4 & 91.8 & 87.6 & 83.6 & 87.8 & 78.3 & 89.2 & 89.0 & 88.8 \\
Qwen3-VL-8B~\citep{bai2025qwen3}
& 91.7 & 93.3 & 87.7 & 86.4 & 90.9 & 81.2 & 88.9 & 89.3 & 87.5 \\
InternVL3.5-8B~\citep{wang2025internvl3}
& 92.1 & 94.6 & 88.0 & 87.4 & 91.9 & 81.1 & 89.1 & 89.1 & 81.0 \\
Ovis2.5-9B~\citep{lu2025ovis25technicalreport}
& 87.4 & 90.0 & 83.7 & 78.2 & 82.7 & 73.9 & 85.5 & 85.7 & 83.6 \\
Qwen3.5-9B~\citep{qwen3.5}
& 91.9 & 93.7 & 89.4 & 87.3 & 92.0 & 82.5 & 89.9 & 89.4 & 88.6 \\
GLM-4.6V-Flash-9B~\citep{vteam2025glm45vglm41vthinkingversatilemultimodal}
& 88.2 & 89.2 & 86.9 & 79.7 & 82.3 & 78.1 & 88.2 & 88.8 & 88.4 \\
\midrule
\multicolumn{10}{c}{\textit{\textbf{Grounding-Specialized MLLMs}}} \\
WeDetect-Ref-2B~\citep{fu2026wedetect}
& 94.1 & 95.5 & 92.0 & 89.5 & 93.1 & 84.8 & 92.4 & \underline{92.5} & -- \\
WeVisOne-VL-2B~\citep{liang2026wevisone}
& 92.4 & 94.8 & 90.5 & 86.8 & 91.4 & 81.4 & 88.8 & 88.9 & 87.5 \\
Rex-Omni-3B~\citep{jiang2026detect}
& 87.9 & 89.5 & 83.9 & 80.7 & 85.3 & 73.1 & 84.8 & 85.1 & 82.8 \\
LocateAnything-3B-Hybrid~\citep{wang2026locateanything}
& 92.2 & 94.1 & 90.1 & 86.6 & 90.3 & 81.0 & 88.6 & 89.1 & 87.6 \\
WeDetect-Ref-4B~\citep{fu2026wedetect}
& \textbf{95.3} & \textbf{96.5} & \textbf{93.5}
& \underline{91.5} & \textbf{94.6} & \underline{87.8}
& \textbf{93.6} & \textbf{94.1} & -- \\
GroundAnything-4B~\citep{yu2026groundanything} & 91.1 & 89.5 & 88.2 & 88.6 & 86.3 & 81.4 & 88.7 & 88.8 & 73.4 \\
WeVisOne-VL-4B~\citep{liang2026wevisone}
& \underline{94.4} & \underline{96.3} & 92.9
& 89.8 & 93.8 & 86.2 & 90.8 & 91.2 &90.0 \\

\midrule
\textbf{ReferAnything-2B}
& 93.4 & 95.1 & 92.6 & 89.9 & 93.4 & 87.3 & 91.3 & 91.1 & \underline{93.3} \\
\textbf{ReferAnything-4B}
& 94.2 & 94.6 & \underline{93.3}
& \textbf{91.9} & \underline{94.0} & \textbf{88.6}
& \underline{92.5} & 92.2 & \textbf{94.8} \\
\bottomrule
\end{tabular}
}
\end{table*}

%% file: table/tab_complex_rec.tex
\begin{table*}[!t]
\centering
\caption{Performance of models on GroundingME, Ref-Adv-s, PR-Bench, ReasonSeg, gRefCOCO, and HumanRef. Best results are shown in \textbf{bold}, and second-best results are \underline{underlined}. ``--'' indicates unavailable or unreported results.}
\label{tab:complex_ref}
\resizebox{\textwidth}{!}{%
\begin{tabular}{lccccccccc}
\toprule
\multirow[c]{2}{*}{\textbf{Model}}
& \textbf{GroundingME}
& \textbf{Ref-Adv-s}
& \multicolumn{2}{c}{\textbf{PR-Bench}}
& \textbf{ReasonSeg}
& \multicolumn{2}{c}{\textbf{gRefCOCO}}
& \multicolumn{2}{c}{\textbf{HumanRef}} \\
\cmidrule(lr){2-2}\cmidrule(lr){3-3}\cmidrule(lr){4-5}\cmidrule(lr){6-6}\cmidrule(lr){7-8}\cmidrule(lr){9-10}
& \textbf{F1@0.5}
& \textbf{F1@0.5}
& \textbf{mAcc} & \textbf{N-Acc}
& \textbf{Pr}
& \textbf{Pr} & \textbf{N-Acc}
& \textbf{DF1} & \textbf{Rej} \\
\midrule
\multicolumn{10}{c}{\textit{\textbf{Open-set Specialized Detectors}}} \\
Grounding DINO-Swin-T~\citep{liu2024grounding}
& 3.5 & 19.3 & 33.4 & -- & 3.6 & 12.7 & 16.9 & 27.8 & -- \\
Falcon Perception-0.6B~\citep{bevli2026falcon} & 11.4 & 33.6 & 48.8 & 28.0 & 21.0 & -- & 46.8 & 46.7 & 52.0 \\
\midrule
\multicolumn{10}{c}{\textit{\textbf{General MLLMs}}} \\
Qwen3-VL-2B~\citep{bai2025qwen3}
& 26.6 & 42.5 & 52.8 & -- & 49.8 & 46.5 & 25.1 & 60.2 & 20.6 \\
Qwen3.5-2B~\citep{qwen3.5}
& 27.0 & 47.4 & 58.2 & -- & 49.1 & -- & 8.9 & 66.4 & -- \\
Youtu-VL-4B~\citep{wei2026youtu}
& 14.1 & 48.5 & 53.2 & -- & 51.3 & 25.7 & -- & 55.3 & -- \\
Qwen3-VL-4B~\citep{bai2025qwen3}
& 34.5 & 57.7 & 61.5 & 12.3 & 56.4 & 39.7 & 45.5 & 67.8 & 39.1 \\
Qwen3.5-4B~\citep{qwen3.5}
& 39.6 & 59.3 & 62.4 & -- & 57.0 & 47.8 & 21.0 & 69.0 & 62.0 \\
Qwen3-VL-8B~\citep{bai2025qwen3}
& 29.7 & 57.1 & 59.4 & 16.2 & 56.4 & 55.4 & 55.0 & 64.9 & 47.9 \\
InternVL3.5-8B~\citep{wang2025internvl3}
& 11.8 & 49.7 & 41.5 & -- & 45.6 & -- & 5.5 & 40.0 & 21.7 \\
Ovis2.5-9B~\citep{lu2025ovis25technicalreport}
& 23.9 & 52.9 & 32.2 & -- & 53.9 & 41.4 & -- & 69.6 & -- \\
Qwen3.5-9B~\citep{qwen3.5}
& 40.6 & \underline{62.7} & \underline{63.7} & 11.9 & 56.6 & 56.3 & 17.4 & 72.0 & 10.8 \\
GLM-4.6V-Flash-9B~\citep{vteam2025glm45vglm41vthinkingversatilemultimodal}
& 29.1 & 58.0 & 58.9 & -- & \underline{61.6} & 42.2 & -- & 75.2 & -- \\
\midrule
\multicolumn{10}{c}{\textit{\textbf{Grounding-Specialized MLLMs}}} \\
WeDetect-Ref-2B~\citep{fu2026wedetect}
& 29.3 & 52.5 & 55.7 & 15.2 & 21.7 & 36.5 & 61.6 & 79.8 & 61.0 \\
WeVisOne-VL-2B~\citep{liang2026wevisone}
& 21.9 & 52.0 & 54.5 & 37.0 & 53.5 & 68.8 & 47.1 & 76.9 & 30.3 \\
Rex-Omni-3B~\citep{jiang2026detect}
& 28.8 & 45.1 & 53.7 & 12.9 & 40.6 & 38.0 & 33.6 & 75.6 & -- \\
LocateAnything-3B-Hybrid~\citep{wang2026locateanything}
& 23.0 & 54.1 & 57.4 & -- & 26.5 & 74.6 & 73.2 & 76.1 & -- \\
WeDetect-Ref-4B~\citep{fu2026wedetect}
& 26.4 & 52.7 & 57.8 & 15.1 & 24.0 & 37.0 & 62.8 & 81.8 & 64.1 \\
GroundAnything-4B~\citep{yu2026groundanything} & 20.4 & 30.1 & 28.5 & 7.5 & 32.1 & 3.7 & -- & 24.3 & -- \\
WeVisOne-VL-4B~\citep{liang2026wevisone}
& 27.8 & 59.0 & 56.5 & 52.6 & 52.5 & 71.8 & 47.6 & 81.6 & 49.5 \\

\midrule
\textbf{ReferAnything-2B}
& \underline{50.6} & 60.3 & 61.4 & \underline{94.6} & 61.5
& \underline{81.5} & \underline{85.0} & \underline{82.2} & \underline{79.7} \\
\textbf{ReferAnything-4B}
& \textbf{59.6} & \textbf{67.9} & \textbf{68.0} & \textbf{95.3} & \textbf{67.6}
& \textbf{84.8} & \textbf{89.3} & \textbf{87.4} & \textbf{86.2} \\
\bottomrule
\end{tabular}%
}
\end{table*}

%% file: table/tab_pbench.tex
\begin{table*}[!t]
\centering
\caption{Performance of models on PBench. Best results are shown in \textbf{bold}, and second-best results are \underline{underlined}.}
\label{tab:pbench}
\resizebox{0.75\textwidth}{!}{%
\begin{tabular}{lcccccc}
\toprule
\multirow{2}{*}{\textbf{Model}} & \multicolumn{6}{c}{\textbf{PBench}} \\
\cmidrule(lr){2-7}
& \textbf{Level 0} & \textbf{Level 1} & \textbf{Level 2} & \textbf{Level 3} & \textbf{Level 4} & \textbf{Avg} \\
\midrule
\multicolumn{7}{c}{\textit{\textbf{Open-set Specialized Detectors}}} \\
Grounding DINO-Swin-T~\citep{liu2024grounding}
& 49.6 & 33.7 & 23.8 & 20.6 & 23.8 & 30.3 \\
Falcon Perception-0.6B~\citep{bevli2026falcon} & 65.0 & 64.4 & 36.7 & 53.6 & 49.5 & 53.8 \\
\midrule
\multicolumn{7}{c}{\textit{\textbf{General MLLMs}}} \\
Qwen3-VL-2B~\citep{bai2025qwen3}
& 55.4 & 54.7 & 44.6 & 42.0 & 41.3 & 47.6 \\
Qwen3.5-2B~\citep{qwen3.5}
& 62.5 & 63.2 & 52.6 & 49.5 & 47.8 & 55.1 \\
Youtu-VL-4B~\citep{wei2026youtu}
& 33.2 & 36.6 & 22.7 & 29.5 & 31.9 & 30.8 \\
Qwen3-VL-4B~\citep{bai2025qwen3}
& 53.9 & 58.8 & 53.2 & 48.3 & 46.7 & 52.2 \\
Qwen3.5-4B~\citep{qwen3.5}
& 65.5 & 65.4 & 57.8 & 53.0 & 55.1 & 59.4 \\
Qwen3-VL-8B~\citep{bai2025qwen3}
& 57.2 & 58.4 & 54.1 & 48.4 & 47.4 & 53.1 \\
InternVL3.5-8B~\citep{wang2025internvl3}
& 28.1 & 35.1 & 24.3 & 24.6 & 20.1 & 26.4 \\
Ovis2.5-9B~\citep{lu2025ovis25technicalreport}
& 27.0 & 31.0 & 22.0 & 23.8 & 24.8 & 25.7 \\
Qwen3.5-9B~\citep{qwen3.5}
& 65.0 & 65.5 & 60.1 & 55.1 & \underline{55.9} & 60.3 \\
GLM-4.6V-Flash-9B~\citep{vteam2025glm45vglm41vthinkingversatilemultimodal}
& 54.2 & 58.5 & 53.7 & 49.8 & 46.5 & 52.5 \\
\midrule
\multicolumn{7}{c}{\textit{\textbf{Grounding-Specialized MLLMs}}} \\
WeDetect-Ref-2B~\citep{fu2026wedetect}
& 56.2 & 51.3 & 36.6 & 45.3 & 45.1 & 46.9 \\
WeVisOne-VL-2B~\citep{liang2026wevisone}
& \underline{69.2} & 67.6 & 51.4 & 55.0 & 52.8 & 59.2 \\
Rex-Omni-3B~\citep{jiang2026detect}
& 59.4 & 58.3 & 47.3 & 49.4 & 47.4 & 52.4 \\
LocateAnything-3B-Hybrid~\citep{wang2026locateanything}
& 50.2 & 45.1 & 28.4 & 41.8 & 38.9 & 40.9 \\
WeDetect-Ref-4B~\citep{fu2026wedetect}
& 57.1 & 52.7 & 39.9 & 46.3 & 46.8 & 48.6 \\
GroundAnything-4B~\citep{yu2026groundanything} & 35.3 & 35.4 & 29.6 & 32.6 & 29.4 & 32.5 \\
WeVisOne-VL-4B~\citep{liang2026wevisone}
& \textbf{69.6} & \underline{67.8} & 57.0 & \underline{58.1} & 53.3 & 61.2 \\

\midrule
\textbf{ReferAnything-2B}
& 65.5 & 65.8 & \underline{64.2} & 56.6 & 55.0 & \underline{61.4} \\
\textbf{ReferAnything-4B}
& 68.2 & \textbf{69.0} & \textbf{66.6} & \textbf{62.6} & \textbf{60.1} & \textbf{65.3} \\
\bottomrule
\end{tabular}
}
\end{table*}

%% file: table/tab_visual_prompt.tex
\begin{table*}[!t]
\centering
\caption{Performance of models on visual-prompt grounding benchmarks COCO and LVIS. Best results are shown in \textbf{bold}, and second-best results are \underline{underlined}. ``--'' indicates unavailable or unreported results.}
\label{tab:visual_prompt}
\resizebox{\textwidth}{!}{%
\begin{tabular}{lcccccccccccc}
\toprule
\multirow[c]{3}{*}{\textbf{Model}} & \multicolumn{6}{c}{\textbf{COCO}} & \multicolumn{6}{c}{\textbf{LVIS}} \\
\cmidrule(lr){2-7}\cmidrule(lr){8-13}
& \multicolumn{3}{c}{\textbf{Box Prompt}} & \multicolumn{3}{c}{\textbf{Point Prompt}} & \multicolumn{3}{c}{\textbf{Box Prompt}} & \multicolumn{3}{c}{\textbf{Point Prompt}} \\
\cmidrule(lr){2-4}\cmidrule(lr){5-7}\cmidrule(lr){8-10}\cmidrule(lr){11-13}
& \textbf{F1@0.50} & \textbf{F1@0.95} & \textbf{F1@mIoU} & \textbf{F1@0.50} & \textbf{F1@0.95} & \textbf{F1@mIoU} & \textbf{F1@0.50} & \textbf{F1@0.95} & \textbf{F1@mIoU} & \textbf{F1@0.50} & \textbf{F1@0.95} & \textbf{F1@mIoU} \\
\midrule
\multicolumn{13}{c}{\textit{\textbf{Open-set Specialized Detectors}}} \\
T-Rex2~\citep{jiang2024trex2} & 72.3 & 19.9 & 57.8 & -- & -- & -- & 71.1 & 34.6 & 58.8 & -- & -- & -- \\
\midrule
\multicolumn{13}{c}{\textit{\textbf{General MLLMs}}} \\
Qwen3-VL-2B~\citep{bai2025qwen3} & 51.0 & 38.3 & 47.1 & 40.3 & 11.9 & 31.8 & 48.6 & 40.2 & 45.6 & 30.1 & 12.1 & 24.1 \\
Qwen3.5-2B~\citep{qwen3.5} & 58.6 & 45.0 & 54.2 & 41.5 & 16.0 & 34.0 & 44.6 & 36.6 & 41.4 & 28.7 & 14.0 & 23.6 \\
Qwen3-VL-4B~\citep{bai2025qwen3} & 63.6 & 53.5 & 60.3 & 20.0 & 6.3 & 15.9 & 62.5 & \underline{54.5} & 59.6 & 18.3 & 7.8 & 14.9 \\
Qwen3.5-4B~\citep{qwen3.5} & 55.2 & 39.8 & 50.3 & 45.5 & 14.8 & 36.4 & 48.3 & 38.3 & 44.5 & 37.0 & 16.3 & 30.2 \\
Qwen3-VL-8B~\citep{bai2025qwen3} & 64.0 & \textbf{56.9} & 61.9 & 25.7 & 8.4 & 20.7 & 63.6 & \textbf{57.7} & 61.6 & 23.2 & 9.9 & 18.9 \\
InternVL3.5-8B~\citep{wang2025internvl3} & 45.0 & 38.6 & 42.8 & 17.3 & 1.9 & 11.0 & 43.5 & 39.0 & 41.9 & 16.2 & 2.9 & 10.7 \\
Ovis2.5-9B~\citep{lu2025ovis25technicalreport} & 53.5 & 47.2 & 50.6 & 8.0 & 0.4 & 4.6 & 57.6 & 52.2 & 55.1 & 7.6 & 0.5 & 4.7 \\
Qwen3.5-9B~\citep{qwen3.5} & 68.3 & 46.0 & 61.1 & 51.7 & 18.1 & 42.0 & 59.0 & 45.4 & 53.9 & 38.6 & 17.7 & 31.9 \\
GLM-4.6V-Flash-9B~\citep{vteam2025glm45vglm41vthinkingversatilemultimodal} & 45.9 & 28.8 & 41.0 & 39.5 & 13.2 & 31.6 & 41.6 &27.6 &37.0 & 34.9&14.5 & 28.4 \\
\midrule
\multicolumn{13}{c}{\textit{\textbf{Grounding-Specialized MLLMs}}} \\
% WeDetect-Ref-2B~\citep{fu2026wedetect} & \textcolor{red}{TODO} & & & & & & & & & & & \\
WeVisOne-VL-2B~\citep{liang2026wevisone} & 72.0 & 49.8 & 65.3 & 32.4 & 6.5 & 21.3 & 67.9 & 49.7 & 62.4 & 29.1 & 8.7 & 21.9 \\
Rex-Omni-3B~\citep{jiang2026detect} & 79.1 & 19.4 & 61.3 & 8.6 & 0.3 & 2.4 & 74.4 & 24.8 & 57.0 & 6.7 & 0.2 & 2.4 \\
% LocateAnything-3B-Hybrid~\citep{wang2026locateanything} & \textcolor{red}{TODO} & \textcolor{red}{TODO} & \textcolor{red}{TODO} & 21.2 & 7.6 & 17.2 & 60.7 & 24.6 & 48.0 & 18.3 & 9.1 & 15.1 \\
% WeDetect-Ref-4B~\citep{fu2026wedetect} & \textcolor{red}{TODO} & & & & & & & & & & & \\
GroundAnything-4B~\citep{yu2026groundanything} & 58.8 & 45.2 & 54.8 & 20.5 & 4.6 & 14.9 & 53.0 & 44.9 & 50.3 & 18.1 & 6.8 & 14.1 \\
WeVisOne-VL-4B~\citep{liang2026wevisone} & 73.2 & 50.8 & 66.6 & 39.1 & 11.3 & 24.3 & 69.1 & 51.3 & 64.0 & 30.9 & 12.1 & 24.3 \\
\midrule
\textbf{ReferAnything-2B} & \underline{83.8} & 49.3 & \underline{73.9} & \underline{72.9} & \underline{23.1} & \underline{57.4} & \underline{81.9} & 45.7 & \underline{71.5} & \underline{69.5} & \underline{25.5} & \underline{54.3} \\
\textbf{ReferAnything-4B} & \textbf{84.8} & \underline{53.6} & \textbf{76.0} & \textbf{76.1} & \textbf{24.6} & \textbf{60.5} & \textbf{83.9} & 50.9 & \textbf{74.7} & \textbf{73.4} & \textbf{28.9} & \textbf{58.4} \\
\bottomrule
\end{tabular}%
}
\end{table*}

%% file: table/tab_pointing.tex
\begin{table*}[!t]
\centering
\caption{Performance of models on the object pointing benchmarks COCO, LVIS, and Point-Bench. Best results are shown in \textbf{bold}, and second-best results are \underline{underlined}.}
\label{tab:pointing}
\resizebox{\textwidth}{!}{%
\begin{tabular}{lccccccc}
\toprule
\multirow[c]{2}{*}{\textbf{Model}}
& \multicolumn{3}{c}{\textbf{COCO}}
& \multicolumn{3}{c}{\textbf{LVIS}}
& \textbf{Point-Bench} \\
\cmidrule(lr){2-4}\cmidrule(lr){5-7}\cmidrule(lr){8-8}
& \textbf{P@Point} & \textbf{R@Point} & \textbf{F1@Point}
& \textbf{P@Point} & \textbf{R@Point} & \textbf{F1@Point}
& \textbf{Overall Acc} \\
\midrule
\multicolumn{8}{c}{\textit{\textbf{General MLLMs}}} \\
Qwen3-VL-2B~\citep{bai2025qwen3}
& 65.1 & 45.7 & 53.7 & 60.7 & 38.9 & 47.4 & 49.2 \\
Qwen3.5-2B~\citep{qwen3.5}
& 55.6 & 56.1 & 55.8 & 49.3 & 43.2 & 46.0 & 49.5 \\
Youtu-VL-4B~\citep{wei2026youtu} & 40.2 & 25.5 & 31.2 & 28.4 & 17.6 & 21.7 & 40.6 \\
Qwen3-VL-4B~\citep{bai2025qwen3}
& 68.2 & 62.1 & 65.1 & 63.2 & 51.5 & 56.8 & 52.8 \\
Qwen3.5-4B~\citep{qwen3.5}
& 68.7 & 69.4 & 69.0 & 64.7 & 55.2 & 59.5 & 54.9 \\
Qwen3-VL-8B~\citep{bai2025qwen3}
& 69.8 & 58.3 & 63.6 & 58.2 & 51.3 & 54.6 & 43.7 \\
InternVL3.5-8B~\citep{wang2025internvl3}
& 71.6 & 60.9 & 65.8 & 63.6 & 46.2 & 53.5 & 44.0 \\
Ovis2.5-9B~\citep{lu2025ovis25technicalreport}
& 47.3 & 49.9 & 48.6 & 37.4 & 36.3 & 36.9 & 48.3 \\
Qwen3.5-9B~\citep{qwen3.5}
& 74.2 & 67.3 & 70.6 & 68.6 & 58.7 & 63.2 & 57.1 \\
GLM-4.6V-Flash-9B~\citep{vteam2025glm45vglm41vthinkingversatilemultimodal}
& 77.2 & 49.4 & 60.2 & 73.8 & 40.6 & 52.4 & 56.4 \\
\midrule
\multicolumn{8}{c}{\textit{\textbf{Grounding-Specialized MLLMs}}} \\
WeDetect-Ref-2B~\citep{fu2026wedetect} & 51.1 & 77.5 & 61.6 & 53.7 & \underline{72.1} & 61.5 & 59.2 \\
WeVisOne-VL-2B~\citep{liang2026wevisone}
& 88.3 & \textbf{83.5} & 85.8 & 88.1 & 71.3 & 78.9 & 62.9 \\
Rex-Omni-3B~\citep{jiang2026detect}
& 83.4 & 77.8 & 80.5 & 77.5 & 65.0 & 70.8 & 21.5 \\
LocateAnything-3B-Hybrid~\citep{wang2026locateanything}
& 85.1 & \underline{82.6} & 83.9 & 83.4 & 70.7 & 76.6 & 38.8 \\
WeDetect-Ref-4B~\citep{fu2026wedetect} & 51.0 & 77.5 & 61.5 & 53.7 & \textbf{72.4} & 61.6 & 62.5 \\
GroundAnything-4B~\citep{yu2026groundanything}
& 66.4 & 77.0 & 71.3 & 58.7 & 71.8 & 64.6 & 63.8 \\
WeVisOne-VL-4B~\citep{liang2026wevisone}
& 89.0 & 82.2 & 85.4 & 89.2 & 71.7 & \underline{79.5} & \textbf{71.9} \\
\midrule
\textbf{ReferAnything-2B}
& \underline{91.6} & 81.2 & \textbf{86.1}
& \underline{91.5} & 69.3 & 78.9 & 64.1 \\
\textbf{ReferAnything-4B}
& \textbf{92.5} & 80.2 & \underline{85.9}
& \textbf{92.5} & 70.0 & \textbf{79.7} & \underline{65.9} \\
\bottomrule
\end{tabular}%
}
\end{table*}

%% file: table/tab_multi_image.tex
\begin{table*}[!t]
\centering
\caption{Performance of models on the multi-image grounding benchmark MIG-Bench. Best results are shown in \textbf{bold}, and second-best results are \underline{underlined}. Static and Robust denote static and robust difference grounding, respectively. Common denotes common object grounding. OT, MV, Region, Refer, GG, Reason, and Co-Re denote object tracking, multi-view grounding, region locating, visual referring grounding, group grounding, reasoning grounding, and correspondence, respectively.}
\label{tab:multi_image}
\resizebox{\textwidth}{!}{%
\begin{tabular}{lccccccccccc}
\toprule
\multirow[c]{3}{*}{\textbf{Model}}
& \multicolumn{3}{c}{\textbf{Spontaneous Grounding}}
& \multicolumn{7}{c}{\textbf{Referential Grounding}}
& \multirow[c]{3}{*}{\textbf{Overall}} \\
\cmidrule(lr){2-4}\cmidrule(lr){5-11}
& \multicolumn{2}{c}{\textbf{Difference}}
& \textbf{Similarity}
& \multicolumn{4}{c}{\textbf{Visual Reference}}
& \textbf{Textual}
& \multicolumn{2}{c}{\textbf{Visual+Textual}} & \\
\cmidrule(lr){2-3}\cmidrule(lr){4-4}\cmidrule(lr){5-8}\cmidrule(lr){9-9}\cmidrule(lr){10-11}
& \textbf{Static} & \textbf{Robust} & \textbf{Common}
& \textbf{OT} & \textbf{MV} & \textbf{Region} & \textbf{Refer}
& \textbf{GG} & \textbf{Reason} & \textbf{Co-Re} & \\
\midrule
\multicolumn{12}{c}{\textit{\textbf{General MLLMs}}} \\
Qwen3-VL-2B~\citep{bai2025qwen3}
& 7.4 & 4.3 & 30.3 & 12.5 & 6.3 & 3.7 & 25.3 & 20.8 & 10.9 & 4.3 & 13.2 \\
Qwen3.5-2B~\citep{qwen3.5}
& 21.6 & 29.8 & 47.9 & 13.5 & 17.0 & 13.3 & 51.5 & 56.1 & 33.7 & 6.0 & 27.7 \\
Youtu-VL-4B~\citep{wei2026youtu}
& 21.8 & 31.9 & 46.1 & 49.6 & \underline{38.5} & 0.3 & 60.6 & 37.9 & 27.7 & 14.5 & 28.0 \\
Qwen3-VL-4B~\citep{bai2025qwen3}
& 36.0 & 10.6 & 10.8 & 26.4 & 9.7 & 19.3 & 36.4 & 29.3 & 32.7 & 11.1 & 21.4 \\
Qwen3.5-4B~\citep{qwen3.5}
& 12.3 & 6.4 & 20.5 & 6.7 & 2.4 & 11.9 & 2.0 & 22.8 & 3.0 & 0.9 & 12.7 \\
Qwen3-VL-8B~\citep{bai2025qwen3}
& 40.7 & 24.5 & 38.8 & 30.0 & 22.9 & 26.1 & 23.2 & 53.9 & 32.7 & 25.6 & 33.9 \\
InternVL3.5-8B~\citep{wang2025internvl3}
& 4.0 & 1.1 & 15.7 & 10.4 & 4.9 & 11.8 & 1.0 & 18.4 & 1.0 & 1.7 & 10.7 \\
Ovis2.5-9B~\citep{lu2025ovis25technicalreport}
& 9.1 & 3.2 & 31.3 & 11.6 & 3.5 & 11.2 & 3.0 & 23.4 & 1.0 & 0.9 & 14.8 \\
Qwen3.5-9B~\citep{qwen3.5}
& \underline{53.6} & 11.7 & 54.9 & 29.5 & 30.2 & 29.5 & 30.3 & 44.9 & 24.8 & 7.7 & 38.0 \\
GLM-4.6V-Flash-9B~\citep{vteam2025glm45vglm41vthinkingversatilemultimodal}
& 43.4 & \textbf{60.6} & 69.9 & \textbf{85.6} & \textbf{57.3} & 32.8 & \textbf{78.8} & \underline{71.1} & \textbf{58.4} & \textbf{45.3} & 56.6 \\
\midrule
\multicolumn{12}{c}{\textit{\textbf{Grounding-Specialized MLLMs}}} \\
WeDetect-Ref-2B~\citep{fu2026wedetect}
& 4.2 & 1.1 & 15.8 & 22.7 & 5.6 & 0.3 & 5.1 & 48.1 & 23.8 & 3.4 & 13.3 \\
WeVisOne-VL-2B~\citep{liang2026wevisone}
& 0.6 & 0.0 & 21.1 & 6.2 & 1.4 & 1.4 & 0.0 & 62.3 & 12.9 & 2.6 & 13.0 \\
Rex-Omni-3B~\citep{jiang2026detect}
& 12.3 & 17.0 & 28.2 & 19.6 & 4.9 & 3.0 & 24.2 & 38.9 & 21.8 & 1.7 & 16.6 \\
LocateAnything-3B-Hybrid~\citep{wang2026locateanything}
& 12.3 & 12.8 & 14.0 & 1.6 & 1.7 & 3.2 & 4.0 & 23.8 & 7.9 & 2.6 & 8.8 \\
WeDetect-Ref-4B~\citep{fu2026wedetect}
& 9.7 & 6.4 & 13.0 & 22.0 & 8.0 & 0.4 & 15.2 & 48.9 & 22.8 & 2.6 & 13.9 \\
WeVisOne-VL-4B~\citep{liang2026wevisone}
& 10.8 & 2.1 & 16.8 & 16.2 & 8.0 & 6.1 & 13.1 & 64.9 & 23.8 & 3.4 & 17.4 \\

\midrule
\textbf{ReferAnything-2B}
& 43.6 & 43.6 & \underline{87.4} & 79.1 & 11.5 & \underline{81.9} & \underline{77.8} & 68.5 & 42.6 & 22.2 & \underline{68.1} \\
\textbf{ReferAnything-4B}
& \textbf{76.5} & \underline{53.2} & \textbf{87.5} & \underline{85.3} & 28.1 & \textbf{90.7} & 75.8 & \textbf{71.7} & \underline{46.5} & \underline{29.9} & \textbf{77.4} \\
\bottomrule
\end{tabular}%
}
\end{table*}

%% file: table/tab_multi_turn.tex
\begin{table*}[!t]
\centering
\caption{Performance of models on the multi-turn grounding benchmark RegionDial-Bench. Best results are shown in \textbf{bold}, and second-best results are \underline{underlined}.}
\label{tab:multi_turn}
\resizebox{\textwidth}{!}{%
\begin{tabular}{lcccccccccccccccc}
\toprule
\multirow[c]{2}{*}{\textbf{Model}} & \multicolumn{8}{c}{\textbf{RegionDial RefCOCO+}} & \multicolumn{8}{c}{\textbf{RegionDial RefCOCOg}} \\
\cmidrule(lr){2-9}\cmidrule(lr){10-17}
& \textbf{R1} & \textbf{R2} & \textbf{R3} & \textbf{R4} & \textbf{R5} & \textbf{R6} & \textbf{R7} & \textbf{Avg} & \textbf{R1} & \textbf{R2} & \textbf{R3} & \textbf{R4} & \textbf{R5} & \textbf{R6} & \textbf{R7} & \textbf{Avg} \\
\midrule
\multicolumn{17}{c}{\textit{\textbf{General MLLMs}}} \\
Qwen3-VL-2B~\citep{bai2025qwen3} & 87.7 & 77.8 & 73.9 & 55.4 & 51.3 & 63.6 & 60.0 & 74.7 & 84.1 & 66.5 & 65.6 & 63.8 & 69.4 & 68.8 & 66.3 & 72.7 \\
Qwen3.5-2B~\citep{qwen3.5} & 88.0 & 71.8 & 69.4 & 58.9 & 45.0 & 51.8 & 38.8 & 71.0 & 83.2 & 62.7 & 63.2 & 59.7 & 69.4 & 64.8 & 73.8 & 70.4 \\
Youtu-VL-4B~\citep{wei2026youtu} & 93.4 & 79.7 & 82.9 & 66.5 & 54.4 & 65.5 & 65.9 & 80.0 & 89.1 & 74.0 & 72.5 & 68.3 & 75.0 & \underline{84.0} & 78.8 & 79.3 \\
Qwen3-VL-4B~\citep{bai2025qwen3} & 91.5 & 77.1 & 77.4 & 63.5 & 55.6 & 68.2 & 49.4 & 77.1 & 86.9 & 64.4 & 66.1 & 62.4 & 63.9 & 63.2 & 76.3 & 72.7 \\
Qwen3.5-4B~\citep{qwen3.5} & 91.1 & 77.6 & 73.9 & 66.5 & 54.4 & 70.0 & 54.1 & 77.2 & 86.8 & 68.8 & 68.4 & 68.3 & 70.0 & 74.4 & 75.0 & 75.5 \\
Qwen3-VL-8B~\citep{bai2025qwen3} & 89.7 & 65.3 & 67.1 & 56.9 & 53.8 & 65.5 & 52.9 & 70.8 & 85.3 & 55.1 & 57.5 & 55.9 & 63.3 & 66.4 & 71.3 & 67.2 \\
InternVL3.5-8B~\citep{wang2025internvl3} & 91.3 & 73.9 & 77.4 & 60.8 & 50.0 & 63.6 & 55.3 & 75.4 & 86.0 & 62.6 & 63.7 & 63.1 & 71.1 & 68.8 & 67.5 & 71.8 \\
Ovis2.5-9B~\citep{lu2025ovis25technicalreport} & 90.5 & 76.9 & 73.9 & 60.0 & 54.4 & 56.4 & 63.5 & 75.8 & 88.0 & 69.2 & 65.3 & 61.4 & 66.1 & 68.0 & 67.5 & 74.8 \\
Qwen3.5-9B~\citep{qwen3.5} & 92.5 & 82.1 & 84.2 & 65.4 & 58.8 & 61.8 & 54.1 & 80.1 & 88.2 & 69.2 & 70.7 & 69.0 & 74.4 & 73.6 & 75.0 & 76.6 \\
GLM-4.6V-Flash-9B~\citep{vteam2025glm45vglm41vthinkingversatilemultimodal} & 90.2 & 79.7 & 79.4 & 67.3 & 51.3 & 69.1 & 51.8 & 78.0 & 87.1 & 64.9 & 62.6 & 64.8 & 71.7 & 79.2 & 77.5 & 73.5 \\
\midrule
\multicolumn{17}{c}{\textit{\textbf{Grounding-Specialized MLLMs}}} \\
WeDetect-Ref-2B~\citep{fu2026wedetect} & \underline{94.4} & 85.2 & 80.3 & 61.5 & 52.5 & 57.3 & 55.3 & 80.1 & \underline{94.0} & 81.3 & 74.9 & 63.5 & 65.6 & 71.2 & 80.0 & 82.9 \\
WeVisOne-VL-2B~\citep{liang2026wevisone} & 89.0 & 79.4 & 79.4 & 66.5 & 57.5 & 66.4 & 61.2 & 78.1 & 85.7 & 62.3 & 63.7 & 60.7 & 71.1 & 76.8 & 78.8 & 71.8 \\
Rex-Omni-3B~\citep{jiang2026detect} & 87.8 & 62.4 & 50.7 & 45.4 & 43.8 & 24.6 & 32.9 & 62.6 & 82.2 & 45.3 & 41.4 & 36.2 & 16.1 & 12.8 & 5.0 & 54.6 \\
LocateAnything-3B-Hybrid~\citep{wang2026locateanything} & 79.4 & 44.3 & 58.1 & 45.0 & 40.0 & 50.0 & 47.1 & 56.9 & 82.2 & 49.4 & 55.1 & 49.0 & 53.9 & 55.2 & 58.8 & 62.4 \\
WeDetect-Ref-4B~\citep{fu2026wedetect} & \textbf{97.1} & \underline{91.2} & \underline{89.7} & 68.9 & 53.8 & 63.6 & 61.2 & 85.4 & \textbf{95.4} & 81.9 & 79.3 & 70.7 & 71.1 & 82.4 & \underline{85.0} & 85.3 \\
GroundAnything-4B~\citep{yu2026groundanything} & 74.7 & 59.7 & 53.6 & 50.0 & 41.3 & 51.8 & 52.9 & 60.5 & 79.4 & 52.2 & 54.4 & 53.1 & 61.7 & 56.8 & 62.5 & 63.0 \\
WeVisOne-VL-4B~\citep{liang2026wevisone} & 90.4 & 68.0 & 76.5 & 62.3 & 59.4 & 60.9 & 65.9 & 74.3 & 87.9 & 61.3 & 65.4 & 61.4 & 67.2 & 67.2 & 71.3 & 72.0 \\
Seg-Zero-7B~\citep{liu2025segzero} & 90.5 & 71.2 & 73.6 & 59.6 & 48.8 & 58.2 & 48.2 & 73.1 & 85.3 & 61.8 & 61.6 & 64.8 & 70.0 & 69.6 & 68.8 & 71.1 \\
VisionReasoner-7B~\citep{liu2026visionreasoner} & 88.3 & 74.7 & 75.8 & 64.2 & 56.3 & 57.3 & 47.0 & 74.8 & 85.0 & 65.8 & 66.8 & 69.3 & 68.3 & 75.2 & 72.5 & 73.6 \\
RegionReasoner-7B~\citep{sun2026regionreasoner} & 89.3 & 83.2 & 81.6 & 69.6 & 61.9 & 69.1 & 64.7 & 80.7 & 87.1 & 73.7 & 71.8 & 68.6 & 75.0 & 78.4 & 75.0 & 78.2 \\
\midrule
\textbf{ReferAnything-2B} & 90.9 & 91.1 & 85.5 & \underline{77.3} & \underline{69.4} & \underline{70.9} & \underline{70.6} & \underline{85.6} & 88.5 & \underline{86.9} & \underline{80.7} & \underline{76.2} & \underline{77.8} & \underline{84.0} & 78.8 & \underline{85.4} \\
\textbf{ReferAnything-4B} & 86.2 & \textbf{91.8} & \textbf{90.3} & \textbf{88.9} & \textbf{81.9} & \textbf{80.0} & \textbf{82.4} & \textbf{88.0} & 86.1 & \textbf{90.0} & \textbf{87.2} & \textbf{84.5} & \textbf{84.4} & \textbf{91.2} & \textbf{90.0} & \textbf{87.7} \\
\bottomrule
\end{tabular}%
}
\end{table*}

%% file: table/tab_trajectory.tex
\begin{table*}[!t]
\centering
\caption{Performance of models on ReferFlow-Bench. Best results are shown in \textbf{bold}, and second-best results are \underline{underlined}.}
\label{tab:trajectory}
\resizebox{\textwidth}{!}{%
\begin{tabular}{@{}l*{15}{c}@{}}
\toprule
\multirow[c]{2}{*}{\textbf{Model}} & \multicolumn{3}{c}{\textbf{Overall}} & \multicolumn{3}{c}{\textbf{Refinement}} & \multicolumn{3}{c}{\textbf{Shift}} & \multicolumn{3}{c}{\textbf{Reset}} & \multicolumn{3}{c}{\textbf{Mixture}} \\
\cmidrule(lr){2-4}\cmidrule(lr){5-7}\cmidrule(lr){8-10}\cmidrule(lr){11-13}\cmidrule(lr){14-16}
& \textbf{Q-Acc} & \textbf{T-Acc} & \textbf{F-Acc} & \textbf{Q-Acc} & \textbf{T-Acc} & \textbf{F-Acc} & \textbf{Q-Acc} & \textbf{T-Acc} & \textbf{F-Acc} & \textbf{Q-Acc} & \textbf{T-Acc} & \textbf{F-Acc} & \textbf{Q-Acc} & \textbf{T-Acc} & \textbf{F-Acc} \\
\midrule
% \rowcolor{black!8}[0pt][0pt]
\multicolumn{16}{@{}c@{}}{\textit{\textbf{General MLLMs}}} \\
Qwen3-VL-2B~\citep{bai2025qwen3} & 35.6 & 6.3 & 29.6 & 21.4 & 2.7 & 29.9 & 44.3 & 12.3 & 28.3 & 39.9 & 5.8 & 30.9 & 36.9 & 4.3 & 29.2 \\
Qwen3.5-2B~\citep{qwen3.5} & 35.2 & 5.3 & 33.5 & 19.2 & 0.0 & 45.6 & 48.1 & 12.1 & 30.6 & 41.5 & 6.5 & 26.0 & 32.0 & 2.5 & 31.8 \\
Youtu-VL-4B~\citep{wei2026youtu} & 30.7 & 4.2 & 22.3 & 10.3 & 1.4 & 20.6 & 45.0 & 9.3 & 25.6 & 37.7 & 4.2 & 19.4 & 29.7 & 2.0 & 23.4 \\
Qwen3-VL-4B~\citep{bai2025qwen3} & 36.8 & 7.0 & 33.1 & 21.8 & 3.1 & 34.6 & 46.9 & 13.9 & 33.4 & 40.1 & 6.0 & 34.1 & 38.4 & 5.0 & 30.4 \\
Qwen3.5-4B~\citep{qwen3.5} & 39.1 & 8.7 & 32.5 & 27.1 & 3.3 & 34.7 & 47.4 & 14.9 & 34.9 & 46.2 & 8.2 & 29.6 & 35.6 & 8.3 & 30.6 \\
Qwen3-VL-8B~\citep{bai2025qwen3} & 38.0 & 6.9 & 36.2 & 25.0 & 4.9 & 50.8 & 47.5 & 11.6 & 32.3 & 38.9 & 5.6 & 25.4 & 40.6 & 5.6 & 36.4 \\
InternVL3.5-8B~\citep{wang2025internvl3} & 29.6 & 5.1 & 23.5 & 18.5 & 4.2 & 21.7 & 39.1 & 9.6 & 26.6 & 29.3 & 2.2 & 21.1 & 31.5 & 4.5 & 24.6 \\
Ovis2.5-9B~\citep{lu2025ovis25technicalreport} & 27.3 & 3.7 & 24.3 & 14.6 & 2.6 & 31.9 & 34.7 & 8.3 & 13.6 & 29.0 & 1.2 & 20.7 & 30.8 & 2.4 & 30.8 \\
Qwen3.5-9B~\citep{qwen3.5} & 41.0 & 9.4 & 35.7 & 28.2 & 3.1 & 35.9 & 51.4 & 15.8 & 36.9 & 48.5 & 8.9 & 31.8 & 35.7 & 9.7 & 38.2 \\
GLM-4.6V-Flash-9B~\citep{vteam2025glm45vglm41vthinkingversatilemultimodal} & 42.7 & 11.0 & 38.2 & 26.2 & 5.4 & 42.0 & 52.7 & 20.0 & 36.8 & 46.9 & 8.4 & 31.3 & 45.0 & 10.2 & 42.7 \\
\midrule
% \rowcolor{black!8}[0pt][0pt]
\multicolumn{16}{@{}c@{}}{\textit{\textbf{Grounding-Specialized MLLMs}}} \\
WeVisOne-VL-2B~\citep{liang2026wevisone} & 41.7 & 9.8 & 40.7 & 32.7 & 9.6 & 53.3 & 51.5 & 19.4 & 45.1 & 43.4 & 8.5 & 28.8 & 39.1 & 1.9 & 35.5 \\
Rex-Omni-3B~\citep{jiang2026detect} & 51.2 & 13.4 & 41.1 & 43.8 & 14.2 & 50.6 & 58.1 & 20.6 & 42.8 & 48.6 & 12.1 & \underline{36.8} & 54.3 & 6.6 & 34.0 \\
WeVisOne-VL-4B~\citep{liang2026wevisone} & 45.1 & 12.6 & 47.7 & 38.3 & 13.6 & 60.3 & 54.1 & 21.8 & 50.7 & 44.1 & 8.9 & 32.0 & 43.9 & 6.0 & 48.0 \\
DeepEyes-7B~\citep{zheng2026deepeyes} & 25.4 & 4.1 & 18.5 & 12.3 & 2.4 & 20.2 & 32.6 & 4.6 & 14.2 & 27.3 & 7.4 & 19.2 & 29.4 & 1.8 & 20.3 \\
RegionReasoner-7B~\citep{sun2026regionreasoner} & 28.8 & 4.1 & 19.3 & 14.9 & 0.0 & 7.8 & 36.8 & 8.6 & 23.6 & 38.4 & 4.9 & 22.8 & 25.2 & 2.8 & 22.8 \\
\midrule
\textbf{ReferAnything-2B}
& \underline{54.2} & \underline{19.4} & \underline{56.1}
& \underline{45.7} & \underline{21.7} & \underline{69.8}
& \underline{62.0} & \underline{29.5} & \underline{58.2}
& \underline{54.5} & \underline{15.3} & 36.4
& \underline{54.5} & \underline{10.8} & \underline{60.1} \\
\textbf{ReferAnything-4B} & \textbf{57.5} & \textbf{23.6} & \textbf{60.0} & \textbf{50.9} & \textbf{27.8} & \textbf{75.1} & \textbf{64.9} & \textbf{32.7} & \textbf{60.9} & \textbf{56.6} & \textbf{20.7} & \textbf{38.6} & \textbf{57.5} & \textbf{12.9} & \textbf{65.2} \\
\bottomrule
\end{tabular}%
}
\end{table*}

%% file: table/tab_layout.tex
\begin{table*}[!t]
\centering
\caption{Performance of models on the document layout grounding benchmarks DocLayNet and M6Doc. Best results are shown in \textbf{bold}, and second-best results are \underline{underlined}.}
\label{tab:layout}
\resizebox{0.8\textwidth}{!}{%
\begin{tabular}{lcccccc}
\toprule
\multirow[c]{2}{*}{\textbf{Model}} & \multicolumn{3}{c}{\textbf{DocLayNet}} & \multicolumn{3}{c}{\textbf{M6Doc}} \\
\cmidrule(lr){2-4}\cmidrule(lr){5-7}
& \textbf{F1@0.50} & \textbf{F1@0.95} & \textbf{F1@mIoU} & \textbf{F1@0.50} & \textbf{F1@0.95} & \textbf{F1@mIoU} \\
\midrule
% \multicolumn{7}{c}{\textit{\textbf{Open-set Specialized Detectors}}} \\
% Grounding DINO-Swin-T~\citep{liu2024grounding} & 7.4 & 2.3 & 5.3 & 11.4 & 3.1 & 8.1 \\
% \midrule
% \multicolumn{7}{c}{\textit{\textbf{Closed-set Specialized Detectors}}} \\
% DocLayout-YOLO~\citep{zhao2024doclayoutyolo} & \textbf{91.2} & \textbf{52.1} & \textbf{81.1} & -- & -- & -- \\
% \midrule
\multicolumn{7}{c}{\textit{\textbf{General MLLMs}}} \\
Qwen3-VL-2B~\citep{bai2025qwen3} & 37.9 & 2.8 & 20.1 & 23.4 & 2.4 & 13.3 \\
Qwen3.5-2B~\citep{qwen3.5} & 21.6 & 1.4 & 11.8 & 8.8 & 1.3 & 4.7 \\
Qwen3-VL-4B~\citep{bai2025qwen3} & 60.8 & 8.2 & 37.2 & 30.6 & 4.9 & 19.0 \\
Qwen3.5-4B~\citep{qwen3.5} & 52.5 & 4.7 & 31.4 & 16.5 & 1.5 & 8.3 \\
Qwen3-VL-8B~\citep{bai2025qwen3} & 54.7 & 6.7 & 34.1 & 37.2 & 4.9 & 22.7 \\
InternVL3.5-8B~\citep{wang2025internvl3} & 13.5 & 0.5 & 5.7 & 4.6 & 0.1 & 1.8 \\
Ovis2.5-9B~\citep{lu2025ovis25technicalreport} & 5.8 & 0.1 & 2.0 & 5.9 & 0.1 & 2.0 \\
Qwen3.5-9B~\citep{qwen3.5} & 55.4 & 6.5 & 34.7 & 29.4 & 4.1 & 17.4 \\
GLM-4.6V-Flash-9B~\citep{vteam2025glm45vglm41vthinkingversatilemultimodal} & 19.8 & 3.3 & 10.8 & 19.2 & 2.4 & 11.2 \\
\midrule
\multicolumn{7}{c}{\textit{\textbf{Grounding-Specialized MLLMs}}} \\
WeVisOne-VL-2B~\citep{liang2026wevisone} & 36.6 & 5.3 & 23.2 & 33.8 & 4.5 & 20.0 \\
Rex-Omni-3B~\citep{jiang2026detect} & \underline{89.5} & 28.4 & 70.7 & 76.3 & 18.7 & 55.6 \\
LocateAnything-3B-Hybrid~\citep{wang2026locateanything} & \textbf{91.1} & 35.8 & \underline{76.8} & \textbf{90.6} & 25.8 & \underline{70.1} \\
GroundAnything-4B~\citep{yu2026groundanything} & 75.7 & \textbf{37.8} & 68.4 & 71.4 & 25.0 & 56.7 \\
WeVisOne-VL-4B~\citep{liang2026wevisone} & 55.7 & 7.5 & 36.9 & 38.4 & 6.2 & 23.2 \\
\midrule
\textbf{ReferAnything-2B} & 87.0 & 31.7 & 72.8 & 84.7 & \underline{27.9} & 67.3 \\
\textbf{ReferAnything-4B} & 89.0 & \underline{37.1} & \textbf{77.1} & \underline{87.9} & \textbf{32.0} & \textbf{72.1} \\
\bottomrule
\end{tabular}%
}
\end{table*}

%% file: table/tab_ocr.tex
\begin{table*}[!t]
\centering
\caption{Performance of models on the OCR benchmarks ICDAR2015 and TotalText. Best results are shown in \textbf{bold}, and second-best results are \underline{underlined}.}
\label{tab:ocr}
\resizebox{0.8\textwidth}{!}{%
\begin{tabular}{lcccccc}
\toprule
\multirow[c]{2}{*}{\textbf{Model}} & \multicolumn{3}{c}{\textbf{ICDAR2015}} & \multicolumn{3}{c}{\textbf{TotalText}} \\
\cmidrule(lr){2-4}\cmidrule(lr){5-7}
& \textbf{F1@0.50} & \textbf{F1@0.95} & \textbf{F1@mIoU} & \textbf{F1@0.50} & \textbf{F1@0.95} & \textbf{F1@mIoU} \\
\midrule
% \multicolumn{7}{c}{\textit{\textbf{Open-set Specialized Detectors}}} \\
% Grounding DINO-Swin-T~\citep{liu2024grounding} & 58.6 & 0.8 & 34.7 & 54.2 & 3.6 & 37.4 \\
% \midrule
\multicolumn{7}{c}{\textit{\textbf{Closed-Set Specialist Detector}}} \\
PP-OCRv5~\citep{cui2025paddleocr} & 38.2 & 1.2 & 25.6 & 40.2 & 0.7 & 25.7 \\
\midrule
\multicolumn{7}{c}{\textit{\textbf{General MLLMs}}} \\
Qwen3-VL-2B~\citep{bai2025qwen3} & 49.5 & 1.9 & 27.4 & 60.8 & 6.5 & 33.6 \\
Qwen3.5-2B~\citep{qwen3.5} & 14.8 & 0.2 & 5.7 & 26.2 & 1.4 & 15.0 \\
Youtu-VL-4B~\citep{wei2026youtu} & 30.2 & 0.1 & 14.9 & 18.4 & 0.9 & 9.5 \\
Qwen3-VL-4B~\citep{bai2025qwen3} & 51.5 & 1.7 & 28.4 & 55.4 & 3.6 & 36.1 \\
Qwen3.5-4B~\citep{qwen3.5} & 41.2 & 0.4 & 19.6 & 54.4 & 4.8 & 31.6 \\
Qwen3-VL-8B~\citep{bai2025qwen3} & 54.2 & 1.4 & 30.8 & 59.4 & 2.7 & 37.3 \\
InternVL3.5-8B~\citep{wang2025internvl3} & 4.4 & 0.0 & 1.1 & 5.3 & 0.0 & 2.1 \\
Ovis2.5-9B~\citep{lu2025ovis25technicalreport} & 16.0 &0.0 &5.7&30.9&0.1 &14.1 \\
Qwen3.5-9B~\citep{qwen3.5} & 56.0 & 0.9 & 29.9 & 63.8 & 4.5 & 37.3 \\
GLM-4.6V-Flash-9B~\citep{vteam2025glm45vglm41vthinkingversatilemultimodal} & 39.7 & 0.4 & 22.8 & 24.4 & 1.7 & 15.0 \\
\midrule
\multicolumn{7}{c}{\textit{\textbf{Grounding-Specialized MLLMs}}} \\
WeVisOne-VL-2B~\citep{liang2026wevisone} & 65.3 & 2.0 & 42.6 & 61.5 & 2.7 & 42.5 \\
Rex-Omni-3B~\citep{jiang2026detect} & 45.2 & 0.3 & 28.1 & 56.6 & 3.9 & 40.6 \\
LocateAnything-3B-Hybrid~\citep{wang2026locateanything} & 38.4 & 0.4 & 26.4 & 58.9 & 5.1 & 43.3 \\
GroundAnything-4B~\citep{yu2026groundanything} & 58.5 & 2.1 & 41.8 & 60.5 & 5.4 & 43.1 \\
WeVisOne-VL-4B~\citep{liang2026wevisone} & 69.1 & \underline{2.3}& 47.8 & 70.1 & 6.9 & 52.0 \\

\midrule
\textbf{ReferAnything-2B} & \underline{80.2} & \textbf{2.8} & \underline{55.5} & \underline{80.0} & \underline{7.7} & \underline{59.8} \\
\textbf{ReferAnything-4B} & \textbf{84.3} & \underline{2.3} & \textbf{59.9} & \textbf{83.1} & \textbf{9.1} & \textbf{63.4} \\
\bottomrule
\end{tabular}%
}
\end{table*}

%% file: table/tab_gui.tex
\begin{table*}[!t]
\centering
\caption{Performance of models on the GUI grounding benchmarks ScreenSpot-v2 and OSWorld-G. Best results are shown in \textbf{bold}, and second-best results are \underline{underlined}.}
\label{tab:gui2}
\resizebox{0.8\textwidth}{!}{%
\begin{tabular}{lcccccccc}
\toprule
\multirow[c]{3}{*}{\textbf{Model}} & \multicolumn{7}{c}{\textbf{ScreenSpot-v2}} & \textbf{OSWorld-G} \\
\cmidrule(lr){2-8}\cmidrule(lr){9-9}
& \multicolumn{2}{c}{\textbf{Mobile}} & \multicolumn{2}{c}{\textbf{Desktop}} & \multicolumn{2}{c}{\textbf{Web}} & \textbf{Overall} & \textbf{Exact} \\
\cmidrule(lr){2-3}\cmidrule(lr){4-5}\cmidrule(lr){6-7}
& \textbf{Text} & \textbf{Icon} & \textbf{Text} & \textbf{Icon} & \textbf{Text} & \textbf{Icon} & \textbf{Acc} & \textbf{Acc} \\
\midrule
% \multicolumn{9}{c}{\textit{\textbf{Open-set Specialized Detectors}}} \\
% Grounding DINO-Swin-T~\citep{liu2024grounding} & 8.5 & 6.3 & 6.7 & 4.0 & 1.8 & 6.3 & 5.6 & \\
% \midrule
\multicolumn{9}{c}{\textit{\textbf{General MLLMs}}} \\
Qwen3-VL-2B~\citep{bai2025qwen3} & 93.1 & 70.6 & 79.9 & 61.4 & 79.9 & 62.1 & 76.5 & 33.5 \\
Qwen3.5-2B~\citep{qwen3.5} & 85.2 & 67.3 & 80.9 & 57.1 & 81.2 & 59.1 & 73.6 & 36.7 \\
Youtu-VL-4B~\citep{wei2026youtu} & 92.1 & 77.3 & 92.8 & 77.1 & 85.9 & 74.9 & 84.2 & 41.7 \\
Qwen3-VL-4B~\citep{bai2025qwen3} & 95.9 & 83.4 & 93.3 & 82.1 & 87.6 & 78.3 & 87.6 & 56.9 \\
Qwen3.5-4B~\citep{qwen3.5} & \textbf{99.0} & 88.2 & \underline{97.9} & 89.3 & \textbf{95.7} & \underline{90.6} & \underline{94.0} & 54.6 \\
Qwen3-VL-8B~\citep{bai2025qwen3} & \underline{98.6} & \underline{89.6} & \textbf{98.5} & 87.9 & \underline{94.9} & 89.2 & 93.7 & 56.9 \\
InternVL3.5-8B~\citep{wang2025internvl3} & 95.9 & 85.3 & 92.8 & 78.6 & 91.0 & 74.9 & 87.5 & 38.7 \\
Ovis2.5-9B~\citep{lu2025ovis25technicalreport} & 39.0 & 27.5 & 42.8 & 29.3 & 21.4 & 20.7 & 30.4 & 10.3 \\
Qwen3.5-9B~\citep{qwen3.5} & 96.6 & 88.2 & \underline{97.9} & \underline{93.6} & 87.6 & 78.8 & 90.6 & 61.0 \\
GLM-4.6V-Flash-9B~\citep{vteam2025glm45vglm41vthinkingversatilemultimodal} & 97.6 & 84.8 & 96.9 & 81.4 & 94.4 & 79.3 & 90.1 & 47.2 \\
\midrule
\multicolumn{9}{c}{\textit{\textbf{Grounding-Specialized MLLMs}}} \\
WeVisOne-VL-2B~\citep{liang2026wevisone} & 90.7 & 70.6 & 87.6 & 68.6 & 85.0 & 61.6 & 78.8 & 39.5 \\
Rex-Omni-3B~\citep{jiang2026detect} & 96.9 & 82.5 & \underline{97.9} & 80.7 & 89.7 & 76.4 & 88.3 & 46.1 \\
LocateAnything-3B-Hybrid~\citep{wang2026locateanything} & 96.2 & 83.9 & 92.8 & 89.3 & 88.9 & 86.2 & 89.9 & 60.5 \\
GroundAnything-4B~\citep{yu2026groundanything} & \underline{98.6} & \textbf{91.0} & \underline{97.9} & \textbf{95.0} & \underline{94.9} & \textbf{95.1} & \textbf{95.6} & \textbf{81.2} \\

WeVisOne-VL-4B~\citep{liang2026wevisone} & 95.2 & 75.4 & 91.8 & 79.3 & 91.0 & 74.4 & 85.5 & 45.4 \\
\midrule
\textbf{ReferAnything-2B} & 95.5 & 81.0 & 97.4 & 90.0 & 92.7 & 82.3 & 90.2 & 65.1 \\
\textbf{ReferAnything-4B} & 96.9 & 84.8 & \textbf{98.5} & \underline{93.6} & 94.4 & 83.3 & 92.1 & \underline{69.7} \\
\bottomrule
\end{tabular}%
}
\end{table*}

%% file: table/tab_scpro.tex
\begin{table*}[!t]
\centering
\caption{Performance of models on the GUI grounding benchmark ScreenSpot-Pro. Best results are shown in \textbf{bold}, and second-best results are \underline{underlined}.}
\label{tab:screenspot_pro}
\resizebox{\textwidth}{!}{%
\begin{tabular}{l*{13}{c}}
\toprule
\multirow[c]{3}{*}{\textbf{Model}} & \multicolumn{13}{c}{\textbf{ScreenSpot-Pro}} \\
\cmidrule(lr){2-14}
& \multicolumn{2}{c}{\textbf{Dev}} & \multicolumn{2}{c}{\textbf{Creative}} & \multicolumn{2}{c}{\textbf{CAD}} & \multicolumn{2}{c}{\textbf{Scientific}} & \multicolumn{2}{c}{\textbf{Office}} & \multicolumn{2}{c}{\textbf{OS}} & \multirow[c]{2}{*}{\textbf{Avg}} \\
\cmidrule(lr){2-3}\cmidrule(lr){4-5}\cmidrule(lr){6-7}\cmidrule(lr){8-9}\cmidrule(lr){10-11}\cmidrule(lr){12-13}
& \textbf{Text} & \textbf{Icon} & \textbf{Text} & \textbf{Icon} & \textbf{Text} & \textbf{Icon} & \textbf{Text} & \textbf{Icon} & \textbf{Text} & \textbf{Icon} & \textbf{Text} & \textbf{Icon} & \\
\midrule
\multicolumn{14}{c}{\textit{\textbf{General MLLMs}}} \\
Qwen3-VL-2B~\citep{bai2025qwen3}
& 47.4 & 7.6 & 29.3 & 8.4 & 23.9 & 7.8 & 38.9 & 18.2 & 49.2 & 22.6 & 37.4 & 20.2 & 27.8 \\
Qwen3.5-2B~\citep{qwen3.5}
& 48.7 & 11.7 & 49.0 & 13.3 & 32.0 & 7.8 & 63.9 & 21.8 & 62.1 & 30.2 & 43.0 & 21.3 & 36.9 \\
Youtu-VL-4B~\citep{wei2026youtu}
& 54.5 & 6.9 & 56.6 & 8.4 & 48.7 & 21.9 & 66.7 & 25.5 & 78.5 & 30.2 & 57.0 & 22.5 & 43.5 \\
Qwen3-VL-4B~\citep{bai2025qwen3}
& 64.3 & 22.1 & 58.6 & 17.5 & 46.7 & 17.2 & 70.1 & 25.5 & 70.1 & 30.2 & 60.7 & 25.8 & 46.3 \\
Qwen3.5-4B~\citep{qwen3.5}
& 61.0 & 23.4 & 59.1 & 23.8 & 48.2 & 23.4 & 68.1 & 29.1 & 73.4 & 30.2 & 62.6 & 31.5 & 48.1 \\
Qwen3-VL-8B~\citep{bai2025qwen3}
& 75.3 & 30.3 & \underline{71.2} & 21.0 & \underline{60.9} & 26.6 & 76.4 & 40.0 & \textbf{83.6} & 37.7 & \textbf{73.8} & 33.7 & 56.9 \\
InternVL3.5-8B~\citep{wang2025internvl3}
& 39.6 & 2.8 & 23.7 & 3.5 & 14.2 & 4.7 & 50.0 & 16.4 & 36.2 & 7.5 & 21.5 & 5.6 & 21.1 \\
Ovis2.5-9B~\citep{lu2025ovis25technicalreport}
& 0.6 & 2.1 & 1.0 & 0.0 & 2.0 & 0.0 & 4.9 & 0.9 & 5.1 & 3.8 & 1.9 & 0.0 & 2.0 \\
Qwen3.5-9B~\citep{qwen3.5}
& 70.8 & 37.9 & 64.1 & 30.8 & 40.1 & 28.1 & 72.9 & 33.6 & 74.6 & 49.1 & \underline{69.2} & 38.2 & 53.1 \\
GLM-4.6V-Flash-9B~\citep{vteam2025glm45vglm41vthinkingversatilemultimodal}
& 70.8 & 11.0 & 59.6 & 11.2 & 41.1 & 14.1 & 71.5 & 17.3 & 65.5 & 18.9 & 60.7 & 19.1 & 42.9 \\
\midrule
\multicolumn{14}{c}{\textit{\textbf{Grounding-Specialized MLLMs}}} \\
WeVisOne-VL-2B~\citep{liang2026wevisone}
& 46.1 & 1.4 & 40.4 & 7.0 & 25.4 & 7.8 & 53.5 & 12.7 & 53.7 & 30.2 & 36.4 & 5.6 & 29.3 \\
Rex-Omni-3B~\citep{jiang2026detect}
& 61.0 & 9.7 & 53.0 & 12.6 & 23.4 & 9.4 & 57.6 & 26.4 & 65.5 & 24.5 & 42.1 & 13.5 & 36.7 \\
LocateAnything-3B-Hybrid~\citep{wang2026locateanything}
& 70.1 & \underline{44.8} & 59.6 & \underline{36.4} & 58.9 & \underline{37.5} & 71.5 & \underline{51.8} & 72.9 & \underline{58.5} & 58.9 & \underline{40.4} & \underline{57.1} \\
GroundAnything-4B~\citep{yu2026groundanything}
& \underline{77.9} & \textbf{70.3} & \textbf{85.9} & \textbf{66.4} & \textbf{71.6} & \textbf{71.9} & \textbf{91.0} & \textbf{81.8} & \textbf{83.6} & \textbf{66.0} & 64.5 & \textbf{60.7} & \textbf{76.0} \\
WeVisOne-VL-4B~\citep{liang2026wevisone}
& 55.2 & 9.7 & 50.0 & 7.7 & 28.9 & 7.8 & 66.0 & 24.5 & 59.9 & 32.1 & 48.6 & 14.6 & 36.7 \\
\midrule
\textbf{ReferAnything-2B}
& 70.1 & 30.3 & 64.6 & 27.3 & 59.4 & 29.7 & 78.5 & 33.6 & 77.4 & \underline{58.5} & 64.5 & 30.3 & 55.0 \\
\textbf{ReferAnything-4B}
& \textbf{79.2} & 31.7 & 64.6 & 28.0 & 51.8 & 34.4 & \underline{79.9} & 37.3 & \underline{80.8} & 45.3 & 66.4 & 32.6 & 55.9 \\
\bottomrule
\end{tabular}%
}
\end{table*}

%% file: section/06_visualization.tex
\section{Visualization}
\label{sec:visualization}

\begin{figure}[!htbp]
    \centering
    \includegraphics[page=1,width=\linewidth,height=0.76\textheight,keepaspectratio]
    {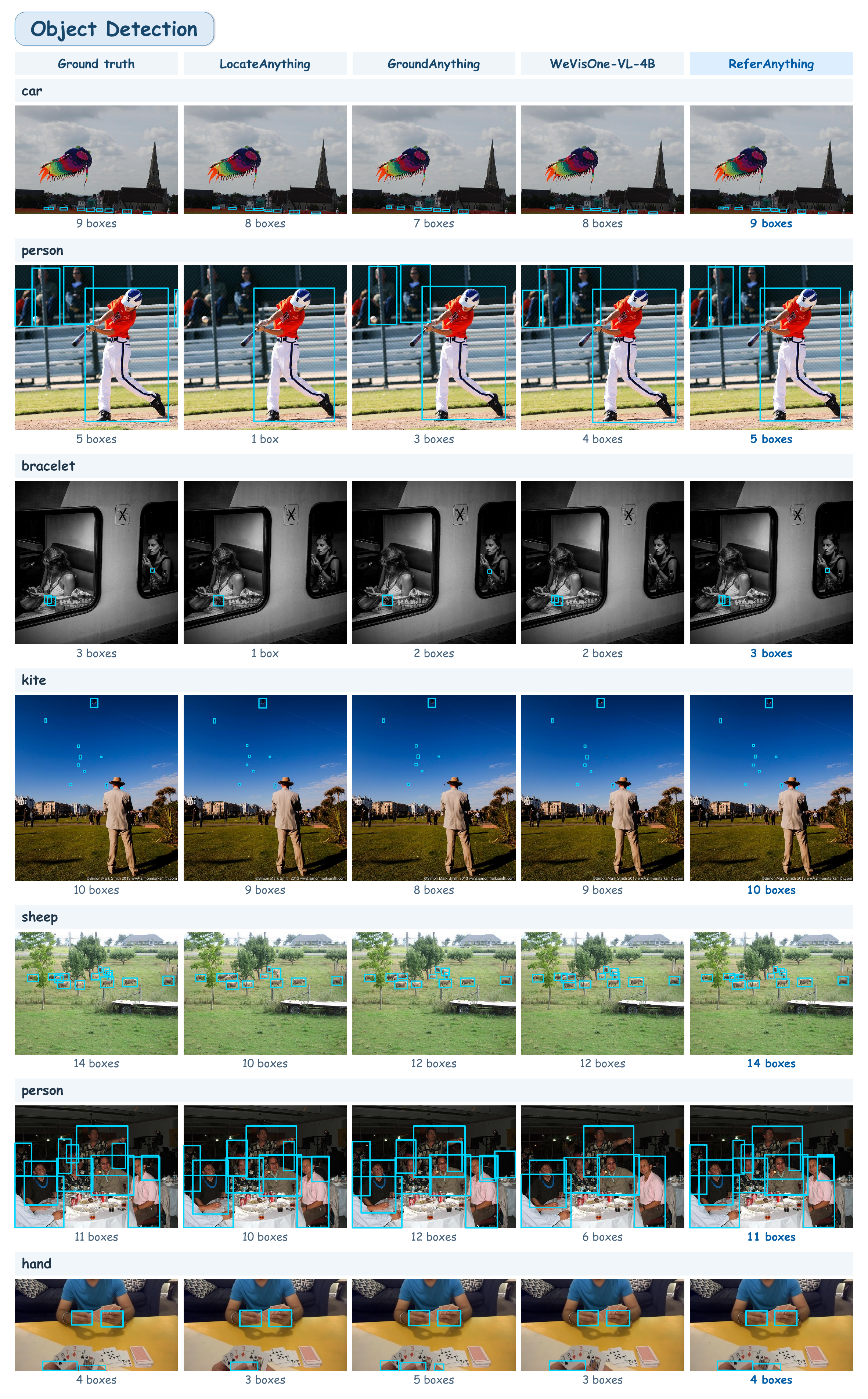}
    \caption{\textbf{Qualitative comparison on object detection.}
    Each row presents the results for a given object category.
    The numbers below the images indicate the number of annotated or predicted boxes.
    ReferAnything accurately localizes small, partially occluded, and densely distributed objects, including distant cars, kites, and sheep.}
    \label{fig:vis_detection}
\end{figure}

\begin{figure}[p]
    \centering
    \includegraphics[page=2,width=\linewidth,height=0.87\textheight,keepaspectratio]
    {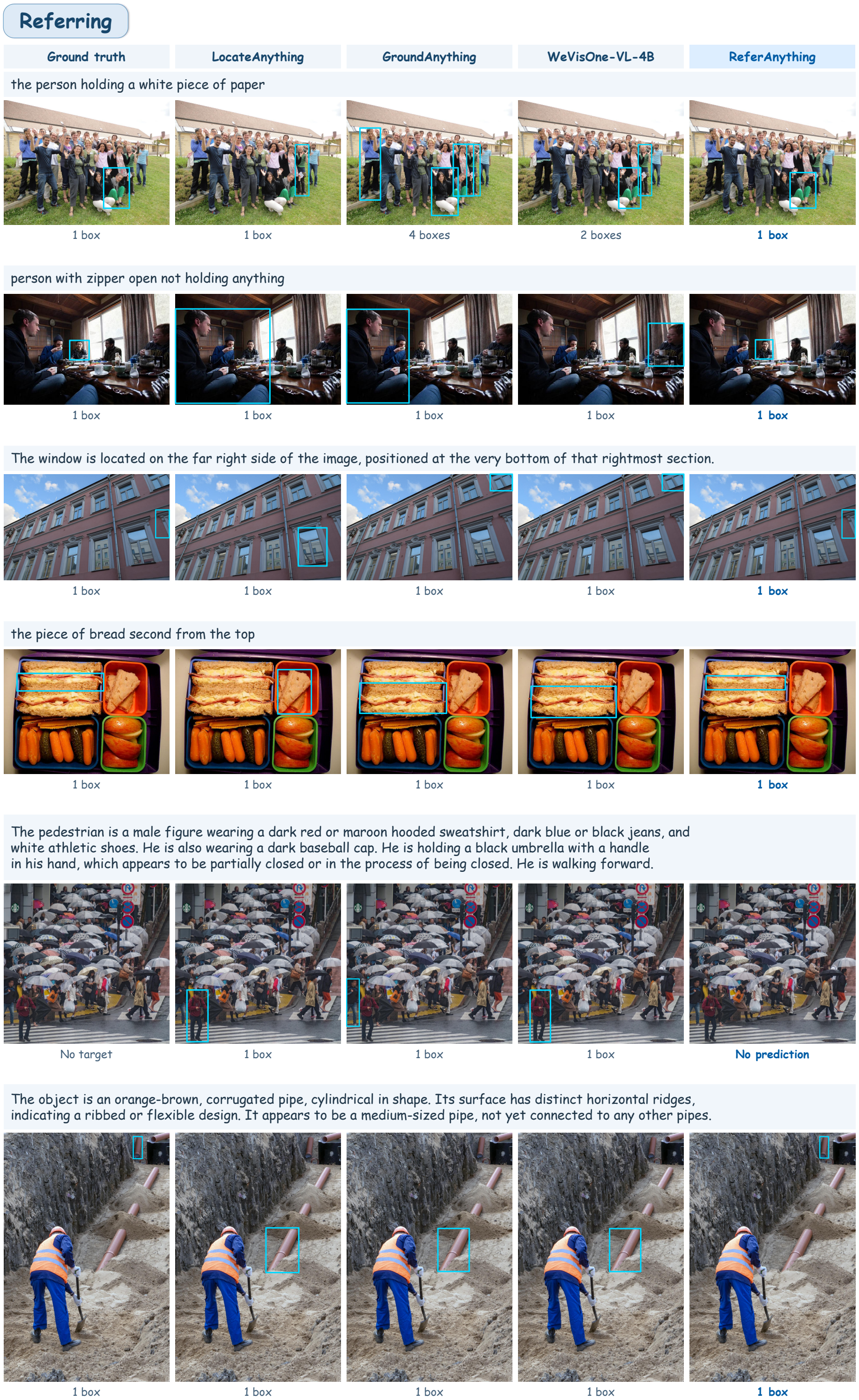}
    \caption{\textbf{Qualitative comparison on referring expression comprehension.}
    The examples cover expressions involving object attributes, spatial relations, and detailed descriptions.
    In the fifth row, no object matches the query, and ReferAnything correctly returns no prediction.}
    \label{fig:vis_referring}
\end{figure}

\begin{figure}[p]
    \centering
    \includegraphics[page=3,width=\linewidth,height=0.87\textheight,keepaspectratio]
    {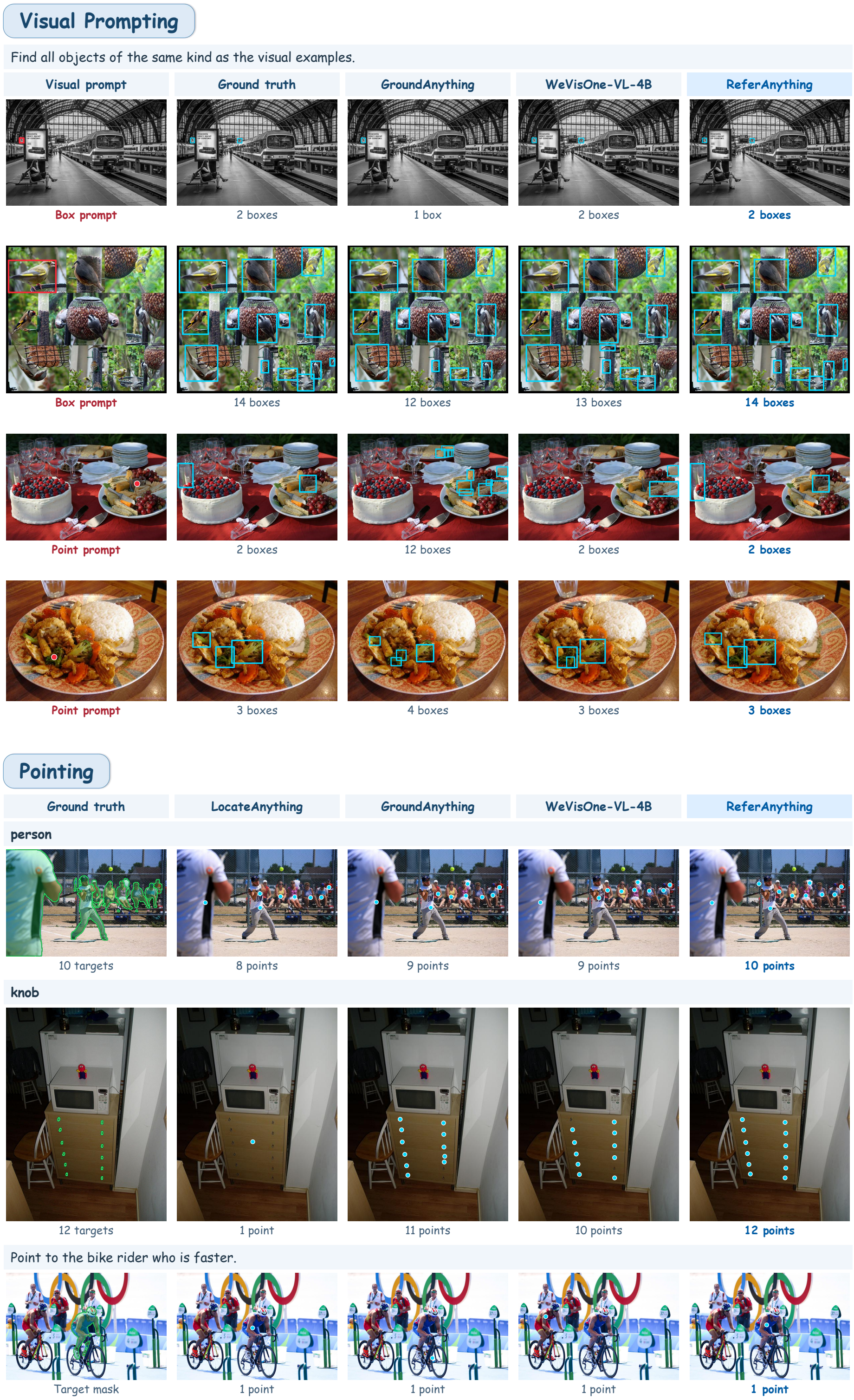}
    \caption{\textbf{Qualitative comparison on visual prompting and pointing.}
    In visual prompting (top), the model localizes objects of the same category as the examples indicated by boxes or points in the first column.
    In pointing (bottom), the model predicts one point for each target specified by the textual query.
    The green regions indicate the ground-truth targets.}
    \label{fig:vis_visual_prompting}
\end{figure}

\begin{figure}[p]
    \centering
    \includegraphics[page=4,width=\linewidth,height=0.87\textheight,keepaspectratio]
    {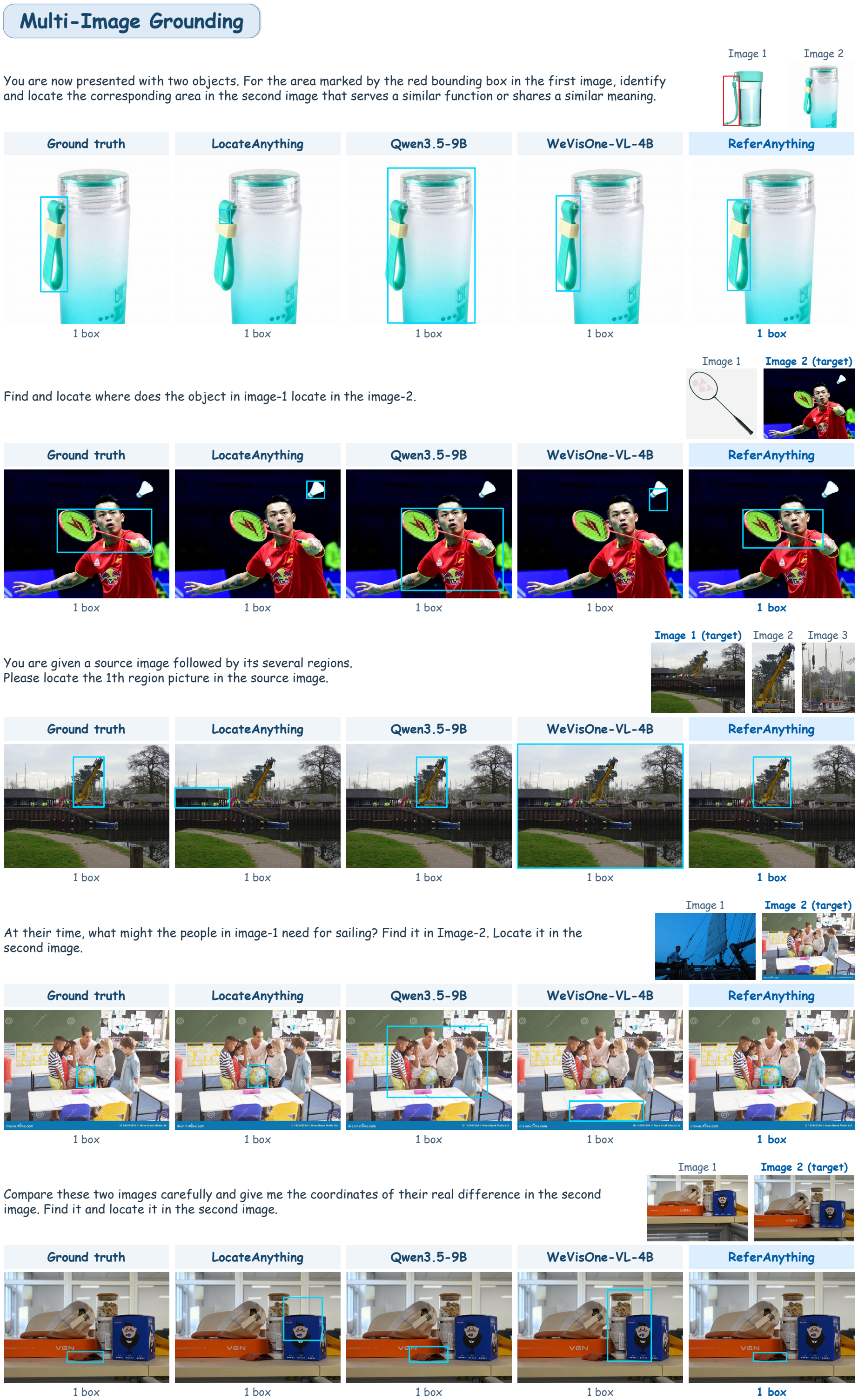}
    \caption{\textbf{Qualitative comparison on multi-image grounding.}
    Each example shows the input images and the grounding results in the designated target image.
    The queries require the model to identify corresponding regions, locate objects shared across images, infer targets from visual context, or detect differences between images.}
    \label{fig:vis_multi_image}
\end{figure}

\begin{figure}[p]
    \centering
    \includegraphics[page=5,width=\linewidth,height=0.87\textheight,keepaspectratio]
    {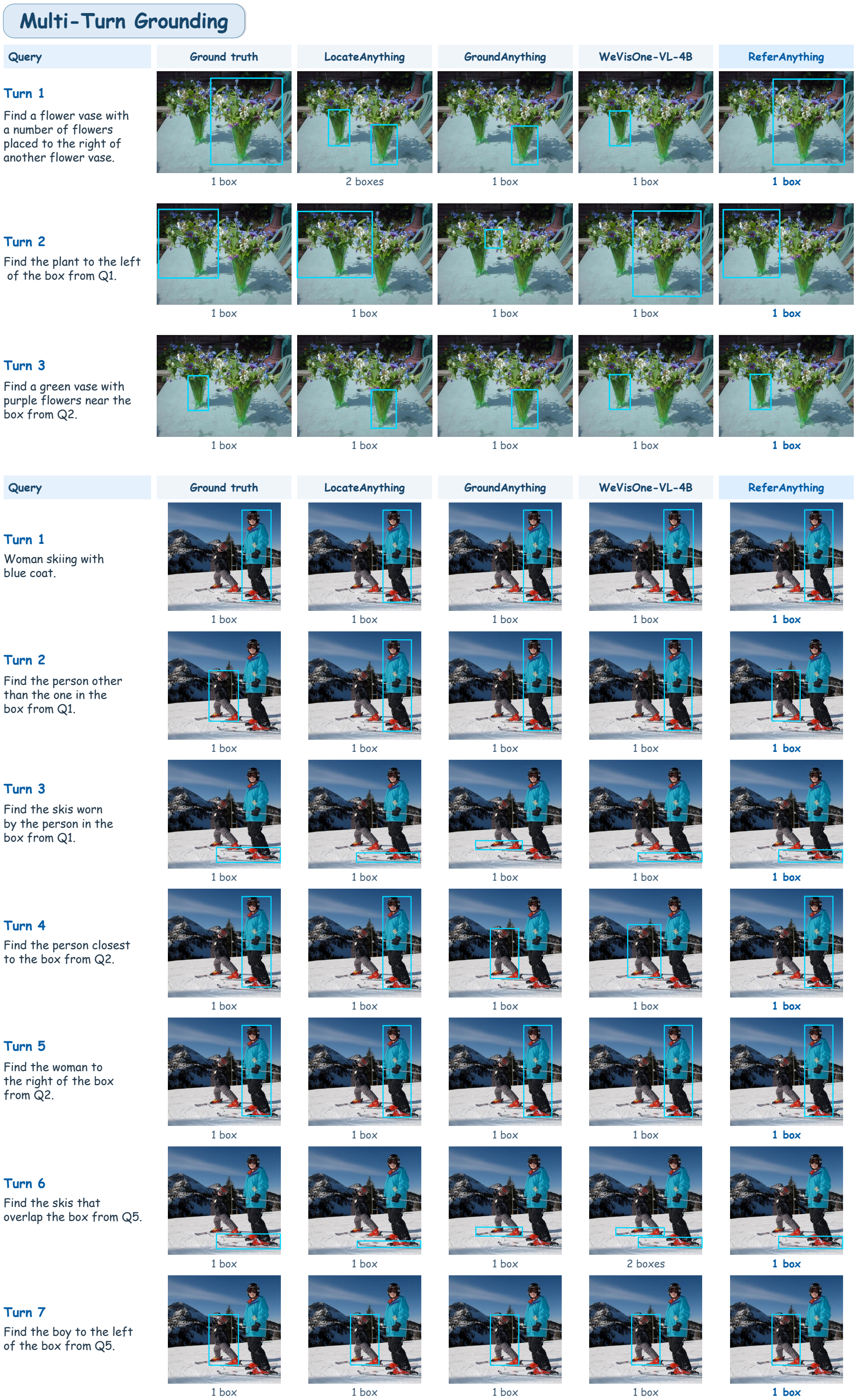}
    \caption{\textbf{Qualitative comparison on multi-turn grounding.}
    Each row corresponds to one turn of a dialogue.
    Later queries refer to regions identified in previous turns through spatial relations or object attributes.
    The two examples illustrate how ReferAnything maintains the reference across three and seven turns, respectively.}
    \label{fig:vis_multi_turn}
\end{figure}

\begin{figure}[p]
    \centering
    \includegraphics[page=6,width=\linewidth,height=0.87\textheight,keepaspectratio]
    {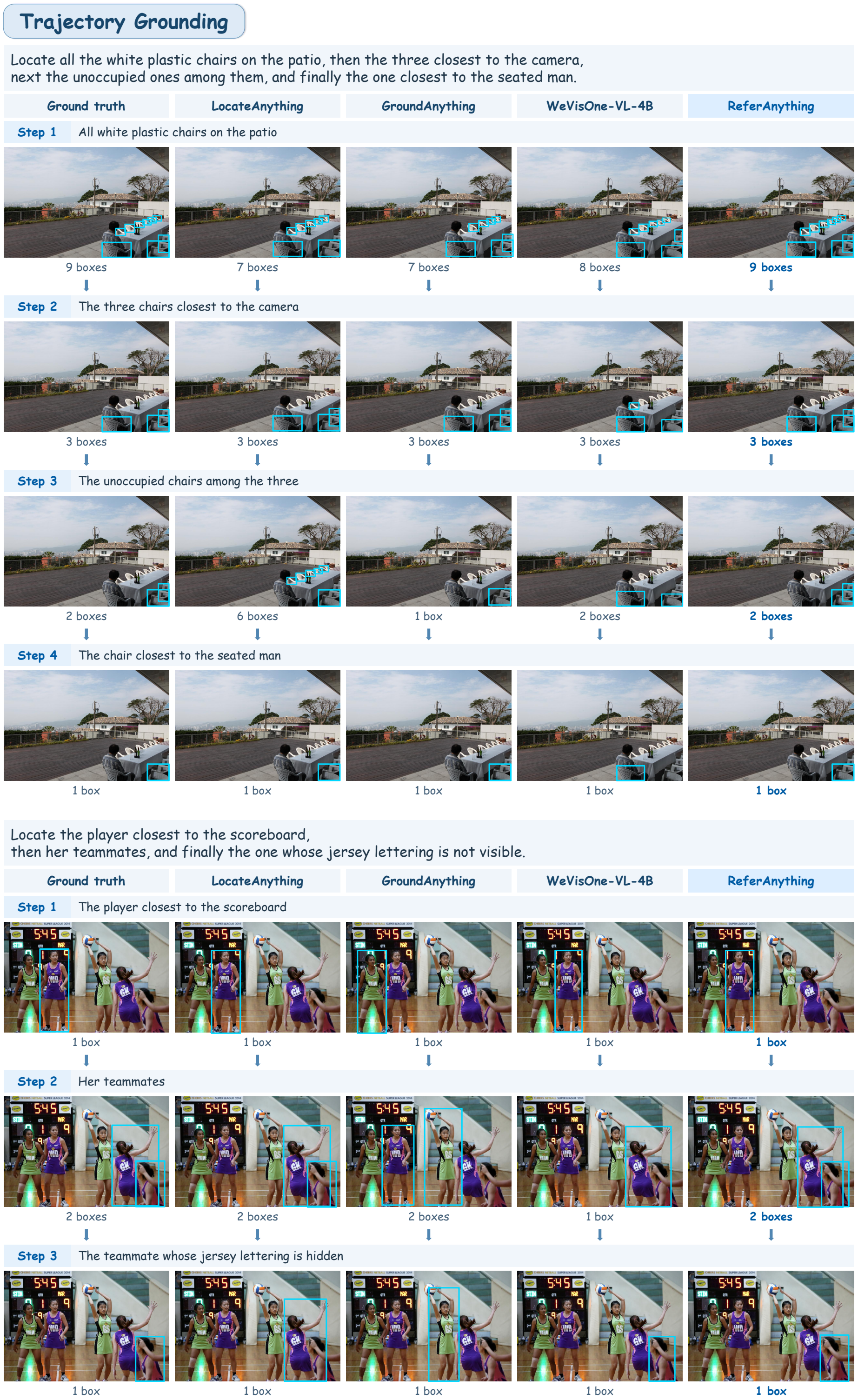}
    \caption{\textbf{Qualitative comparison on trajectory grounding.}
    Given a single instruction, the model localizes the intermediate regions and the final target in order.
    In the first example, ReferAnything progressively narrows down nine chairs to the three closest to the camera, then to the two unoccupied chairs, and finally to the one closest to the seated man.
    The second example requires identifying a player and her teammates before locating the final target.}
    \label{fig:vis_trajectory}
\end{figure}

\begin{figure}[p]
    \centering
    \includegraphics[page=7,width=\linewidth,height=0.87\textheight,keepaspectratio]
    {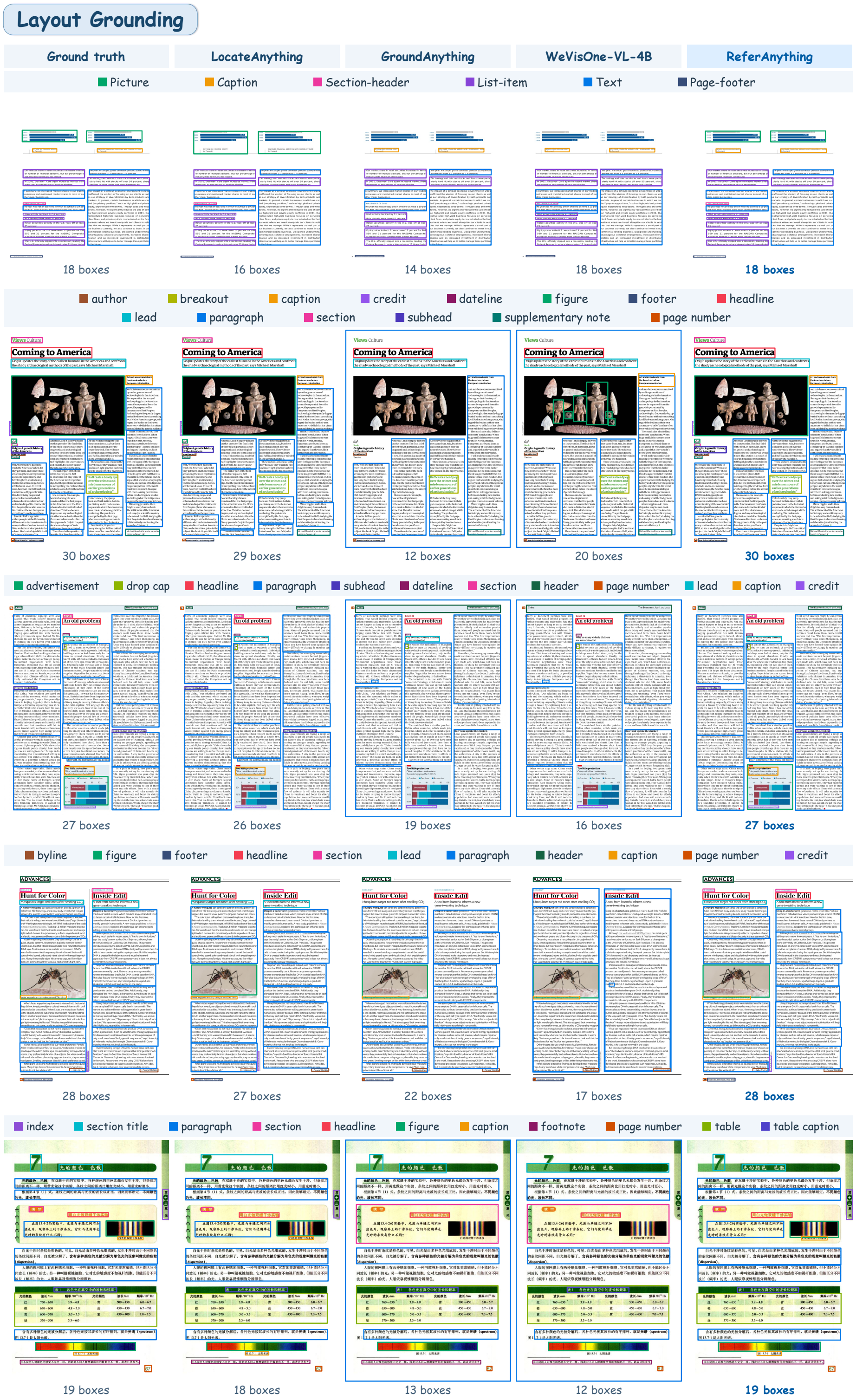}
    \caption{\textbf{Qualitative comparison on document layout analysis.}
    The requested layout categories are listed above each row.
    ReferAnything localizes document elements of different sizes and structures, including paragraphs, figures, captions, headers, and tables, across diverse page layouts.}
    \label{fig:vis_layout}
\end{figure}

\begin{figure}[p]
    \centering
    \includegraphics[page=8,width=\linewidth,height=0.87\textheight,keepaspectratio]
    {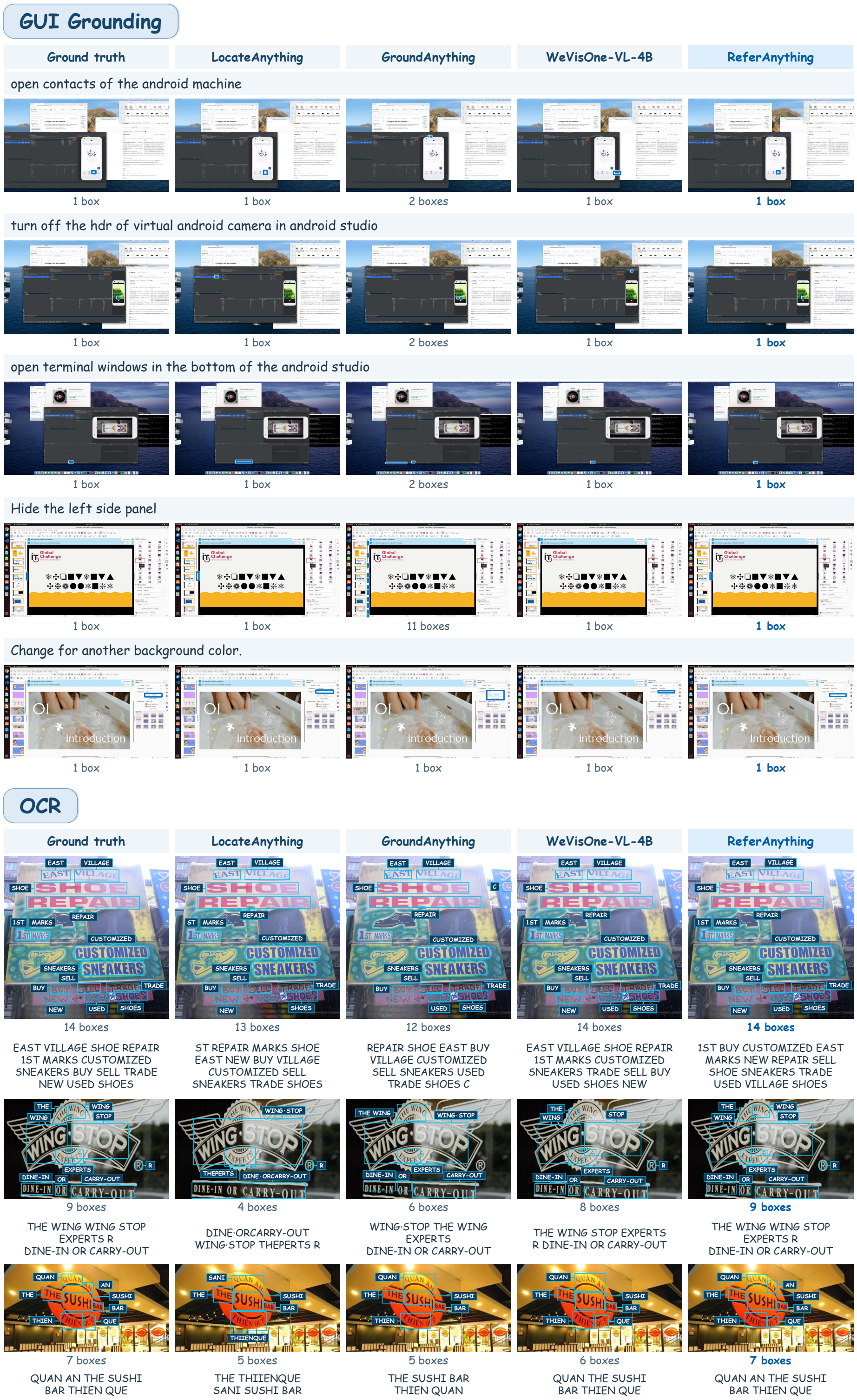}
    \caption{\textbf{Qualitative comparison on GUI grounding and optical character recognition (OCR).}
    In GUI grounding (top), the model localizes the interface element required to perform a given action.
    In OCR (bottom), the model detects and recognizes text in natural images.
    The recognized text is displayed alongside the corresponding boxes and listed below each image.}
    \label{fig:vis_gui_ocr}
\end{figure}

Figures~\ref{fig:vis_detection}--\ref{fig:vis_gui_ocr} present qualitative comparisons of ReferAnything with LocateAnything, GroundAnything, and WeVisOne-VL-4B across diverse grounding tasks. The multi-image comparison also includes Qwen3.5-9B. These examples illustrate ReferAnything's ability to localize multiple instances in crowded scenes, distinguish visually similar objects through attributes and spatial relations, and reject queries with no matching target. For multi-turn and trajectory-level grounding, we show the predicted regions at each dialogue turn and trajectory step, including cases where later targets are specified relative to earlier regions.

\clearpage

%% file: section/07_conclusion.tex
\section{Conclusion}

We present ReferAnything, a free-form visual grounding framework that combines visual evidence extraction with parallel coordinate decoding. AGLR retains target-specific visual content in continuous region states to support target discrimination and reasoning across grounding steps. SGPD decodes target boxes in parallel through four geometry-constrained rounds, eliminating cross-box autoregression. We further combine GRPO with dual-teacher on-policy self-distillation to provide step-level supervision for target selection and box localization. 
Our 2B and 4B models achieve strong performance on tasks including object detection, referring expression comprehension, visual-prompt grounding, object pointing, multi-image grounding, multi-turn grounding, trajectory-level grounding, layout grounding, OCR, and GUI grounding.

%% file: paper.bib
@article{bai2025qwen3,
  title={Qwen3-VL Technical Report},
  author={Bai, Shuai and Cai, Yuxuan and Chen, Ruizhe and Chen, Keqin and Chen, Xionghui and Cheng, Zesen and Deng, Lianghao and Ding, Wei and Gao, Chang and Ge, Chunjiang and others},
  journal={arXiv preprint arXiv:2511.21631},
  year={2025}
}

@inproceedings{dong2026interleaved,
  title={Interleaved latent visual reasoning with selective perceptual modeling},
  author={Dong, Shuai and Wang, Siyuan and Liu, Xingyu and Li, Chenglin and Hou, Haowen and Wei, Zhongyu},
  booktitle={Proceedings of the 64th Annual Meeting of the Association for Computational Linguistics (Volume 1: Long Papers)},
  pages={29316--29335},
  year={2026}
}

@article{jiang2026imagine,
  title={Imagine before you predict: Interleaved latent visual reasoning for video event prediction},
  author={Jiang, Tianxiang and Wu, Linquan and Xia, Sheng and Li, Songze and Yan, Ziang and Yang, Haoyu and Qiao, Yu and Wang, Yi},
  journal={arXiv preprint arXiv:2606.05769},
  year={2026}
}

@inproceedings{li2026prolavit,
  title={ProLaViT: Learning Progressive Latent Visual Thoughts in Structured Latent Space},
  author={Li, Peiming and Wang, Yifan and Zhang, Xiaotian and Hu, Zhiyuan and Li, Shiyu and Wei, Zheng and Tang, Yang},
  booktitle={European Conference on Computer Vision},
  pages={355--372},
  year={2026},
  organization={Springer}
}

@inproceedings{carion2020end,
  title={End-to-end object detection with transformers},
  author={Carion, Nicolas and Massa, Francisco and Synnaeve, Gabriel and Usunier, Nicolas and Kirillov, Alexander and Zagoruyko, Sergey},
  booktitle={European conference on computer vision},
  pages={213--229},
  year={2020},
  organization={Springer}
}

@misc{qwen3.5,
    title  = {{Qwen3.5}: Towards Native Multimodal Agents},
    author = {{Qwen Team}},
    month  = {February},
    year   = {2026},
    url    = {https://qwen.ai/blog?id=qwen3.5}
}

@article{wei2026youtu,
  title={Youtu-VL: Unleashing Visual Potential via Unified Vision-Language Supervision},
  author={Wei, Zhixiang and Li, Yi and Kan, Zhehan and Jiang, Xinghua and Long, Zuwei and Liu, Shifeng and Shen, Hongze and Liu, Wei and Tan, Xiaoyu and Lin, Haojia and others},
  journal={arXiv preprint arXiv:2601.19798},
  year={2026}
}

@article{wang2025internvl3,
  title={Internvl3. 5: Advancing open-source multimodal models in versatility, reasoning, and efficiency},
  author={Wang, Weiyun and Gao, Zhangwei and Gu, Lixin and Pu, Hengjun and Cui, Long and Wei, Xingguang and Liu, Zhaoyang and Jing, Linglin and Ye, Shenglong and Shao, Jie and others},
  journal={arXiv preprint arXiv:2508.18265},
  year={2025}
}

@article{schuhmann2022laion,
  title={Laion-5b: An open large-scale dataset for training next generation image-text models},
  author={Schuhmann, Christoph and Beaumont, Romain and Vencu, Richard and Gordon, Cade and Wightman, Ross and Cherti, Mehdi and Coombes, Theo and Katta, Aarush and Mullis, Clayton and Wortsman, Mitchell and others},
  journal={Advances in neural information processing systems},
  volume={35},
  pages={25278--25294},
  year={2022}
}

@inproceedings{kirillov2023segment,
  title={Segment anything},
  author={Kirillov, Alexander and Mintun, Eric and Ravi, Nikhila and Mao, Hanzi and Rolland, Chloe and Gustafson, Laura and Xiao, Tete and Whitehead, Spencer and Berg, Alexander C and Lo, Wan-Yen and others},
  booktitle={2023 IEEE/CVF international conference on computer vision (ICCV)},
  pages={3992--4003},
  year={2023},
  organization={IEEE}
}

@misc{kakaobrain2022coyo-700m,
  title         = {COYO-700M: Image-Text Pair Dataset},
  author        = {Byeon, Minwoo and Park, Beomhee and Kim, Haecheon and Lee, Sungjun and Baek, Woonhyuk and Kim, Saehoon},
  year          = {2022},
  howpublished  = {\url{https://github.com/kakaobrain/coyo-dataset}},
}

@misc{vteam2025glm45vglm41vthinkingversatilemultimodal,
      title={GLM-4.5V and GLM-4.1V-Thinking: Towards Versatile Multimodal Reasoning with Scalable Reinforcement Learning}, 
      author={{GLM-V Team} and Wenyi Hong and Wenmeng Yu and Xiaotao Gu and Guo Wang and Guobing Gan and Haomiao Tang and Jiale Cheng and Ji Qi and Junhui Ji and Lihang Pan and Shuaiqi Duan and Weihan Wang and Yan Wang and Yean Cheng and Zehai He and Zhe Su and Zhen Yang and Ziyang Pan and Aohan Zeng and Baoxu Wang and Bin Chen and Boyan Shi and Changyu Pang and Chenhui Zhang and Da Yin and Fan Yang and Guoqing Chen and Jiazheng Xu and Jiale Zhu and Jiali Chen and Jing Chen and Jinhao Chen and Jinghao Lin and Jinjiang Wang and Junjie Chen and Leqi Lei and Letian Gong and Leyi Pan and Mingdao Liu and Mingde Xu and Mingzhi Zhang and Qinkai Zheng and Sheng Yang and Shi Zhong and Shiyu Huang and Shuyuan Zhao and Siyan Xue and Shangqin Tu and Shengbiao Meng and Tianshu Zhang and Tianwei Luo and Tianxiang Hao and Tianyu Tong and Wenkai Li and Wei Jia and Xiao Liu and Xiaohan Zhang and Xin Lyu and Xinyue Fan and Xuancheng Huang and Yanling Wang and Yadong Xue and Yanfeng Wang and Yanzi Wang and Yifan An and Yifan Du and Yiming Shi and Yiheng Huang and Yilin Niu and Yuan Wang and Yuanchang Yue and Yuchen Li and Yutao Zhang and Yuting Wang and Yu Wang and Yuxuan Zhang and Zhao Xue and Zhenyu Hou and Zhengxiao Du and Zihan Wang and Peng Zhang and Debing Liu and Bin Xu and Juanzi Li and Minlie Huang and Yuxiao Dong and Jie Tang},
      year={2025},
      eprint={2507.01006},
      archivePrefix={arXiv},
      primaryClass={cs.CV},
      url={https://arxiv.org/abs/2507.01006}, 
}

@article{lu2025ovis25technicalreport,
  title={Ovis2.5 Technical Report}, 
  author={Shiyin Lu and Yang Li and Yu Xia and Yuwei Hu and Shanshan Zhao and Yanqing Ma and Zhichao Wei and Yinglun Li and Lunhao Duan and Jianshan Zhao and Yuxuan Han and Haijun Li and Wanying Chen and Junke Tang and Chengkun Hou and Zhixing Du and Tianli Zhou and Wenjie Zhang and Huping Ding and Jiahe Li and Wen Li and Gui Hu and Yiliang Gu and Siran Yang and Jiamang Wang and Hailong Sun and Yibo Wang and Hui Sun and Jinlong Huang and Yuping He and Shengze Shi and Weihong Zhang and Guodong Zheng and Junpeng Jiang and Sensen Gao and Yi-Feng Wu and Sijia Chen and Yuhui Chen and Qing-Guo Chen and Zhao Xu and Weihua Luo and Kaifu Zhang},
  year={2025},
  journal={arXiv:2508.11737}
}

@inproceedings{zheng2026deepeyes,
 author = {Zheng, Ziwei and Yang, Minghao and Hong, Jack and Zhao, Chenxiao and Xu, Guohai and Yang, Le and Shen, Chao and XingYu},
 booktitle = {International Conference on Learning Representations},
 editor = {C. Vondrick and B. Hariharan and C. Raffel and L. Pinto and D. Yang and A. Faust},
 pages = {126775--126798},
 title = {DeepEyes: Incentivizing "Thinking with Images" via Reinforcement Learning},
 url = {https://proceedings.iclr.cc/paper_files/paper/2026/file/cdb347d7516d52a9280ea9d6708911f6-Paper-Conference.pdf},
 volume = {2026},
 year = {2026}
}

@inproceedings{sun2026regionreasoner,
  title={RegionReasoner: Region-Grounded Multi-Round Visual Reasoning},
  author={Sun, Wenfang and Chen, Hao and Du, Yingjun and Zheng, Yefeng and Snoek, Cees G},
  booktitle={International Conference on Learning Representations},
  volume={2026},
  pages={80583--80603},
  year={2026}
}

@inproceedings{jiang2026detect,
  title={Detect anything via next point prediction},
  author={Jiang, Qing and Huo, Junan and Chen, Xingyu and Xiong, Yuda and Zeng, Zhaoyang and Chen, Yihao and Ren, Tianhe and Yu, Junzhi and Zhang, Lei},
  booktitle={Proceedings of the IEEE/CVF Conference on Computer Vision and Pattern Recognition},
  pages={25472--25483},
  year={2026}
}

@inproceedings{jiang2026rex,
  title={Rex-thinker: Grounded object referring via chain-of-thought reasoning},
  author={Jiang, Qing and Chen, Xingyu and Zeng, Zhaoyang and Yu, Junzhi and Zhang, Lei},
  booktitle={International Conference on Learning Representations},
  volume={2026},
  pages={151913--151957},
  year={2026}
}

@article{cheng2025pointarena,
  title={Pointarena: Probing multimodal grounding through language-guided pointing},
  author={Cheng, Long and Duan, Jiafei and Wang, Yi Ru and Fang, Haoquan and Li, Boyang and Huang, Yushan and Wang, Elvis and Eftekhar, Ainaz and Lee, Jason and Yuan, Wentao and others},
  journal={arXiv preprint arXiv:2505.09990},
  year={2025}
}

@inproceedings{fu2026wedetect,
  title={Wedetect: Fast open-vocabulary object detection as retrieval},
  author={Fu, Shenghao and Su, Yukun and Rao, Fengyun and Lyu, Jing and Xie, Xiaohua and Zheng, Wei-Shi},
  booktitle={Proceedings of the IEEE/CVF Conference on Computer Vision and Pattern Recognition},
  pages={20377--20387},
  year={2026}
}

@article{wang2026locateanything,
  title={LocateAnything: Fast and high-quality vision-language grounding with parallel box decoding},
  author={Wang, Shihao and Liu, Shilong and Kuang, Yuanguo and Wei, Xinyu and Liu, Yangzhou and Li, Zhiqi and Man, Yunze and Chen, Guo and Tao, Andrew and Liu, Guilin and others},
  journal={arXiv preprint arXiv:2605.27365},
  year={2026}
}

@article{hao2024training,
  title={Training Large Language Models to Reason in a Continuous Latent Space},
  author={Hao, Shibo and Sukhbaatar, Sainbayar and Su, DiJia and Li, Xian and Hu, Zhiting and Weston, Jason and Tian, Yuandong},
  journal={arXiv preprint arXiv:2412.06769},
  year={2024}
}

@inproceedings{yu2016modeling,
  title={Modeling context in referring expressions},
  author={Yu, Licheng and Poirson, Patrick and Yang, Shan and Berg, Alexander C and Berg, Tamara L},
  booktitle={European conference on computer vision},
  pages={69--85},
  year={2016},
  organization={Springer}
}

@inproceedings{chen2025revisiting,
  title={Revisiting referring expression comprehension evaluation in the era of large multimodal models},
  author={Chen, Jierun and Wei, Fangyun and Zhao, Jinjing and Song, Sizhe and Wu, Bohuai and Peng, Zhuoxuan and Chan, S-H Gary and Zhang, Hongyang},
  booktitle={2025 IEEE/CVF Conference on Computer Vision and Pattern Recognition Workshops (CVPRW)},
  pages={513--524},
  year={2025},
  organization={IEEE}
}

@article{dong2026ref,
  title={Ref-adv: Exploring MLLM visual reasoning in referring expression tasks},
  author={Dong, Qihua and Yang, Kuo and Ju, Lin and Zhao, Handong and Zhang, Yitian and Wang, Yizhou and Zeng, Huimin and Lu, Jianglin and Fu, Yun},
  journal={arXiv preprint arXiv:2602.23898},
  year={2026}
}

@inproceedings{li2026groundingme,
  title={Groundingme: Exposing the visual grounding gap in mllms through multi-dimensional evaluation},
  author={Li, Rang and Li, Lei and Ren, Shuhuai and Tian, Hao and Gu, Shuhao and Li, Shicheng and Yue, Zihao and Wang, Yudong and Ma, Wenhan and Yang, Zhe and others},
  booktitle={Proceedings of the IEEE/CVF Conference on Computer Vision and Pattern Recognition},
  pages={2412--2422},
  year={2026}
}

@inproceedings{xu2025mars2,
  title={Mars2 2025 challenge on multimodal reasoning: Datasets, methods, results, discussion, and outlook},
  author={Xu, Peng and Xiong, Shengwu and Zhang, Jiajun and Chen, Yaxiong and Zhou, Bowen and Loy, Chen Change and Clifton, David and Lee, Kyoung Mu and Van Gool, Luc and He, Ruiming and others},
  booktitle={Proceedings of the IEEE/CVF International Conference on Computer Vision},
  pages={6576--6605},
  year={2025}
}

@article{zhu2026videoted,
  title={VideoTED: Tree-Guided Evidence Distillation for Open-Vocabulary Action Recognition},
  author={Zhu, Weijie and Fu, Hanyu and Zhang, Yuzhe and Pan, Zhaoyan and Liu, Feiran and Wei, Xin and Sun, Hongbo and Lin, Zhiyu and Yuan, Ye and Pan, Yi and others},
  journal={arXiv preprint arXiv:2611.40371},
  year={2026}
}

@article{zhu2026recast,
  title={RECAST: Training-Based Recursive Self-Improvement in VideoLLM},
  author={Zhu, Weijie and Zhang, Yuzhe and Guo, Siyi and Lv, Anzhi and Fu, Hanyu and Ding, Tianyi and Liu, Feiran and Zhu, Rongpeng and Wei, Xin and Lin, Zhiyu and others},
  journal={arXiv preprint arXiv:2611.40290},
  year={2026}
}

@inproceedings{gao2026mixture,
author = {Gao, Tianyi and Fang, Han and Ding, Tianyi and Li, Hao and Wei, Xin and Sun, Hongbo and Dong, Xiaodong and Yuan, Ye and Xu, Jinglin and Liang, Kongming and Sun, Hao and Xin, Jingmin},
title = {Mixture-of-Thought-Tokens: Unifying Perception and Reasoning for Free-form Multimodal Grounding},
year = {2026},
isbn = {9798400722134},
publisher = {Association for Computing Machinery},
address = {New York, NY, USA},
url = {https://doi.org/10.1145/3767308.3835134},
doi = {10.1145/3767308.3835134},
booktitle = {Proceedings of the 34th ACM International Conference on Multimedia},
pages = {2295–2304},
numpages = {10},
location = {Rio de Janeiro, Brazil},
series = {MM '26}
}

@inproceedings{DBLP:conf/nips/FanHYZKZGW25,
  author       = {Yue Fan and
                  Xuehai He and
                  Diji Yang and
                  Kaizhi Zheng and
                  Ching{-}Chen Kuo and
                  Yuting Zheng and
                  Xinze Guan and
                  Xin Wang},
  editor       = {Danielle Belgrave and
                  Cheng Zhang and
                  Laura N. Montoya and
                  Hsuan{-}Tien Lin and
                  Razvan Pascanu and
                  Piotr Koniusz and
                  Marzyeh Ghassemi and
                  Nancy Chen and
                  Iv{\'{a}}n Vladimir Meza Ru{\'{\i}}z and
                  Arturo Loaiza{-}Bonilla},
  title        = {{GRIT:} Teaching MLLMs to Think with Images},
  booktitle    = {Advances in Neural Information Processing Systems 38: Annual Conference
                  on Neural Information Processing Systems 2025, NeurIPS 2025, San Diego,
                  CA, USA, December 2-7, 2025 / Mexico City, Mexico, November 30 - December
                  5, 2025},
  year         = {2025},
  url          = {http://papers.nips.cc/paper\_files/paper/2025/hash/a92ee7e49a25412add0883454da6bed9-Abstract-Conference.html},
  bibsource    = {dblp computer science bibliography, https://dblp.org}
}

@inproceedings{jiang2025referring,
  title={Referring to any person},
  author={Jiang, Qing and Wu, Lin and Zeng, Zhaoyang and Ren, Tianhe and Xiong, Yuda and Chen, Yihao and Qin, Liu and Zhang, Lei},
  booktitle={2025 IEEE/CVF International Conference on Computer Vision (ICCV)},
  pages={21667--21678},
  year={2025},
  organization={IEEE}
}

@article{DBLP:journals/ijcv/KuznetsovaRAUKP20,
  author       = {Alina Kuznetsova and
                  Hassan Rom and
                  Neil Alldrin and
                  Jasper R. R. Uijlings and
                  Ivan Krasin and
                  Jordi Pont{-}Tuset and
                  Shahab Kamali and
                  Stefan Popov and
                  Matteo Malloci and
                  Alexander Kolesnikov and
                  Tom Duerig and
                  Vittorio Ferrari},
  title        = {The Open Images Dataset V4: Unified image classification, object detection, and visual relationship detection at scale},
  journal      = {Int. J. Comput. Vis.},
  volume       = {128},
  number       = {7},
  pages        = {1956--1981},
  year         = {2020},
  url          = {https://doi.org/10.1007/s11263-020-01316-z},
  doi          = {10.1007/S11263-020-01316-Z},
  bibsource    = {dblp computer science bibliography, https://dblp.org}
}

@inproceedings{liu2024grounding,
  title={Grounding dino: Marrying dino with grounded pre-training for open-set object detection},
  author={Liu, Shilong and Zeng, Zhaoyang and Ren, Tianhe and Li, Feng and Zhang, Hao and Yang, Jie and Jiang, Qing and Li, Chunyuan and Yang, Jianwei and Su, Hang and others},
  booktitle={European conference on computer vision},
  pages={38--55},
  year={2024},
  organization={Springer}
}

@inproceedings{ravi2025sam,
  title={Sam 2: Segment anything in images and videos},
  author={Ravi, Nikhila and Gabeur, Valentin and Hu, Yuan-Ting and Hu, Ronghang and Ryali, Chaitanya and Ma, Tengyu and Khedr, Haitham and R{\"a}dle, Roman and Rolland, Chloe and Gustafson, Laura and others},
  booktitle={International Conference on Learning Representations},
  volume={2025},
  pages={28085--28128},
  year={2025}
}

@misc{jiang2024chatrextamingmultimodalllm,
      title={ChatRex: Taming Multimodal LLM for Joint Perception and Understanding}, 
      author={Qing Jiang and Gen Luo and Yuqin Yang and Yuda Xiong and Yihao Chen and Zhaoyang Zeng and Tianhe Ren and Lei Zhang},
      year={2024},
      eprint={2411.18363},
      archivePrefix={arXiv},
      primaryClass={cs.CV},
      url={https://arxiv.org/abs/2411.18363}, 
}

@article{shao2024deepseekmath,
  title={Deepseekmath: Pushing the limits of mathematical reasoning in open language models},
  author={Shao, Zhihong and Wang, Peiyi and Zhu, Qihao and Xu, Runxin and Song, Junxiao and Bi, Xiao and Zhang, Haowei and Zhang, Mingchuan and Li, YK and Wu, Yang and others},
  journal={arXiv preprint arXiv:2402.03300},
  year={2024}
}

@inproceedings{nie2026large,
  author       = {Shen Nie and
                  Fengqi Zhu and
                  Zebin You and
                  Xiaolu Zhang and
                  Jingyang Ou and
                  Jun Hu and
                  Jun Zhou and
                  Yankai Lin and
                  Ji{-}Rong Wen and
                  Chongxuan Li},
  editor       = {Danielle Belgrave and
                  Cheng Zhang and
                  Laura N. Montoya and
                  Hsuan{-}Tien Lin and
                  Razvan Pascanu and
                  Piotr Koniusz and
                  Marzyeh Ghassemi and
                  Nancy Chen and
                  Iv{\'{a}}n Vladimir Meza Ru{\'{\i}}z and
                  Arturo Loaiza{-}Bonilla},
  title        = {Large Language Diffusion Models},
  booktitle    = {Advances in Neural Information Processing Systems 38: Annual Conference
                  on Neural Information Processing Systems 2025, NeurIPS 2025, San Diego,
                  CA, USA, December 2-7, 2025 / Mexico City, Mexico, November 30 - December
                  5, 2025},
  year         = {2025},
  url          = {http://papers.nips.cc/paper\_files/paper/2025/hash/48b383b24230e0e6e649d9c98dae4d8c-Abstract-Conference.html},
  bibsource    = {dblp computer science bibliography, https://dblp.org}
}

@article{gao2026referflow,
  title={ReferFlow: Beyond Final-Target Localization for Complex Referring Expressions},
  author={Gao, Tianyi and Fang, Han and Wei, Xin and Zhong, Yaoyao and Pan, Zhaoyan and Zhu, Weijie and Sun, Hongbo and Lin, Zhiyu and Yang, Kaicheng and Xu, Jinglin and others},
  journal={arXiv preprint arXiv:2610.20352},
  year={2026}
}

@misc{cdla,
  author       = {{buptlihang}},
  title        = {{CDLA}: A Chinese Document Layout Analysis Dataset},
  howpublished = {\url{https://github.com/buptlihang/CDLA}},
}

@inproceedings{li2026geoanchor,
author = {Li, Hao and Fang, Han and Pan, Zixin and Wei, Xin and Sun, Hongbo and Xu, Jinglin and Lin, Zhiyu and Yuan, Ye and He, Zhongjiang and Yu, Yu and Sun, Hao},
title = {GeoAnchor: Collaborative Reasoning via Latent Decomposition for 3D Spatial Understanding},
year = {2026},
isbn = {9798400722134},
publisher = {Association for Computing Machinery},
address = {New York, NY, USA},
url = {https://doi.org/10.1145/3767308.3835036},
doi = {10.1145/3767308.3835036},
booktitle = {Proceedings of the 34th ACM International Conference on Multimedia},
pages = {4603–4612},
numpages = {10},
location = {Rio de Janeiro, Brazil},
series = {MM '26}
}

@article{brown2020language,
  title={Language models are few-shot learners},
  author={Brown, Tom and Mann, Benjamin and Ryder, Nick and Subbiah, Melanie and Kaplan, Jared D and Dhariwal, Prafulla and Neelakantan, Arvind and Shyam, Pranav and Sastry, Girish and Askell, Amanda and others},
  journal={Advances in neural information processing systems},
  volume={33},
  pages={1877--1901},
  year={2020}
}

@article{bevli2026falcon,
  title={Falcon Perception},
  author={Bevli, Aviraj and Chaybouti, Sofian and Dahou, Yasser and Hacid, Hakim and Huynh, Ngoc Dung and Le Khac, Phuc H. and Narayan, Sanath and Para, Wamiq Reyaz and Singh, Ankit},
  journal={arXiv preprint arXiv:2603.27365},
  year={2026},
  url={https://arxiv.org/abs/2603.27365}
}

@article{zhao2026self,
  title={Self-distilled reasoner: On-policy self-distillation for large language models},
  author={Zhao, Siyan and Xie, Zhihui and Liu, Mengchen and Huang, Jing and Pang, Guan and Chen, Feiyu and Grover, Aditya},
  journal={arXiv preprint arXiv:2601.18734},
  year={2026}
}

@article{zhu2026mesd,
  title={MeSD: Multi-Evidence Self-Distillation for VideoLLM},
  author={Zhu, Weijie and Fang, Han and Fu, Hanyu and Zhang, Yuzhe and Wei, Xin and Pan, Zhaoyan and Liu, Feiran and Jin, Xunjie and Sun, Hongbo and Lin, Zhiyu and others},
  journal={arXiv preprint arXiv:2610.06342},
  year={2026}
}

@article{liang2026wevisone,
  title={{WeVisOne-VL}: Unified Visual Perception from Objects to Pixels},
  author={Liang, Tianming and Pan, Junyi and Li, Yuxi and Fu, Canmiao and Huang, Zhipeng and Sun, Chong and Li, Chen and Lyu, Jing},
  journal={arXiv preprint arXiv:2610.31329},
  year={2026},
  url={https://arxiv.org/abs/2610.31329}
}

@article{yu2026groundanything,
  title={{GroundAnything}: Reconciling Parallel Decoding with Precise Visual Grounding at Flash Speed},
  author={Yu, Qize and Fan, Lianrui and Ping, Bowen and Ding, Xini and Song, Zetian and Niu, Junbo and Wang, Kaixuan and Chen, Tianxing and Chen, Yue and He, Minghua and Wang, Yuran and Huang, Jie and Zhang, Haojun and Chen, Min and Li, Hao and Song, Wenxuan and Wu, Ruihai and Liu, Xianming and Liu, Shilong and Zhou, Shuchang and Luo, Ping and Huang, Shiyu},
  journal={arXiv preprint arXiv:2609.39600},
  year={2026},
  url={https://arxiv.org/abs/2609.39600}
}

@article{cui2025paddleocr,
  title={{PaddleOCR 3.0} Technical Report},
  author={Cui, Cheng and Sun, Ting and Lin, Manhui and Gao, Tingquan and Zhang, Yubo and Liu, Jiaxuan and Wang, Xueqing and Zhang, Zelun and Zhou, Changda and Liu, Hongen and others},
  journal={arXiv preprint arXiv:2507.05595},
  year={2025},
  url={https://arxiv.org/abs/2507.05595}
}

@article{jiang2024trex2,
  title={{T-Rex2}: Towards Generic Object Detection via Text-Visual Prompt Synergy},
  author={Jiang, Qing and Li, Feng and Zeng, Zhaoyang and Ren, Tianhe and Liu, Shilong and Zhang, Lei},
  journal={arXiv preprint arXiv:2403.14610},
  year={2024},
  url={https://arxiv.org/abs/2403.14610}
}

@inproceedings{carion2026sam,
  title={Sam 3: Segment anything with concepts},
  author={Carion, Nicolas and Gustafson, Laura and Hu, Yuan-Ting and Debnath, Shoubhik and Hu, Ronghang and Suris Coll-Vinent, Didac and Ryali, Chaitanya and Alwala, Kalyan Vasudev and Khedr, Haitham and Huang, Andrew and others},
  booktitle={International conference on learning representations},
  volume={2026},
  pages={138846--138923},
  year={2026}
}

@article{li2025migician,
  title={Migician: Revealing the Magic of Free-Form Multi-Image Grounding in Multimodal Large Language Models},
  author={Li, You and Huang, Heyu and Chen, Chi and Huang, Kaiyu and Huang, Chao and Guo, Zonghao and Liu, Zhiyuan and Xu, Jinan and Li, Yuhua and Li, Ruixuan and Sun, Maosong},
  journal={arXiv preprint arXiv:2501.05767},
  year={2025},
  url={https://arxiv.org/abs/2501.05767}
}

@article{ren2015faster,
  title={Faster r-cnn: Towards real-time object detection with region proposal networks},
  author={Ren, Shaoqing and He, Kaiming and Girshick, Ross and Sun, Jian},
  journal={Advances in neural information processing systems},
  volume={28},
  year={2015}
}

@inproceedings{redmon2016you,
  title={You only look once: Unified, real-time object detection},
  author={Redmon, Joseph and Divvala, Santosh and Girshick, Ross and Farhadi, Ali},
  booktitle={Proceedings of the IEEE conference on computer vision and pattern recognition},
  pages={779--788},
  year={2016}
}

@inproceedings{kamath2021mdetr,
  title={Mdetr-modulated detection for end-to-end multi-modal understanding},
  author={Kamath, Aishwarya and Singh, Mannat and LeCun, Yann and Synnaeve, Gabriel and Misra, Ishan and Carion, Nicolas},
  booktitle={2021 IEEE/CVF international conference on computer vision (ICCV)},
  pages={1760--1770},
  year={2021},
  organization={IEEE}
}

@inproceedings{cheng2024yolo,
  title={Yolo-world: Real-time open-vocabulary object detection},
  author={Cheng, Tianheng and Song, Lin and Ge, Yixiao and Liu, Wenyu and Wang, Xinggang and Shan, Ying},
  booktitle={2024 IEEE/CVF Conference on Computer Vision and Pattern Recognition (CVPR)},
  pages={16901--16911},
  year={2024},
  organization={IEEE}
}

@inproceedings{mao2016generation,
  title={Generation and comprehension of unambiguous object descriptions},
  author={Mao, Junhua and Huang, Jonathan and Toshev, Alexander and Camburu, Oana and Yuille, Alan L and Murphy, Kevin},
  booktitle={Proceedings of the IEEE conference on computer vision and pattern recognition},
  pages={11--20},
  year={2016}
}

@article{xiao2025towards,
  title={Towards visual grounding: A survey},
  author={Xiao, Linhui and Yang, Xiaoshan and Lan, Xiangyuan and Wang, Yaowei and Xu, Changsheng},
  journal={IEEE Transactions on Pattern Analysis and Machine Intelligence},
  year={2025},
  publisher={IEEE}
}

@inproceedings{ma2024groma,
  title={Groma: Localized visual tokenization for grounding multimodal large language models},
  author={Ma, Chuofan and Jiang, Yi and Wu, Jiannan and Yuan, Zehuan and Qi, Xiaojuan},
  booktitle={European Conference on Computer Vision},
  pages={417--435},
  year={2024},
  organization={Springer}
}

@inproceedings{arriola2025block,
  title={Block diffusion: Interpolating between autoregressive and diffusion language models},
  author={Arriola, Marianne and Gokaslan, Aaron and Chiu, Justin and Yang, Zhihan and Qi, Zhixuan and Han, Jiaqi and Sahoo, Subham and Kuleshov, Volodymyr},
  booktitle={International Conference on Learning Representations},
  volume={2025},
  pages={50726--50753},
  year={2025}
}

@inproceedings{liu2025visual,
  title={Visual-rft: Visual reinforcement fine-tuning},
  author={Liu, Ziyu and Sun, Zeyi and Zang, Yuhang and Dong, Xiaoyi and Cao, Yuhang and Duan, Haodong and Lin, Dahua and Wang, Jiaqi},
  booktitle={2025 IEEE/CVF International Conference on Computer Vision (ICCV)},
  pages={2034--2044},
  year={2025},
  organization={IEEE}
}

@article{zhang2026thinking,
  title={Thinking with Visual Grounding},
  author={Zhang, Junkai and Deng, Yihe and Chang, Kai-Wei and Wang, Wei},
  journal={arXiv preprint arXiv:2606.16122},
  year={2026}
}

@article{song2026survey,
  title={A survey of on-policy distillation for large language models},
  author={Song, Mingyang and Zheng, Mao},
  journal={arXiv preprint arXiv:2604.00626},
  year={2026}
}

@article{zhu2026ioupd,
  title={IoUPD: IoU-Aware Privileged Distillation for Visual Grounding with Multimodal Large Language Models},
  author={Zhu, Xiuyuan and Lu, Ke and Wu, Hao and Du, Zijin and Zhang, Dongming and Xue, Jian},
  journal={arXiv preprint arXiv:2607.15732},
  year={2026}
}

@inproceedings{agarwal2024policy,
  title={On-policy distillation of language models: Learning from self-generated mistakes},
  author={Agarwal, Rishabh and Vieillard, Nino and Zhou, Yongchao and Stanczyk, Piotr and Ramos Garea, Sabela and Geist, Matthieu and Bachem, Olivier},
  booktitle={International Conference on Learning Representations},
  volume={2024},
  pages={21246--21263},
  year={2024}
}

@article{yuan2026vision,
  title={Vision-opd: Learning to see fine details for multimodal llms via on-policy self-distillation},
  author={Yuan, Qianhao and Lou, Jie and Yu, Xing and Lin, Hongyu and Sun, Le and Han, Xianpei and Lu, Yaojie},
  journal={arXiv preprint arXiv:2605.18740},
  year={2026}
}

@InProceedings{Shao_2019_ICCV,

author = {Shao, Shuai and Li, Zeming and Zhang, Tianyuan and Peng, Chao and Yu, Gang and Zhang, Xiangyu and Li, Jing and Sun, Jian},

title = {Objects365: A Large-Scale, High-Quality Dataset for Object Detection},

booktitle = {Proceedings of the IEEE/CVF International Conference on Computer Vision (ICCV)},

month = {October},

year = {2019}

}

@Article{Krishna2017,
author="Krishna, Ranjay
and Zhu, Yuke
and Groth, Oliver
and Johnson, Justin
and Hata, Kenji
and Kravitz, Joshua
and Chen, Stephanie
and Kalantidis, Yannis
and Li, Li-Jia
and Shamma, David A.
and Bernstein, Michael S.
and Fei-Fei, Li",
title="Visual Genome: Connecting Language and Vision Using Crowdsourced Dense Image Annotations",
journal="International Journal of Computer Vision",
year="2017",
month="May",
day="01",
volume="123",
number="1",
pages="32--73",
issn="1573-1405",
doi="10.1007/s11263-016-0981-7",
url="https://doi.org/10.1007/s11263-016-0981-7"
}

@inproceedings{gupta2019lvis,
  title={{LVIS}: A Dataset for Large Vocabulary Instance Segmentation},
  author={Gupta, Agrim and Dollar, Piotr and Girshick, Ross},
  booktitle={Proceedings of the {IEEE} Conference on Computer Vision and Pattern Recognition},
  year={2019}
}

@inproceedings{wang2023v3det,
      title = {V3Det: Vast Vocabulary Visual Detection Dataset}, 
      author = {Wang, Jiaqi and Zhang, Pan and Chu, Tao and Cao, Yuhang and Zhou, Yujie and Wu, Tong and Wang, Bin and He, Conghui and Lin, Dahua},
      booktitle = {The IEEE International Conference on Computer Vision (ICCV)},
      month = {October},
      year = {2023}
}

@article{zhu2021detection,
  title={Detection and tracking meet drones challenge},
  author={Zhu, Pengfei and Wen, Longyin and Du, Dawei and Bian, Xiao and Fan, Heng and Hu, Qinghua and Ling, Haibin},
  journal={IEEE Transactions on Pattern Analysis and Machine Intelligence},
  volume={44},
  number={11},
  pages={7380--7399},
  year={2021},
  publisher={IEEE}
}

@InProceedings{bdd100k,
    author = {Yu, Fisher and Chen, Haofeng and Wang, Xin and Xian, Wenqi and Chen,
              Yingying and Liu, Fangchen and Madhavan, Vashisht and Darrell, Trevor},
    title = {BDD100K: A Diverse Driving Dataset for Heterogeneous Multitask Learning},
    booktitle = {IEEE/CVF Conference on Computer Vision and Pattern Recognition (CVPR)},
    month = {June},
    year = {2020}
}

@article{shao2018crowdhuman,
    title={CrowdHuman: A Benchmark for Detecting Human in a Crowd},
    author={Shao, Shuai and Zhao, Zijian and Li, Boxun and Xiao, Tete and Yu, Gang and Zhang, Xiangyu and Sun, Jian},
    journal={arXiv preprint arXiv:1805.00123},
    year={2018}
  }

@inproceedings{zhu2023egoobjects,
  title={EgoObjects: A Large-Scale Egocentric Dataset for Fine-Grained Object Understanding},
  author={Zhu, Chenchen and Xiao, Fanyi and Alvarado, Andrés and Babaei, Yasmine and Hu, Jiabo and El-Mohri, Hichem and Chang, Sean and Sumbaly, Roshan and Yan, Zhicheng},
  booktitle={Proceedings of the IEEE/CVF International Conference on Computer Vision (ICCV)},
  year={2023}
}

@misc{dendorfer2020motchallengebenchmarksinglecameramultiple,
      title={MOTChallenge: A Benchmark for Single-Camera Multiple Target Tracking}, 
      author={Patrick Dendorfer and Aljoša Ošep and Anton Milan and Konrad Schindler and Daniel Cremers and Ian Reid and Stefan Roth and Laura Leal-Taixé},
      year={2020},
      eprint={2010.07548},
      archivePrefix={arXiv},
      primaryClass={cs.CV},
      url={https://arxiv.org/abs/2010.07548}, 
}

@misc{dendorfer2020mot20benchmarkmultiobject,
      title={MOT20: A benchmark for multi object tracking in crowded scenes}, 
      author={Patrick Dendorfer and Hamid Rezatofighi and Anton Milan and Javen Shi and Daniel Cremers and Ian Reid and Stefan Roth and Konrad Schindler and Laura Leal-Taixé},
      year={2020},
      eprint={2003.09003},
      archivePrefix={arXiv},
      primaryClass={cs.CV},
      url={https://arxiv.org/abs/2003.09003}, 
}

@article{nuscenes2019,
  title={nuScenes: A multimodal dataset for autonomous driving},
  author={Holger Caesar and Varun Bankiti and Alex H. Lang and Sourabh Vora and 
          Venice Erin Liong and Qiang Xu and Anush Krishnan and Yu Pan and 
          Giancarlo Baldan and Oscar Beijbom},
  journal={arXiv preprint arXiv:1903.11027},
  year={2019}
}

@dataset{open_world_dense_object_detection,
  author = {shubh303},
  title = {Open World Dense Object Detection Dataset},
  year = {2025},
  publisher = {Hugging Face},
  url = {https://huggingface.co/datasets/shubh303/open-world-dense-object-detection}
}

@inproceedings{ramanathan2023paco,
  title={{PACO}: Parts and Attributes of Common Objects},
  author={Ramanathan, Vignesh and Kalia, Anmol and Petrovic, Vladan and Wen, Yi and Zheng, Baixue and Guo, Baishan and Wang, Rui and Marquez, Aaron and Kovvuri, Rama and Kadian, Abhishek and Mousavi, Amir and Song, Yiwen and Dubey, Abhimanyu and Mahajan, Dhruv},
  booktitle={arXiv preprint arXiv:2301.01795},
  year={2023}}

@article{he2021partimagenet,
  title={PartImageNet: A Large, High-Quality Dataset of Parts},
  author={He, Ju and Yang, Shuo and Yang, Shaokang and Kortylewski, Adam and Yuan, Xiaoding and Chen, Jie-Neng and Liu, Shuai and Yang, Cheng and Yuille, Alan},
  journal={arXiv preprint arXiv:2112.00933},
  year={2021}
}

@article{li2022elevater,
    title={ELEVATER: A Benchmark and Toolkit for Evaluating Language-Augmented Visual Models},
    author={Li, Chunyuan and Liu, Haotian and Li, Liunian Harold and Zhang, Pengchuan and Aneja, Jyoti and Yang, Jianwei and Jin, Ping and Hu, Houdong and Liu, Zicheng and Lee, Yong Jae and Gao, Jianfeng},
    journal={Neural Information Processing Systems},
    year={2022}
}

@article{hao2025referring,
  title={Referring Expression Instance Retrieval and A Strong End-to-End Baseline},
  author={Hao, Xiangzhao and Zhu, Kuan and Guo, Hongyu and Guo, Haiyun and Tang, Ming and Wang, JinQiao},
  journal={arXiv preprint arXiv:2506.18246},
  year={2025}
}

@article{lai2023lisa,
  title={LISA: Reasoning Segmentation via Large Language Model},
  author={Lai, Xin and Tian, Zhuotao and Chen, Yukang and Li, Yanwei and Yuan, Yuhui and Liu, Shu and Jia, Jiaya},
  journal={arXiv preprint arXiv:2308.00692},
  year={2023}
}

@article{flickr30k,

        title={From image descriptions to visual denotations: New similarity metrics for semantic inference over event descriptions},

        author={Peter Young and Alice Lai and Micah Hodosh and Julia Hockenmaier},

        journal={TACL},

        volume={2},

        pages={67--78},

        year={2014}

    }

@article{flickrentitiesijcv,

        title={Flickr30K Entities: Collecting Region-to-Phrase Correspondences for Richer Image-to-Sentence Models},

        author={Bryan A. Plummer and Liwei Wang and Christopher M. Cervantes and Juan C. Caicedo and Julia Hockenmaier and Svetlana Lazebnik},

        journal={IJCV},

        volume={123},

        number={1},

        pages={74-93},

        year={2017}

    }

@inproceedings{li2019detector,
  title={Detector-in-detector: Multi-level analysis for human-parts},
  author={Li, Xiaojie and Yang, Lu and Song, Qing and Zhou, Fuqiang},
  booktitle={Proceedings of the Asian Conference on Computer Vision},
  pages={228--240},
  year={2019},
  organization={Springer}
}

@inproceedings{tang2025roboafford,
  title={RoboAfford: A Dataset and Benchmark for Enhancing Object and Spatial Affordance Learning in Robot Manipulation},
  author={Tang, Yingbo and Zhang, Lingfeng and Zhang, Shuyi and Zhao, Yinuo and Hao, Xiaoshuai},
  booktitle={Proceedings of the 33rd ACM International Conference on Multimedia},
  pages={12706--12713},
  year={2025}
}

@article{zheng2025omni,
  title={Omni-Referring Image Segmentation},
  author={Zheng, Qiancheng and Shen, Yunhang and Luo, Gen and Song, Baiyang and Sun, Xing and Sun, Xiaoshuai and Zhou, Yiyi and Ji, Rongrong},
  journal={arXiv preprint arXiv:2512.06862},
  year={2025}
}

@article{yang2025scaling,
      title={Scaling Text-Rich Image Understanding via Code-Guided Synthetic Multimodal Data Generation},
      author={Yang, Yue and Patel, Ajay and Deitke, Matt and Gupta, Tanmay and Weihs, Luca and Head, Andrew and Yatskar, Mark and Callison-Burch, Chris and Krishna, Ranjay and Kembhavi, Aniruddha and others},
      journal={arXiv preprint arXiv:2502.14846},
      year={2025}
}

@article{molmo2024,
  title={Molmo and PixMo: Open Weights and Open Data for State-of-the-Art Multimodal Models},
  author={Matt Deitke and Christopher Clark and Sangho Lee and Rohun Tripathi and Yue Yang and Jae Sung Park and Mohammadreza Salehi and Niklas Muennighoff and Kyle Lo and Luca Soldaini and Jiasen Lu and Taira Anderson and Erin Bransom and Kiana Ehsani and Huong Ngo and YenSung Chen and Ajay Patel and Mark Yatskar and Chris Callison-Burch and Andrew Head and Rose Hendrix and Favyen Bastani and Eli VanderBilt and Nathan Lambert and Yvonne Chou and Arnavi Chheda and Jenna Sparks and Sam Skjonsberg and Michael Schmitz and Aaron Sarnat and Byron Bischoff and Pete Walsh and Chris Newell and Piper Wolters and Tanmay Gupta and Kuo-Hao Zeng and Jon Borchardt and Dirk Groeneveld and Jen Dumas and Crystal Nam and Sophie Lebrecht and Caitlin Wittlif and Carissa Schoenick and Oscar Michel and Ranjay Krishna and Luca Weihs and Noah A. Smith and Hannaneh Hajishirzi and Ross Girshick and Ali Farhadi and Aniruddha Kembhavi},
  journal={arXiv preprint arXiv:2409.17146},
  year={2024}
}

@InProceedings{Cheng_2023_CVPR,
    author    = {Cheng, Hiuyi and Zhang, Peirong and Wu, Sihang and Zhang, Jiaxin and Zhu, Qiyuan and Xie, Zecheng and Li, Jing and Ding, Kai and Jin, Lianwen},
    title     = {M6Doc: A Large-Scale Multi-Format, Multi-Type, Multi-Layout, Multi-Language, Multi-Annotation Category Dataset for Modern Document Layout Analysis},
    booktitle = {Proceedings of the IEEE/CVF Conference on Computer Vision and Pattern Recognition (CVPR)},
    month     = {June},
    year      = {2023},
    pages     = {15138-15147}
}

@inproceedings{zhong2019publaynet,
  title={PubLayNet: largest dataset ever for document layout analysis},
  author={Zhong, Xu and Tang, Jianbin and Yepes, Antonio Jimeno},
  booktitle={2019 International Conference on Document Analysis and Recognition (ICDAR)},
  year={2019},
  volume={},
  number={},
  pages={1015-1022},
  doi={10.1109/ICDAR.2019.00166},
  ISSN={1520-5363},
  month={Sep.},
  organization={IEEE}
}

@misc{li2019tablebank,
    title={TableBank: A Benchmark Dataset for Table Detection and Recognition},
    author={Minghao Li and Lei Cui and Shaohan Huang and Furu Wei and Ming Zhou and Zhoujun Li},
    year={2019},
    eprint={1903.01949},
    archivePrefix={arXiv},
    primaryClass={cs.CV}
}

@article{yang2023large,
  title={A large-scale dataset for end-to-end table recognition in the wild},
  author={Yang, Fan and Hu, Lei and Liu, Xinwu and Huang, Shuangping and Gu, Zhenghui},
  journal={Scientific Data},
  volume={10},
  number={1},
  pages={110},
  year={2023},
  publisher={Nature Publishing Group UK London}
}

@misc{chng2019icdar2019robustreadingchallenge,
      title={ICDAR2019 Robust Reading Challenge on Arbitrary-Shaped Text (RRC-ArT)}, 
      author={Chee-Kheng Chng and Yuliang Liu and Yipeng Sun and Chun Chet Ng and Canjie Luo and Zihan Ni and ChuanMing Fang and Shuaitao Zhang and Junyu Han and Errui Ding and Jingtuo Liu and Dimosthenis Karatzas and Chee Seng Chan and Lianwen Jin},
      year={2019},
      eprint={1909.07145},
      archivePrefix={arXiv},
      primaryClass={cs.CV},
      url={https://arxiv.org/abs/1909.07145}, 
}

@misc{xue2025xgenmmblip3familyopen,
      title={xGen-MM (BLIP-3): A Family of Open Large Multimodal Models}, 
      author={Le Xue and Manli Shu and Anas Awadalla and Jun Wang and An Yan and Senthil Purushwalkam and Honglu Zhou and Viraj Prabhu and Yutong Dai and Michael S Ryoo and Shrikant Kendre and Jieyu Zhang and Shaoyen Tseng and Gustavo A Lujan-Moreno and Matthew L Olson and Musashi Hinck and David Cobbley and Vasudev Lal and Can Qin and Shu Zhang and Chia-Chih Chen and Ning Yu and Juntao Tan and Tulika Manoj Awalgaonkar and Shelby Heinecke and Huan Wang and Yejin Choi and Ludwig Schmidt and Zeyuan Chen and Silvio Savarese and Juan Carlos Niebles and Caiming Xiong and Ran Xu},
      year={2025},
      eprint={2408.08872},
      archivePrefix={arXiv},
      primaryClass={cs.CV},
      url={https://arxiv.org/abs/2408.08872}, 
}

@misc{veit2016cocotextdatasetbenchmarktext,
      title={COCO-Text: Dataset and Benchmark for Text Detection and Recognition in Natural Images}, 
      author={Andreas Veit and Tomas Matera and Lukas Neumann and Jiri Matas and Serge Belongie},
      year={2016},
      eprint={1601.07140},
      archivePrefix={arXiv},
      primaryClass={cs.CV},
      url={https://arxiv.org/abs/1601.07140}, 
}

@inproceedings{long2022towards,
  title={Towards End-to-End Unified Scene Text Detection and Layout Analysis},
  author={Long, Shangbang and Qin, Siyang and Panteleev, Dmitry and Bissacco, Alessandro and Fujii, Yasuhisa and Raptis, Michalis},
  booktitle={Proceedings of the IEEE/CVF Conference on Computer Vision and Pattern Recognition},
  year={2022}
}

@inproceedings{Karatzas_2013, title={ICDAR 2013 Robust Reading Competition}, url={http://dx.doi.org/10.1109/ICDAR.2013.221}, DOI={10.1109/icdar.2013.221}, booktitle={2013 12th International Conference on Document Analysis and Recognition}, publisher={IEEE}, author={Karatzas, Dimosthenis and Shafait, Faisal and Uchida, Seiichi and Iwamura, Masakazu and Bigorda, Lluis Gomez i and Mestre, Sergi Robles and Mas, Joan and Mota, David Fernandez and Almazan, Jon Almazan and de las Heras, Lluis Pere}, year={2013}, month=Aug, pages={1484–1493} }

@InProceedings{Karatzas2015,
  author =	{Dimosthenis Karatzas and Lluis Gomez-Bigorda and Anguelos Nicolaou and Suman Ghosh and Andrew Bagdanov and Masakazu Iwamura and Jiri Matas and Lukas Neumann and Vijay Ramaseshan Chandrasekhar and Shijian Lu and Faisal Shafait and Seiichi Uchida and Ernest Valveny},
  title =	{ICDAR 2015 Competition on Robust Reading},
  booktitle =	{Proc. 13th International Conference on Document Analysis and Recognition (ICDAR 2015)},
  year =	2015,
  month =	aug,
  pages =	{1156--1160},
  DOI =		{10.1109/ICDAR.2015.7333942},
  location =	{Nancy, France}
}

@article{biten2022ocr,
  title={Ocr-idl: Ocr annotations for industry document library dataset},
  author={Biten, Ali Furkan and Tito, Ruben and Gomez, Lluis and Valveny, Ernest and Karatzas, Dimosthenis},
  journal={arXiv preprint arXiv:2202.12985},
  year={2022}
}

@misc{sun2019icdar2019competitionlargescale,
      title={ICDAR 2019 Competition on Large-scale Street View Text with Partial Labeling -- RRC-LSVT}, 
      author={Yipeng Sun and Zihan Ni and Chee-Kheng Chng and Yuliang Liu and Canjie Luo and Chun Chet Ng and Junyu Han and Errui Ding and Jingtuo Liu and Dimosthenis Karatzas and Chee Seng Chan and Lianwen Jin},
      year={2019},
      eprint={1909.07741},
      archivePrefix={arXiv},
      primaryClass={cs.CV},
      url={https://arxiv.org/abs/1909.07741}, 
}

@misc{shi2018icdar2017competitionreadingchinese,
      title={ICDAR2017 Competition on Reading Chinese Text in the Wild (RCTW-17)}, 
      author={Baoguang Shi and Cong Yao and Minghui Liao and Mingkun Yang and Pei Xu and Linyan Cui and Serge Belongie and Shijian Lu and Xiang Bai},
      year={2018},
      eprint={1708.09585},
      archivePrefix={arXiv},
      primaryClass={cs.CV},
      url={https://arxiv.org/abs/1708.09585}, 
}

@inproceedings{Zhang_2019, title={ICDAR 2019 Robust Reading Challenge on Reading Chinese Text on Signboard}, url={http://dx.doi.org/10.1109/ICDAR.2019.00253}, DOI={10.1109/icdar.2019.00253}, booktitle={2019 International Conference on Document Analysis and Recognition (ICDAR)}, publisher={IEEE}, author={Zhang, Rui and Yang, Mingkun and Bai, Xiang and Shi, Baoguang and Karatzas, Dimosthenis and Lu, Shijian and Jawahar, C. V. and Zhou, Yongsheng and Jiang, Qianyi and Song, Qi and Li, Nan and Zhou, Kai and Wang, Lei and Wang, Dong and Liao, Minghui}, year={2019}, month=Sept, pages={1577–1581} }

@misc{huang2021icdar2019competitionscannedreceipt,
      title={ICDAR2019 Competition on Scanned Receipt OCR and Information Extraction}, 
      author={Zheng Huang and Kai Chen and Jianhua He and Xiang Bai and Dimosthenis Karatzas and Shjian Lu and C. V. Jawahar},
      year={2021},
      eprint={2103.10213},
      archivePrefix={arXiv},
      primaryClass={cs.AI},
      doi={https://doi.org/10.1109/ICDAR.2019.00244},
      url={https://arxiv.org/abs/2103.10213}, 
}

@InProceedings{Singh_2021_CVPR,
    author    = {Singh, Amanpreet and Pang, Guan and Toh, Mandy and Huang, Jing and Galuba, Wojciech and Hassner, Tal},
    title     = {TextOCR: Towards Large-Scale End-to-End Reasoning for Arbitrary-Shaped Scene Text},
    booktitle = {Proceedings of the IEEE/CVF Conference on Computer Vision and Pattern Recognition (CVPR)},
    month     = {June},
    year      = {2021},
    pages     = {8802-8812}
}

@misc{sun2021spatial,
      title={Spatial Dual-Modality Graph Reasoning for Key Information Extraction},
      author={Hongbin Sun and Zhanghui Kuang and Xiaoyu Yue and Chenhao Lin and Wayne Zhang},
      year={2021},
      eprint={2103.14470},
      archivePrefix={arXiv},
      primaryClass={cs.CV}
}

@misc{xu2025aguvisunifiedpurevision,
      title={Aguvis: Unified Pure Vision Agents for Autonomous GUI Interaction}, 
      author={Yiheng Xu and Zekun Wang and Junli Wang and Dunjie Lu and Tianbao Xie and Amrita Saha and Doyen Sahoo and Tao Yu and Caiming Xiong},
      year={2025},
      eprint={2412.04454},
      archivePrefix={arXiv},
      primaryClass={cs.CL},
      url={https://arxiv.org/abs/2412.04454}, 
}

@misc{feizi2025groundingcomputeruseagents,
      title={Grounding Computer Use Agents on Human Demonstrations}, 
      author={Aarash Feizi and Shravan Nayak and Xiangru Jian and Kevin Qinghong Lin and Kaixin Li and Rabiul Awal and Xing Han Lù and Johan Obando-Ceron and Juan A. Rodriguez and Nicolas Chapados and David Vazquez and Adriana Romero-Soriano and Reihaneh Rabbany and Perouz Taslakian and Christopher Pal and Spandana Gella and Sai Rajeswar},
      year={2025},
      eprint={2511.07332},
      archivePrefix={arXiv},
      primaryClass={cs.LG},
      url={https://arxiv.org/abs/2511.07332}, 
}

@article{liu2025scalecua,
  title        = {ScaleCUA: Scaling Open-Source Computer Use Agents with Cross-Platform Data},
  author       = {Liu, Zhaoyang and Xie, Jingjing and Ding, Zichen and Li, Zehao and Yang, Bowen and Wu, Zhenyu and Wang, Xuehui and Sun, Qiushi and Liu, Shi and Wang, Weiyun and Ye, Shenglong and Li, Qingyun and Dong, Xuan and Yu, Yue and Lu, Chenyu and Mo, YunXiang and Yan, Yao and Tian, Zeyue and Zhang, Xiao and Huang, Yuan and Liu, Yiqian and Su, Weijie and Luo, Gen and Yue, Xiangyu and Qi, Biqing and Chen, Kai and Zhou, Bowen and Qiao, Yu and Chen, Qifeng and Wang, Wenhai},
  journal      = {arXiv preprint arXiv:2509.15221},
  year         = {2025},
  note         = {Preprint},
  url          = {https://github.com/OpenGVLab/ScaleCUA}
}

@misc{liu2024harnessingwebpageuistextrich,
      title={Harnessing Webpage UIs for Text-Rich Visual Understanding}, 
      author={Junpeng Liu and Tianyue Ou and Yifan Song and Yuxiao Qu and Wai Lam and Chenyan Xiong and Wenhu Chen and Graham Neubig and Xiang Yue},
      year={2024},
      eprint={2410.13824},
      archivePrefix={arXiv},
      primaryClass={cs.CV},
      url={https://arxiv.org/abs/2410.13824}, 
}

@misc{gurbuz2026deskforge,
      title={DeskForge: Dense Supervision from Desktop Environments for Computer-Use Agents},
      author={A. Said Gurbuz and Ahmed Nassar and Sunghwan Hong and Marc Pollefeys and Peter W. J. Staar},
      year={2026},
      eprint={2610.02320},
      archivePrefix={arXiv},
      primaryClass={cs.CV},
      url={https://arxiv.org/abs/2610.02320},
}

@inproceedings{lin2014microsoft,
  title     = {Microsoft COCO: Common Objects in Context},
  author    = {Lin, Tsung-Yi and Maire, Michael and
               Belongie, Serge and Hays, James and
               Perona, Pietro and Ramanan, Deva and
               Doll{\'a}r, Piotr and Zitnick, C. Lawrence},
  booktitle = {European Conference on Computer Vision},
  pages     = {740--755},
  year      = {2014},
  doi = {10.1007/978-3-319-10602-1_48}
}

@inproceedings{liu2023gres,
  title={{GRES}: Generalized Referring Expression Segmentation},
  author={Liu, Chang and Ding, Henghui and Jiang, Xudong},
  booktitle={Proceedings of the IEEE/CVF Conference on Computer Vision and Pattern Recognition},
  pages={23592--23601},
  year={2023}
}

@article{he2023grec,
  title={GREC: Generalized Referring Expression Comprehension},
  author={He, Shuting and Ding, Henghui and Liu, Chang and Jiang, Xudong},
  journal={arXiv preprint arXiv:2308.16182},
  year={2023}
}

@inproceedings{chng2017total,
  title={Total-Text: A Comprehensive Dataset for Scene Text Detection and Recognition},
  author={Ch'ng, Chee Kheng and Chan, Chee Seng},
  booktitle={International Conference on Document Analysis and Recognition (ICDAR)},
  volume={1},
  pages={935--942},
  year={2017},
  organization={IEEE}
}

@article{chng2020total,
  title={Total-Text: Towards Orientation Robustness in Scene Text Detection},
  author={Ch'ng, Chee Kheng and Chan, Chee Seng and Liu, Chenglin},
  journal={International Journal on Document Analysis and Recognition},
  volume={23},
  pages={31--52},
  year={2020}
}

@inproceedings{pfitzmann2022doclaynet,
  title={DocLayNet: A Large Human-Annotated Dataset for Document-Layout Segmentation},
  author={Pfitzmann, Birgit and Auer, Christoph and Dolfi, Michele and Nassar, Ahmed S and Staar, Peter W J},
  booktitle={Proceedings of the 28th ACM SIGKDD Conference on Knowledge Discovery and Data Mining},
  pages={3743--3751},
  year={2022},
  doi = {10.1145/3534678.3539043}
}

@inproceedings{xie2025scaling,
  title={Scaling Computer-Use Grounding via User Interface Decomposition and Synthesis},
  author={Xie, Tianbao and Deng, Jiaqi and Li, Xiaochuan and Yang, Junlin and Wu, Haoyuan and Chen, Jixuan and Hu, Wenjing and Wang, Xinyuan and Xu, Yuhui and Wang, Zekun and others},
  booktitle={Advances in Neural Information Processing Systems},
  volume={38},
  year={2025}
}

@article{li2025screenspot,
  title={ScreenSpot-Pro: GUI Grounding for Professional High-Resolution Computer Use},
  author={Li, Kaixin and others},
  journal={arXiv preprint arXiv:2504.07981},
  year={2025}
}

@inproceedings{wu2025osatlas,
  title={{OS-ATLAS}: Foundation Action Model for Generalist GUI Agents},
  author={Wu, Zhiyong and Wu, Zhenyu and Xu, Fangzhi and Wang, Yian and Sun, Qiushi and Jia, Chengyou and Cheng, Kanzhi and Ding, Zichen and Chen, Liheng and Liang, Paul Pu and Qiao, Yu},
  booktitle={International Conference on Learning Representations},
  year={2025}
}

@inproceedings{liu2026visionreasoner,
  title={VisionReasoner: Unified Reasoning-Integrated Visual Perception via Reinforcement Learning},
  author={Liu, Yuqi and Qu, Tianyuan and Zhong, Zhisheng and Peng, Bohao and Liu, Shu and Yu, Bei and Jia, Jiaya},
  booktitle={The Fourteenth International Conference on Learning Representations},
  year={2026}
}

@inproceedings{yang2025gta1,
  title={{GTA1}: {GUI} Test-time Scaling Agent},
  author={Yang, Yan and Li, Dongxu and Dai, Yutong and Yang, Yuhao and Luo, Ziyang and Zhao, Zirui and Hu, Zhiyuan and Huang, Junzhe and Saha, Amrita and Chen, Zeyuan and Xu, Ran and Pan, Liyuan and Savarese, Silvio and Xiong, Caiming and Li, Junnan},
  booktitle={The Fourteenth International Conference on Learning Representations},
  year={2026},
  url={https://openreview.net/forum?id=3VIPmz7iAi}
}

@article{liu2025segzero,
  title={{Seg-Zero}: Reasoning-Chain Guided Segmentation via Cognitive Reinforcement},
  author={Liu, Yuqi and Peng, Bohao and Zhong, Zhisheng and Yue, Zihao and Lu, Fanbin and Yu, Bei and Jia, Jiaya},
  journal={arXiv preprint arXiv:2503.06520},
  year={2025}
}
